\documentclass[fleqn,11pt]{extarticle}
\usepackage{graphicx} 
\usepackage{caption}
\usepackage{subcaption}
\usepackage{amssymb}
\usepackage{amsmath}
\usepackage{mathtools} 
\usepackage{amsthm}
\usepackage{xcolor}
\usepackage{biblatex}
\usepackage{setspace}
\usepackage{soul}
\usepackage{placeins} 
\usepackage[normalem]{ulem}

\usepackage{hyperref}
\makeatletter
\newcommand{\casetitle}[2]{
  \begin{center}
    \phantomsection%
    \def\@currentlabel{#2}
    \def\@currentlabelname{#2}
    \label{#1}%
    \textbf{\large \underline{#2}}
  \end{center}\nopagebreak%
}
\makeatother

\makeatletter
\newenvironment{labeledproof}[2][Proof]{
  \begin{proof}[#1]%
  \phantomsection%
  \def\@currentlabel{#1}%
  \def\@currentlabelname{#1}%
  \label{#2}%
}{%
  \end{proof}%
}
\makeatother

\usepackage{authblk}

\usepackage[a4paper, total={6.5in, 9in}]{geometry}

\newtheorem{theorem}{Theorem}[section]
\theoremstyle{definition}
\newtheorem{definition}{Definition}

\theoremstyle{plain}
\newtheorem{lemma}[theorem]{Lemma}

\title{On the Long-Range Decay of RoPE Inner Products}
\author[1]{Or Zilberman\thanks{\texttt{orzilber@gmail.com}}} 
\author[1]{Saharon Rosset\thanks{\texttt{saharon@tauex.tau.ac.il}}}
\affil[1]{Department of Statistics and Operations Research, Tel Aviv University}
\date{\today}
\allowdisplaybreaks 

\begin{document}
\onehalfspacing 

\maketitle

\begin{abstract}

Positional embeddings, in particular Rotary Position Embeddings (RoPE, \cite{su2024roformer}), have had a profound impact on attention mechanisms and transformer methodology. These approaches aim to integrate positional information into the attention mechanism, with one of the main goals being to facilitate long range decay of weights, that is, to minimize the influence of remote tokens. For RoPE specifically, the long-range decay was investigated in the original manuscript, and an upper bound was derived, but its convergence to zero or a different value was not proven. In this paper, we show theoretically and empirically that the RoPE inner products for embedding dimension $d$ converge to random variables with mean 0 and standard deviation $\Theta(1/\sqrt{d})$ as the distance between query and key positions diverges. Thus, they do not converge to zero, but the long range limiting influence decreases as the embedding dimension increases. We also show that the limsup of the upper bound in \cite{su2024roformer}, when properly scaled, is in fact $\Omega_p(\sqrt{d})$ as the distance between query and key diverges. Hence it does not reflect the true limiting behavior. We discuss the connections of our results to some recent observations on RoPE's long range behavior, its effect on transformer performance, and the potential remedies. 
\end{abstract}

\section{Introduction}\label{intro}
Ever since the introduction of the \textit{Transformer} architecture in \cite{vaswani2017attention}, there has been an extensive effort to infuse positional information into the structure of the self-attention mechanism, due to its permutation invariant nature. RoPE \cite{su2024roformer} is among  the most popular methodologies for representing positional information in the self-attention mechanism, and is, along with its variants, currently deployed in some of the most popular foundational LLMs such as Meta's LLaMA \cite{LLAMA}, Qwen \cite{qwen2}, Mistral \cite{mistral7b}, Gemma \cite{gemma3} and RoPE-Vit \cite{vision_rope}. 

Formally, consider $q \in \mathbb{R}^d$ to be a query vector, and $k \in \mathbb{R}^d$ to be a key vector, in positions $m$ and $n$ respectively, with $d \in \{ 2j | j \in \mathbb{N}^+ \}$, and deonte their relative position distance by $\Delta = m-n$. Let $q_{{[2j+1:2j+2]}}^c = q_{{[2j+1]}} + iq_{{[2j+2]}}, \,\,\, k^c_{{[2j+1:2j+2]}} = k_{{[2j+1]}} + ik_{{[2j+2]}} \in \mathbb{Z}$ be the 2-dimensional complex representations of pairs of coordinates $q_{[2j+1:2j+2]}$ and $k_{[2j+1:2j+2]}$ respectively, and denote their complex inner product with $h_{j} = q^c_{{[2j+1:2j+2]}}\overline{k^c_{{[2j+1:2j+2]}}}$. In addition, consider the rotation matrix $\mathbf{R}^d_{\Theta,\Delta}$:
$$\mathbf{R}^d_{\Theta,\Delta} = \begin{pmatrix}
    \cos(\Delta\theta_0) & -\sin(\Delta\theta_0) & 0 & 0 & \cdots & 0 \\
    \sin(\Delta\theta_0) & \cos(\Delta\theta_0) & 0 & 0 & \cdots & 0 \\
    0& 0 & \cos(\Delta\theta_1) & -\sin(\Delta\theta_1) & \cdots & 0\\
    0 & 0 & \sin(\Delta\theta_1) & \cos(\Delta\theta_1) & \cdots & 0\\
    \vdots & \vdots & \vdots & \vdots & \ddots & \vdots \\
    0  & 0 & 0 & 0 \cdots &\cos(\Delta\theta_{\frac{d}{2}-1}) & -\sin(\Delta\theta_\frac{d}{2}-1) \\
    0  & 0 & 0 & 0 \cdots &\sin(\Delta\theta_{\frac{d}{2}-1}) &\cos(\Delta\theta_\frac{d}{2}-1) 
    
\end{pmatrix}$$
Then, RoPE is defined as follows:
\begin{definition}[RoPE]\label{RoPE_orig_def}
\begin{flalign}\label{RoPE_orig}
    && S_r(\Delta) = q^T \mathbf{R}^d_{\Theta,\Delta} k=\mathrm{Re}\left[\sum_{j=0} ^{d/2-1} h_{j} e^{i \Delta \theta_j} \right] &&
    \end{flalign}
\end{definition}
where $\theta_j = (10^4)^{-\frac{2}{d}j}; \,\,j=0,\dots,\frac{d}{2}-1$ are the set of rotation angles for the 2D coordinate planes. The authors of RoPE in \cite{su2024roformer} also provided a theoretical upper bound for RoPE, in order to support their main claim that RoPE shows a long range decay:
\begin{definition}[RoPE's Upper Bound \cite{su2024roformer}
]\label{RUBA_def}
\begin{flalign}\label{rope_origin_ub}
    |\sum_{j=0}^{\frac{d}{2}-1}q_{[2j+1:2j+2]}\cdot k^*_{[2j+1:2j+2]}\cdot e^{i \Delta \theta_j}| \leq \max_{j}| h_{j+1} - h_j | \cdot \sum_{j=0}^{\frac{d}{2}-1}|S_{j+1}(\Delta)|; \,\,\, S_{j+1}(\Delta) = \sum_{c=0}^{j-1}e^{i\Delta \theta_c} 
\end{flalign}
\end{definition}
However, as demonstrated in Section \ref{RUBA}, (\ref{rope_origin_ub}) actually grows with the embedding dimension in a rate of at least $\sqrt{d}$, when limiting $q,k$ to be uniformly sampled from a $d-1$ unit hypersphere. As a result, (\ref{rope_origin_ub}) does not guarantee the claimed long-range decay of RoPE, calling into question whether RoPE exhibits such behavior. Later works, such as \cite{xPose}, \cite{rope_long_range_analysis}, and \cite{RoundAndRound}, empirically recognized that RoPE's long range decay is not guaranteed, which also translates into a limited ability to extrapolate, as was demonstrated in \cite{ChenShouyuan2023PI}, \cite{YaRN}, \cite{DoPE} and \cite{xPose}, to name a few. Yet, such findings are mostly empirical and experimental, which motivates expanding the existing theoretical research of RoPE's long range decay, in order to provide rigorous explanations and justifications. 

In this paper, we present a theoretical treatment of RoPE's long range decay, based on a probabilistic analysis, assuming that $\Delta$ is a uniform random variable whose support is extended to an infinite horizon. First, in Section \ref{equid_thm_section}, we show in Lemma \ref{alpha_lemma} that the first $k = \frac{d}{\gcd(8,d)}$ rotation angles of $(\theta_j)_{j=0,\dots,\frac{d}{2}-1}$, form a basis over the rational field for 
all the rest of the rotation angles $(\theta_j)_{j=0,\dots,\frac{d}{2}-1}$. Based on this finding, in Lemma \ref{kron_weyl_lemma}, we prove that the infinite sequence $(\Delta\theta_j)_{j=0,\dots,\frac{d}{2}-1}\,,\, \Delta  = 1,\dots$, uniformly fills a high-dimensional $2\pi$-normalized Torus, with respect to the normalized Haar measure. Then, in Theorem \ref{equidistribution} we state that this sequence converges to a uniform multivariate random variable on that normalized Torus.

Next, in Section \ref{rope_orig_object_analysis}, we prove in Theorem \ref{rope_origin_bounds_thm} that RoPE is a functional of a multivariate random variable on that Torus, which oscillates around 0 with a magnitude determined by the $l_2$-norm of $h_j$. We also consider a few possible joint distributions for $q$ and $k$ on a $(d-1)$-dimensional unit hypersphere, and examine their effect on RoPE's long range decay. We find that when $q$ and $k$ are drawn randomly from this sphere, RoPE scales as $\Theta(\frac{1}{\sqrt{d}})$. In particular, the oscillation attains its maximum when $q = k$, exceeding the minimal case $q \perp \!\!\! \perp k$ by a factor of $\sqrt{2}$. These theoretical results are empirically supported with simulations. In addition, we examine the special case of sampling uniformly from the standard basis of $\mathbb{R}^d$, which corresponds to one-hot embedding vectors. In this setting, we find that for randomly sampled $q$ and $k$, RoPE is $\Theta(\frac{1}{\sqrt{d}})$, whereas it is $\Theta(1)$ when $q = k$.

In Section \ref{RUBA}, we analyze RoPE's upper bound (\ref{RUBA_def}) from \cite{su2024roformer}. We show that though the limiting behavior of RoPE decreases as the dimension grows, the upper bound grows with it at a rate of $\Omega(\sqrt{d})$, when considering the uniform sample of $q$ and $k$ on a $(d-1)$-dimensional unit hypersphere, a finding we also support with simulations. Finally, in Section \ref{discussion} we summarize the results of our research, and in Section \ref{related_work} discuss their implications for relevant related works. In addition to the analysis of RoPE as a function $\Delta$, in Appendix \ref{appendix} we provide a short analysis of RoPE for large embedding dimensions, by examining the theory of lacunary trigonometric series.

\section{Equidistribution of RoPE Angles on a High-Dimensional Torus}\label{equid_thm_section}
RoPE's long range decay is examined by investigating the asymptotic behavior of (\ref{RoPE_orig_def}), when $\Delta \to \infty$. By the investigation of the asymptotic behavior of (\ref{RoPE_orig_def}), we see that both(\ref{RoPE_orig}) and (\ref{RUBA}) are sums of independent random functionals over a multi-dimensional $2\pi$ normalized Torus, hence easily providing asymptotic moments for both.

\begin{theorem}[Equidistribution of $((\theta_c)_{c=0, \dots, \frac{d}{2}-1})$ on a high-dimensional Torus]\label{equidistribution}\mbox{}\\
    \noindent Consider $\boldsymbol{\alpha} = \left((10^4)^{-\frac{2}{d}c}\right)_{c=0,...,k-1}$, a sub-sequence of $(\theta_c)_{c=0,...,\frac{d}{2}-1}$, with $\theta_c = (10^4)^{-\frac{2}{d}c}$ and $k = \frac{d}{\gcd(8,d)}$. Define $x(\Delta) = \Delta \boldsymbol{\alpha} \,  (\mathrm{mod} \, 2\pi)$ as its translation sequence.\\
    In addition, define the high-dimensional Torus $\mathbb{T}^k = \mathbb{R}^k/(2 \pi \mathbb{Z})^k$, and consider the following measures on it:
    \begin{enumerate}
        \item $d\mu(x) = \bigotimes_{c=0}^{k-1}d\mu_c(x_c) = \frac{1}{(2\pi)^k}dx_0,...dx_{k-1},$
        \item $\nu_T = \frac{1}{T}\sum_{\Delta = 1}^T\delta_{x(\Delta)}(L)$ for any region $L \in \mathbb{T}^k$, where $\delta_z(L)$ is the Dirac measure evaluated on the region $L$
    \end{enumerate}
    
    \noindent Let $U_T \sim\text{Uniform}\{1,\dots,T\}$ be a discrete uniform random variable. Define $X_T = U_T \boldsymbol{\alpha} \, (\text{mod } 2\pi)  \allowbreak \sim \nu_T$, and let
    $X\sim \text{Uniform}_{\mu}(\mathbb{T}^k)$ be a continuous random variable. Then:
    \begin{itemize}
        \item For any continuous test function $f \in C(\mathbb{T}^k)$, the k-th moment of $f$ under the measure $\nu_T$ satisfies: $\lim_{T \to \infty}\mathbb{E}_{v_{T}}[f^k] = \mathbb{E}_\mu[f^k]$
        \item $\nu_T \overset{w}{\rightarrow} \mu \quad \text{as } T \rightarrow \infty$
        \item 
        $X_T \overset{d}{\rightarrow} X \quad \text{as } T \rightarrow \infty$
    \end{itemize}
    
\end{theorem}



First, we prove the Lemma that $\boldsymbol{\alpha}$ forms a basis for $(\theta_c)_{c=0,\dots,\frac{d}{2}-1}$ over the field of rationals $\mathbb{Q}$. Then, we use that finding to prove another Lemma that $\lim_{T \to \infty}\frac{1}{T} \sum_{\Delta = 1}^T f(x(\Delta)) = \int_{\mathbb{T}^k}f(x)d\mu(x)$ according to Kronecker-Weyl's equidistribution theorem. Finally, we use the latter finding to invoke Portmanteau theorem to prove the Theorem \ref{equidistribution}.

\begin{lemma}[$\boldsymbol{\alpha}$ as a vector of base frequencies for $(\theta_c)_{j=0,\dots,\frac{d}{2}-1}$]\label{alpha_lemma}\mbox{}\\
Assume $(\theta_c)_{c=0,...,\frac{d}{2}-1} = \left((10^4)^{-\frac{2}{d}c}\right)_{c=0,...,\frac{d}{2}-1}$ where $d$ is an even positive integer. Then, the sub-sequence $\boldsymbol{\alpha} = (1, (10^4)^{-\frac{2}{d}}, ..., (10^4)^{-\frac{2}{d}(k-1)}) \in \mathbb{R}^k, \, \mathrm{s.t:} \,\,\, k = \frac{d}{gcd(8,d)}$, is linearly independent over the field of rational numbers $\mathbb{Q}$, and provides a vector of base frequencies for $(\theta_c)_{c=0,...,\frac{d}{2}-1}$ in that field.
\end{lemma}

\begin{labeledproof}[Proof of Lemma \ref{alpha_lemma}]{prf:alpha_lemma}\mbox{}\\
Set $\alpha = (10^4)^{-2/d}$, then:
\begin{flalign*}
    (\theta_j)_{j = 0,\dots,\frac{d}{2}-1} & = \left(1, \alpha^1, \alpha^2,...,\alpha^{\frac{d}{2}-1}\right) \\ 
    & = \left( (10^4)^{0}, (10^4)^{-\frac{2}{d}}, (10^4)^{-\frac{4}{d}}, (10^4)^{-\frac{6}{d}}, \dots, (10^4)^{-\frac{2}{d}(\frac{d}{2}-1)} \right) &&\\ 
    & = \left( 1, (10^8)^{-\frac{1}{d}}, (10^8)^{-\frac{2}{d}}, \dots, (10^8)^{-\frac{1}{d}(\frac{d}{2}-1)} \right)
\end{flalign*}
and $\boldsymbol{\alpha} = \left(1, \alpha^1, \alpha^2,...,\alpha^{k-1}\right)$. Consider $\boldsymbol{\alpha}$ as a sequence of $k$ vectors in $\mathbb{R}$, and define $g = GCD(8,d)$. Then we can represent the numerator and denominator of the power of $\alpha$ as a product of $g$ and the coprime integers $k$ and $m$ (i.e., $k$ and $m$ do not share a common divisor other than 1):
$$\alpha = 10^{-8/d} \iff \alpha = 10^{-\frac{g \cdot m}{g \cdot k}} \iff \alpha^k = 10^{-m}$$
Define $P(x) = x^k - 10^{-m}$. $P(x)$ is the minimal polynomial of $\alpha$, since it is monic, $P(\alpha) = 0$ and it is irreducible over $\mathbb{Q}$, as it cannot be factored into lower degree polynomials with rational coefficients, due to the fact that $m$ and $k$ are coprime.
Based on this result, we can prove the linear independence of the vectors in $\boldsymbol{\alpha}$ over the rationals field $\mathbb{Q}$. Define $\mathbb{Q}(\alpha)$ as the field extension of $\mathbb{Q}$. It is a known algebraic result that the degree of $\mathbb{Q}(\alpha)$ over $\mathbb{Q}$ equals the degree of the minimal polynomial $P(x)$:
$$ \text{deg}[\mathbb{Q}(\alpha): \mathbb{Q}] = \text{deg}[P(x)] = k$$
Thus, $\mathbb{Q}(\alpha)$ is a vector space over the field of rational $\mathbb{Q}$ of dimension $k$. In addition, the set of consecutive powers up to degree $k-1$ of $\alpha$, which are exactly the vectors in $\boldsymbol{\alpha}$, forms a basis for $\mathbb{Q}(\alpha)$. We Prove linear independence by contradiction: 
\begin{quote}
    Suppose $\boldsymbol{\alpha}$ is linearly dependent over $\mathbb{Q}$. Thus, there must be a set of rational coefficients $c_0,c_1,...,c_{k-1} \in \mathbb{Q}$, not all zero, s.t:
    $$c_0\cdot 1 + c_1 \cdot \alpha + c_2 \cdot \alpha^2 + \dots + c_{k-1} \cdot \alpha^{k-1} = 0$$
    However, in such a case, $\alpha$ must be a root of the non-zero polynomial:
    $$H(x) = c_{k-1} \cdot x^{k-1} + \dots + c_1 \cdot x + c_0 \cdot 1$$
    Which has degree at most $k-1$, whereas the minimal polynomial of $\alpha$, $P(x)$, is of degree $k$. Since $\text{deg}(P(x)) > \text{deg}(H(x))$, the statement $H(x) = 0$ violates the minimality of $P(x)$, leading to a contradiction. 
    Thus, the only solution for $H(x) = 0$ is by setting all the coefficients to 0, which is equivalent to the linear independence of the set $\{1, \alpha, \dots, \alpha^{k-1}\}.$
\end{quote}
Thus, $\boldsymbol{\alpha}$ is linearly independent over $\mathbb{Q}$, and it is easy to see that it provides a basis for $(\theta_j)_{j=0,\dots,\frac{d}{2}-1}$ in that field.
\end{labeledproof}
In order to illustrate the construction of $(\theta_j)_{j=0,\dots,\frac{d}{2}-1}$ based on $\boldsymbol{\alpha}$, we share two simple examples: 
\begin{enumerate}
    \item $d = 8 \Rightarrow k = 1$. Thus, in each additional power, we meet a rational number or a product of a previous term. As a result, for $d = 8$ we have a fully independent sequence:
    $$(1, \frac{1}{10}, \frac{1}{100}, \frac{1}{1000}) $$
    \item $d = 32 \Rightarrow k=4$. meaning that for every 4 consecutive powers we encounter a product of a previous number by a rational number:
    \begin{flalign*}
    & \hspace*{-1cm}
    \begin{matrix}
    (&1, & (10^8)^{-1/32}, &(10^8)^{-1/16}, & (10^8)^{-3/32}, \\
    &(10^8)^{-1/8} \cdot 1, &(10^8)^{-1/8}\cdot (10^8)^{-1/32}, &(10^8)^{-1/8}\cdot (10^8)^{-1/16}, &(10^8)^{-1/8}\cdot(10^8)^{-3/32}, \\
    &(10^8)^{-2/8} \cdot 1, &(10^8)^{-2/8}\cdot (10^8)^{-1/32}, &(10^8)^{-2/8}\cdot (10^8)^{-1/16}, &(10^8)^{-2/8}\cdot(10^8)^{-3/32},  \\
    &(10^8)^{-3/8} \cdot 1, &(10^8)^{-3/8}\cdot (10^8)^{-1/32}, &(10^8)^{-3/8}\cdot (10^8)^{-1/16}, &(10^8)^{-3/8}\cdot(10^8)^{-3/32} ) 
     \\\\
    = 
    (&1, &(10^8)^{-1/32}, & (10^8)^{-1/16}, &(10^8)^{-3/32}, \\
    &(10)^{-1} \cdot 1, &(10)^{-1}\cdot (10^8)^{-1/32}, &(10)^{-1}\cdot (10^8)^{-1/16}, &(10)^{-1}\cdot(10^8)^{-3/32},  \\
    &(10)^{-2} \cdot 1, & (10)^{-2}\cdot (10^8)^{-1/32}, & (10)^{-2}\cdot (10^8)^{-1/16}, &(10)^{-2}\cdot(10^8)^{-3/32}, \\
    &(10)^{-3} \cdot 1, &(10)^{-3}\cdot (10^8)^{-1/32}, &(10)^{-3}\cdot (10^8)^{-1/16}, &(10)^{-3}\cdot(10^8)^{-3/32})
    \end{matrix} &&
    \end{flalign*}
\noindent We can see that each row is a product of the basis angles $\boldsymbol{\alpha}$ by a rational power.
\end{enumerate}

\begin{lemma}[$x(\Delta)$ Equidistribution on $\mathbb{T}^k$]\label{kron_weyl_lemma}\mbox{}\\
    Let $x(\Delta)$ be the translation sequence of $\boldsymbol{\alpha}$ defined as follows:
        $$x(\Delta) = \Delta \boldsymbol{\alpha} \,  (\mathrm{mod} \, 2\pi) = \left( \Delta , \Delta  (10^4)^{-\frac{2}{d}}, \Delta  (10^4)^{-\frac{4}{d}}, \dots, \Delta (10^4)^{-\frac{2}{d}(k-1)} \right) \, (\mathrm{mod} \, 2\pi), \,\, \Delta = 1,\dots,$$ and $\mathbb{T}^k = \mathbb{R}^k/(2 \pi \mathbb{Z})^k$ be a Torus equipped with the unique normalized Haar measure $\mu$:
        $$d\mu(x) = \bigotimes_{c=0}^{k-1}d\mu_c(x_c) = \frac{1}{(2\pi)^k}dx_0,...dx_{k-1},$$
        Then $x(\Delta)$
        is equidistributed with respect to $\mu$ on $\mathbb{T}^k$.\\
        In addition, for any continuous test function $f \in C(\mathbb{T}^k)$, the function space of  continuous real-valued functions on the torus $\mathbb{T}^k$, we have that:
        \begin{align}\label{KWeyl_empirical_torus}
        && \lim_{T \to \infty}\frac{1}{T} \sum_{\Delta = 1}^T f(x(\Delta)) = \int_{\mathbb{T}^k}f(x)d\mu(x)&& 
        \end{align}
\end{lemma}

\begin{labeledproof}[Proof of Lemma \ref{kron_weyl_lemma}]{prf:kron_weyl_lemma}\mbox{}\\
The lemma is a direct result of Kronecker-Weyl's Equidistribution Theorem. Since $\boldsymbol{\alpha}$ is linearly independent over $\mathbb{Q}$, according to \textit{Kronecker-Weyl's Equidistribution Theorem}, the continuous translation sequence $$x(\Delta) = \Delta \boldsymbol{\alpha} \,  (\mathrm{mod} \, 2\pi), \,\, \Delta = 1,\dots,$$ is equidistributed with respect to the unique normalized Haar measure $\mu$ on the torus $\mathbb{T}^k = \mathbb{R}^k/(2 \pi \mathbb{Z})^k$:
$$d\mu(x) = \bigotimes_{c=0}^{k-1}d\mu_c(x_c) = \frac{1}{(2\pi)^k}dx_0,...dx_{k-1}$$
with the probability space $(\mathbb{T}^k, \mathcal{B}(\mathbb{T}^k), \mu)$, where $\mathcal{B}$ is the Borel $\sigma$-algebra on $\mathbb{T}^k = (\mathbb{R}/2 \pi \mathbb{Z})^k$. In addition, for any continuous test function $f \in C(\mathbb{T}^k)$ we have that
\begin{align}\label{KWeyl_expectation}
&&\lim_{T \to \infty}\frac{1}{T} \sum_{\Delta = 1}^T f(x(\Delta)) = \int_{\mathbb{T}^k}f(x)d\mu(x)&
\end{align}
\end{labeledproof}
Based on the results of Lemmas \ref{alpha_lemma} and \ref{kron_weyl_lemma}, we proceed to prove Theorem \ref{equidistribution}, using Portmanteau theorem:
\begin{labeledproof}[Proof of Theorem \ref{equidistribution}]{portmantau_proof}\mbox{}\\
Define $\nu_T$ as a discrete probability measure for a finite horizon $T$ on the torus $\mathbb{T}^k$, that assigns an equal weight of $\frac{1}{T}$ for each of the first $T$ points in the sequence $\left(x(\Delta)\right)_{\Delta = 1,...,T}$. For any region $L \in \mathbb{T}^k$,  the probability that $x(\Delta)$ occupies it is given by:
$$ \nu_T = \frac{1}{T}\sum_{\Delta = 1}^T\delta_{x(\Delta)}(L)$$
where $\delta_z(L)$ is the Dirac measure evaluated on the set $L$. Then obviously, for any continuous test function $f \in C(\mathbb{T}^k)$:
$$\mathbb{E}_{\nu_T}[f(x(\Delta))] = \frac{1}{T}\sum_{\Delta = 1}^{T}f(x(\Delta))$$
According to (\ref{KWeyl_expectation}), for any continuous test function $f \in C(\mathbb{T}^k)$, the k-th moment $\mu^k(\cdot )$ of $f$ under the measure $\nu_T$ satisfies:  
\begin{align}\label{equality_of_exp}
    &\lim_{T \to \infty}\mathbb{E}_{v_{T}}[f^k] = \mathbb{E}_\mu[f^k]
\end{align}
Therefore, according to the Portmanteau Theorem, (\ref{equality_of_exp}) is equivalent to the following:

\begin{enumerate}
    \item $\nu_T \overset{w}{\rightarrow} \mu$
    \item $X_T \overset{d}{\rightarrow} X$
\end{enumerate}
\end{labeledproof}

\section{Long-Range Decay Analysis of RoPE}\label{rope_orig_object_analysis}

For the study of RoPE's long range decay, we  examine its moments under the measures we place on $\Delta$ and $q, k$. In the following definition, we provide the general notation for the marginal and joint distributions of $q$ and $k$, which are considered in our analysis:

\begin{definition}[$q,k$ Probabilistic Measures]\label{prob_measures}    
\end{definition}
    \begin{enumerate}
        \item $q, k$ Uniformly sampled on a $(d-1)$ -dimensional unit hypersphere
        \begin{enumerate}
            \item Denote $\gamma_{q'}, \gamma_{k'}$ as the marginal distributions of $q',k' \sim N(0,1)^d$, and $\gamma_{q',k'}$ as their joint distribution, which is defined as follows:
            $$\begin{pmatrix}
                q' \\
                k'
            \end{pmatrix} \sim N \left( \begin{pmatrix}
                0\\
                0
            \end{pmatrix} \begin{pmatrix}
                I_d & \mathbf{D}\\
                \mathbf{D}^T & I_d
            \end{pmatrix} \right), \mathbf{D} = \text{Cov}(q',k')$$
            Compactly, this is denoted by:
            $$\begin{pmatrix}
                {q'}^T & {k'}^T 
            \end{pmatrix} \sim N(0_{2d},\mathbf{\Sigma}_{q,k}^{2d\times 2d})$$
            \item Accordingly, denote the marginal distribution of $h'_j, \, j=0,...,\frac{d}{2}-1$ with $\gamma_{h'_j}$, and their joint distribution as $\gamma_{\mathbf{h'}}$
            \item Denote $\eta_q, \eta_{k}$ as the marginal distributions of $q_m = \frac{q'}{||q'||}, k_n = \frac{k'}{||k'||}$, and their joint distribution with $\eta_{q,k}$
            \item Accordingly, denote the marginal distribution of $h_j, \, \, j=0,\dots,\frac{d}{2}-1$ to be $\eta_{h_j}$, and their joint distribution as $\eta_{\mathbf{h}}$
        \end{enumerate}
        \item $q, k$ Uniformly sampled from the standard basis of $\mathbb{R}^d$
        \begin{enumerate}
            \item Denote $\zeta$ as the marginal distribution of $q,k {\sim} U(\{e_1,...,e_d\})$
        \end{enumerate}
\end{enumerate}

We start with a simple case: a uniform random sample of $q, k \sim \eta_{q, k}$ over a $(d-1)$-dimensional unit sphere in $\mathbb{R}^d$. Given some relative distance $\Delta$ between $q$ and $k$, we analyze RoPE's expected values by conditioning on $\Delta$:
\begin{align}\label{rope_lrd_cond}
  &&\mathbb{E}_{\eta_{q_m,k_n}}[S_r(\Delta)\mid\Delta] = \mathbb{E}_{\eta_{q_m,k_n}}[q^T \mathbf{R}^d_{\Theta,\Delta} k\mid \Delta]&
\end{align}
According to Lemma \ref{radial_angular_independence} the radial part of $q',k'$ is independent of its angular part, hence we can simplify the calculations of the moments significantly, since:
\begin{gather}\label{rope_lrd_rad_ang_dec}
     q^T \mathbf{R}^d_{\Theta,\Delta} k = \frac{{q'}^T}{|| q' ||} \mathbf{R}^d_{\Theta,\Delta} \frac{k'}{|| k' ||} \iff (|| q' || \cdot || k' ||) (q^T \mathbf{R}^d_{\Theta,\Delta} k) = {q'}^T \mathbf{R}^d_{\Theta,\Delta} k' \nonumber \\
     \Rightarrow \mathbb{E}_{\gamma_{q',k'}}[(|| q' || \cdot || k' ||)]\cdot \mathbb{E}_{\eta_{q,k}}[q^T \mathbf{R}^d_{\Theta,\Delta} k\mid \Delta] = \mathbb{E}_{\gamma_{q',k'}}[{q'}^T \mathbf{R}^d_{\Theta,\Delta} k'\mid \Delta] \nonumber\\
     \iff \mathbb{E}_{\eta_{q,k}}[q^T \mathbf{R}^d_{\Theta,\Delta} k\mid \Delta] = \frac{\mathbb{E}_{\gamma_{q',k'}}[q'^T \mathbf{R}^d_{\Theta,\Delta} k'\mid \Delta]}{\mathbb{E}_{\gamma_{q',k'}}[(|| q' || \cdot || k' ||)]} 
\end{gather}
Using total expectation, we can easily calculate the numerator of the LHS of (\ref{rope_lrd_rad_ang_dec}):
\begin{align}\label{rope_lrd_indp_1st_mom}
    \mathbb{E}_{\gamma_{q',k'}}[q'^T \mathbf{R}^d_{\Theta,\Delta} k'\mid \Delta] &= \mathbb{E}_{k'}[\mathbb{E}_{q'}[q'^T \mathbf{R}^d_{\Theta,\Delta} k']\mid \Delta] = \mathbb{E}_{k'}[\mathbb{E}_{q'}[q'^T] \mathbf{R}^d_{\Theta,\Delta} k'\mid \Delta] = \mathbb{E}_{k'}[0 \mid \Delta] = 0 
\end{align}
From the above finding, we see that regardless of $\Delta$, RoPE is expected to vanish when $q \perp \!\!\! \perp k$. As a result, we find that $\mathbb{V}_{\gamma_{q',k'}}[q'^T \mathbf{R}^d_{\Theta,\Delta} k'\mid \Delta] = \mathbb{E}_{\gamma_{q',k'}}[(q'^T \mathbf{R}^d_{\Theta,\Delta} k')^2\mid \Delta]$, which simplifies further calculations. Furthermore, according to (\ref{rope_lrd_rad_ang_dec}), the second moment of (\ref{rope_lrd_cond}) is simply: 
$\mathbb{E}_{\gamma_{q',k'}}[\left(q'^T \mathbf{R}^d_{\Theta,\Delta} k'\right)^2\mid \Delta]\, / \,\mathbb{E}_{\gamma_{q',k'}}[\left(|| q' || \cdot || k' || \right)^2] $.
We begin with the numerator:
\begin{align}
 \mathbb{V}_{\gamma_{q',k'}}[q'^T \mathbf{R}^d_{\Theta,\Delta} k'\mid \Delta] &  \underset{\substack{\text{Total} \\ \text{Variance}}}{=} \mathbb{E}_{k'}[\mathbb{V}_{q'}[(q'^T \mathbf{R}^d_{\Theta,\Delta} k'\mid \Delta) \mid k']] + \mathbb{V}_{k'}[\mathbb{E}_{q'}[(q'^T \mathbf{R}^d_{\Theta,\Delta} k'\mid \Delta) \mid k']] \\ &\underset{\text{(\ref{rope_lrd_indp_1st_mom})}}{=} \mathbb{E}_{k'}[\mathbb{V}_{q'}[(q'^T \mathbf{R}^d_{\Theta,\Delta} k' \mid \Delta) \mid k']] \nonumber \\
 &  = \mathbb{E}_{k'}[(\mathbf{R}^d_{\Theta,\Delta} k')^T \mathbb{V}_{q'}[({q'}^T \mid \Delta)](\mathbf{R}^d_{\Theta,\Delta} k')] = \mathbb{E}_{k'}[(\mathbf{R}^d_{\Theta,\Delta} k')^T I_d(\mathbf{R}^d_{\Theta,\Delta} k')] \nonumber \\
 & = \mathbb{E}_{k'}[Tr((\mathbf{R}^d_{\Theta,\Delta} k')^T (\mathbf{R}^d_{\Theta,\Delta} k'))] = Tr((\mathbf{R}^d_{\Theta,\Delta}) ^T (\mathbf{R}^d_{\Theta,\Delta}) \mathbb{E}_{k'}[k' {k'}^T]) \nonumber \\
 & = Tr((\mathbf{R}^d_{\Theta,\Delta}) ^T (\mathbf{R}^d_{\Theta,\Delta}) \cdot I_d) = Tr((\mathbf{R}^d_{\Theta,\Delta})(\mathbf{R}^d_{\Theta,\Delta})^T) = || \mathbf{R}^d_{\Theta,\Delta}||^2_F = d
\end{align}
The last step is due to the fact that $\mathbf{R}^d_{\Theta,\Delta}$ is a $\frac{d}{2}$ block diagonal rotation matrix, such that:
$$\forall j = 1,...,d: (\mathbf{R}^d_{\Theta,\Delta})(\mathbf{R}^d_{\Theta,\Delta})^T_{j,j} = \cos(\Delta \theta_j)^2 + \sin^2(\Delta \theta_j) = 1$$ 
Continuing with the denominator:
\begin{align}
\mathbb{E}_{\gamma_{q',k'}}[|| q' ||^2 \cdot || k' ||^2] \underset{q' \perp \!\!\! \perp k'}{=}  \mathbb{E}_{q'}[|| q' ||^2]\mathbb{E}_{k'}[|| k' ||^2] \underset{|| q' ||^2,|| k' ||^2 \sim \chi^2_d }{=} d^2
\end{align}
Finally, we find that the second moment of (\ref{rope_lrd_cond}) is:
\begin{align}
  && \mathbb{E}_{\eta_{q,k}}[(q^T \mathbf{R}^d_{\Theta,\Delta} k)^2 \mid \Delta] = \frac{d}{d^2} = \frac{1}{d} &
\end{align}
Thus, in this scenario RoPE is expected to oscillate around 0 in a order of $\Theta(\frac{1}{\sqrt{d}})$, independently of $\Delta$. This finding is not surprising, since in expectation, the inner product of a pair of vectors sampled uniformly at random vanishes, a fact that was also mentioned in \cite{RoundAndRound}. As a result, this scenario is not of high interest for the analysis of RoPE's long range decay. In contrast, different dependence structures between $q',k' \sim \gamma_{q',k'}$ s.t $\mathbf{D} \neq 0$, should be considered for further analysis, since  $\mathbb{E}_{\eta_{q_m,k_n}}[q_m^T \mathbf{R}^d_{\Theta,\Delta} k_n \mid \Delta]$ is not guaranteed to vanish and share depends on $\Delta$:
\begin{flalign*}
 \mathbb{E}_{\eta_{q_m,k_n}}[q_m^T \mathbf{R}^d_{\Theta,\Delta} k_n \mid \Delta] & = \mathbb{E}_{\eta_{q_m,k_n}}[Tr(q_m^T \mathbf{R}^d_{\Theta,\Delta} k_n) \mid \Delta] = \mathbb{E}_{\eta_{q_m,k_n}}[Tr( \mathbf{R}^d_{\Theta,\Delta} k_n q_m^T) \mid \Delta] \\
& = Tr( \mathbf{R}^d_{\Theta,\Delta} \cdot \mathbb{E}_{\eta_{q_m,k_n}}[k_n q_m^T \mid \Delta]) = Tr( \mathbf{R}^d_{\Theta,\Delta} \cdot D^T) 
\end{flalign*}
One such option is setting $D = I_{d \times d}$, which leads to $q = k$, where it is obvious that $\newline \mathbb{E}_{\eta_{q_m,k_n}}[q_m^T \mathbf{R}^d_{\Theta,\Delta} k_n \mid \Delta] \neq 0$, and that RoPE's moments heavily depend on $\Delta$. By assuming an empirical measure on $\Delta$, we can rely on the findings of Theorem \ref{equidistribution}, and study RoPE's long range decay in these scenarios:

\begin{theorem}[RoPE's Long Range Decay Bounds]\label{rope_origin_bounds_thm}\mbox{}\\
Consider RoPE (\ref{RoPE_orig}) and the empirical measure $\nu_T$ on $\Delta$, as was defined in Theorem \ref{equidistribution}. Then:
\begin{enumerate}
    \item For any $q$, $k$:\\
    $\displaystyle \lim_{T \to \infty}\mathbb{E}_{ \nu_T}\left[ \mathrm{Re}\left(\sum_{j=0}^{\frac{d}{2}-1}h_{j} \cdot e^{i\Delta\theta_j}\right) \middle| \, h_j  \right] = 0$\refstepcounter{equation}\label{eq:1st_moment_ro}\hfill (\theequation)
    \item $\displaystyle \lim_{T \to \infty}\mathbb{E}_{ \nu_T}\left[ \left(\mathrm{Re}\left(\sum_{j=0}^{\frac{d}{2}-1}h_{j} \cdot e^{i\Delta\theta_j}\right)\right)^2 \middle| \, h_j  \right] = \sum_{j=0}^{\frac{d}{2}-1} |h_{j}|^2 $ \refstepcounter{equation}\label{eq:2nd_moment_ro_gen}\hfill (\theequation)
    \item In addition, suppose $q$ and $k$ follow one of the joint distributions according to Definition \ref{prob_measures}. Then:
    \begin{enumerate}
        \item For $q$ and $k$ with a joint distribution $\eta_{q,k}$:
       $$ \frac{1}{d} \le \lim_{T \to \infty}\mathbb{E}_{\eta_{\boldsymbol{h}},\nu_T}\left[\left( \mathrm{Re}\left(\sum_{j=0}^{\frac{d}{2}-1}h_{j} \cdot e^{i\Delta\theta_j}\right) \right)^2 \right] \leq  \frac{2}{2+d} \underset{\text{For large } d}{\approx} \frac{2}{d}$$\refstepcounter{equation}\label{eq:2nd_moment_ro}\hfill (\theequation)\\
       where the upper bound is attained when $q=k$ and the lower bound when $q \perp \!\!\! \perp k$.
       \item For $q, k \sim \zeta$: 
        $$\lim_{T \to \infty}\mathbb{E}_{\zeta,\nu_T}\left[\left( \mathrm{Re}\left(\sum_{j=0}^{\frac{d}{2}-1}h_{j} \cdot e^{i\Delta\theta_j}\right) \right )^2 \right] = \begin{cases}
        1 & if \quad q=k \\
        \frac{1}{d} & if \quad q \perp \!\!\! \perp k \end{cases}$$\refstepcounter{equation}\label{eq:2nd_moment_ro_ohot}\hfill (\theequation)
    \end{enumerate}
\end{enumerate}
\end{theorem}

\begin{labeledproof}[Proof of Theorem \ref{rope_origin_bounds_thm}]{prf:rope_origin_lrd}\mbox{}
    \begin{center}
        \underline{First Moment Analysis}    
    \end{center}
    Consider $\displaystyle \sum_{j=0}^{\frac{d}{2}-1} h_j e^{i\Delta\theta_j}$. Let $a_j = 10^{-8\lfloor \frac{j}{k} \rfloor}$. Then based on Theorem \ref{equidistribution}, we can rewrite  $\sum_{j=0}^{\frac{d}{2}-1} h_j e^{i\Delta\theta_j}$ in terms of  $\boldsymbol{\alpha}$, and use asymptotic analysis to find the limit of $\mathbb{E}_{\nu_T}\left[ \sum_{j=0}^{\frac{d}{2}-1} h_j e^{i\Delta\theta_j} \right]$ in $\Delta$:
    \begin{flalign}\label{1st_moment_exp_sum}
    &\lim_{T \to \infty}\mathbb{E}_{\nu_T} \left[\sum_{j=0}^{\frac{d}{2}-1}h_j e^{i\Delta\theta_j} \mid h_j \right] = \lim_{T \to \infty}\sum_{j=0}^{\frac{d}{2}-1}\mathbb{E}_{\nu_T} \left[h_j e^{i\Delta a_j \alpha_{(\text{j mod k})}} \mid h_j \right] && \\ 
    & = \lim_{T \to \infty}\sum_{b=0}^{k} \sum_{u=0}^{\frac{d}{2k}}  h_{b+u} \mathbb{E}_{\nu_T}\left[e^{i  a_u \Delta\alpha_b} \right] \nonumber 
    \underset{\text{Theorem \ref{equidistribution}}}{=} \sum_{b=0}^{k}\sum_{u=0}^{\frac{d}{2k}} h_{b+u} \mathbb{E}_{\mu}\left[ e^{i a_u x_b} \right] && \\
    & = \sum_{b=0}^{k}\sum_{u=0}^{\frac{d}{2k}} h_{b+u} \int_{x_b}e^{i a_u x_b}d(\mu)  \underset{\substack{x_{w} \perp x_{z} \nonumber  \forall z \neq w}}{=} \sum_{b=0}^{k}\sum_{u=0}^{\frac{d}{2k}} h_{b+u} \int_{0}^{2\pi} e^{i a_u x_b}\frac{d(x_b)}{2\pi} && \\
    & = \sum_{b=0}^{k}\sum_{u=0}^{\frac{d}{2k}} h_{b+u} \cdot 0 = 0 \nonumber  \Rightarrow \lim_{T \to \infty}\mathbb{E}_{ \nu_T}\left[ \mathrm{Re}\left(\sum_{j=0}^{\frac{d}{2}-1}h_{j} \cdot e^{i\Delta\theta_j}\right) \middle| \, h_j  \right] = 0 &&
    \end{flalign}
    where the last step is a result of integrating a complex exponential number with an irrational power on $[0, 2\pi]$. Due to the independence between $\Delta$ and $h_j$, the result is true for any $q,k$, regardless of their joint distribution. Furthermore, even when considering the average case $\sum_{j=0}^{\frac{d}{2}-1}h_{j} \cdot e^{i\Delta\theta_j}$ with the joint distribution of $\boldsymbol{h}$ and $\Delta$ we find the same result. Below is a demonstration with the measure $\eta_{h_j}$: 
    \begin{flalign}\label{1st_moment_rop_orig_indp}
        \lim_{T \to \infty}\mathbb{E}_{\eta_{\boldsymbol{h}},\nu_T}\left[\sum_{j=0}^{\frac{d}{2}-1}h_{j}  e^{i\Delta\theta_j}\right] & =  \lim_{T \to \infty}\sum_{j=0}^{\frac{d}{2}-1}\mathbb{E}_{\eta_{h_j}, \nu_T}\left[ h_{j}  e^{i\Delta \theta_j} \right] = 
        \lim_{T \to \infty}\mathbb{E}_{\eta_{h_j}, \nu_T} \left[ h_{j}  e^{i\Delta a_j \alpha_{(\text{j mod k})}} \right] \nonumber & \\
        & = \sum_{j=0}^{\frac{d}{2}-1}\mathbb{E}_{\eta_{h_j}}\left[ h_{j} \right] \lim_{T \to \infty}\mathbb{E}_{\nu_T}\left[ e^{i\Delta a_j \alpha_{(\text{j mod k})}}  \right] 
        = \sum_{j=0}^{\frac{d}{2}-1}\mathbb{E}_{\eta_{h_j}}\left[ h_{j} \right] \cdot 0 = 0 &
    \end{flalign}
    where the last step follows clearly from the derivations in (\ref{1st_moment_exp_sum}). 

    \begin{center}
        \underline{Second Moment Analysis}    
    \end{center}
    Now, consider the next representation of the asymptotic limit of the second moment of RoPE (\ref{RoPE_orig}), conditioned on $h_j$:
    $$\lim_{T \to \infty}\mathbb{E}_{ \nu_T}\left[ \left(\mathrm{Re}\left(\sum_{j=0}^{\frac{d}{2}-1}h_{j} \cdot e^{i\Delta\theta_j}\right)\right)^2 \middle| \, h_j  \right]$$
    Since $h_j$ is a complex number, we may use its polar form $h_j = |h_j|e^{i\phi_j}$ instead: 
    \begin{flalign}\label{2nd_moment_rope}
        & \lim_{T \to \infty}\mathbb{E}_{ \nu_T}\left[ \left(\mathrm{Re}\left(\sum_{j=0}^{\frac{d}{2}-1}|h_{j}|e^{i\phi_j}  e^{i\Delta\theta_j}\right)\right)^2 \middle| \, h_j  \right] = \lim_{T \to \infty}\mathbb{E}_{ \nu_T}\left[ \left(\sum_{j=0}^{\frac{d}{2}-1}\mathrm{Re}\left(|h_{j}|  e^{i\Delta\theta_j + i\phi_j}\right)\right)^2 \middle| \, h_j  \right] \nonumber\\
        & = \lim_{T \to \infty}\mathbb{E}_{ \nu_T}\left[ \left(\sum_{j=0}^{\frac{d}{2}-1}|h_{j}| \cos(\Delta\theta_j + \phi_j) \right)^2 \middle| \, h_j  \right] \nonumber\\
        & = \lim_{T \to \infty}\mathbb{E}_{ \nu_T}\left[ \sum_{j=0}^{\frac{d}{2}-1}|h_{j}|^2 \cos^2(\Delta\theta_j + \phi_j) 
        + \sum_{c_1 \neq c_2} |h_{c_1}||h_{c_2}| \cos(\Delta\theta_{c_1} + \phi_{c_1})\cos(\Delta\theta_{c_2} + \phi_{c_2}) \right] \nonumber \\ 
        & = \lim_{T \to \infty}\mathbb{E}_{ \nu_T}\left[ \sum_{j=0}^{\frac{d}{2}-1}|h_{j}|^2 \cos^2(\Delta\theta_j + \phi_j) \right]
        \\ & \qquad \qquad + \lim_{T \to \infty}\mathbb{E}_{ \nu_T}\left[\sum_{c_1 \neq c_2} |h_{c_1}||h_{c_2}| \cos(\Delta\theta_{c_1} + \phi_{c_1})\cos(\Delta\theta_{c_2} + \phi_{c_2}) \right] \nonumber \\
        & = \lim_{T \to \infty}\mathbb{E}_{ \nu_T}\left[ \sum_{b=0}^{k}\sum_{u=0}^{\frac{d}{2k}}|h_{b+u}|^2 \cos^2(a_u\Delta(\alpha_b) + \phi_{b+u}) \right] \\
        & \qquad \qquad + \sum_{c_1 \neq c_2} |h_{c_1}||h_{c_2}| \lim_{T \to \infty}\mathbb{E}_{ \nu_T}\left[\sum_{c_1 \neq c_2}  \cos(\Delta\theta_{c_1} + \phi_{c_1})\cos(\Delta\theta_{c_2} + \phi_{c_2}) \right] \nonumber \\
        & = \sum_{b=0}^{k}\sum_{u=0}^{\frac{d}{2k}}|h_{b+u}|^2 \mathbb{E}_{ \mu}\left[  \cos^2(a_u x_b + \phi_{b+u}) \right] \\
        & \qquad \qquad + \sum_{c_1 \neq c_2} |h_{c_1}||h_{c_2}| \mathbb{E}_{ \mu}\left[ \cos(x_{c_1} + \phi_{c_1})\cos(x_{c_2} + \phi_{c_2}) \right] \nonumber \\
        & \underset{(\ref{rope_2nd_moment_1st_part}) + (\ref{rope_2nd_moment_2nd_part_indp}) + (\ref{rope_2nd_moment_2nd_part_dp})} {=} \frac{1}{2}\sum_{j=0}^{\frac{d}{2}-1}|h_{j}|^2 + 0
    \end{flalign}
where the last row of (\ref{2nd_moment_rope}) is justified by equations (\ref{rope_2nd_moment_1st_part}),(\ref{rope_2nd_moment_2nd_part_indp}),(\ref{rope_2nd_moment_2nd_part_dp}): \\
For each pair of indices $u,b$, we find the following for the first summand in the LHS of (\ref{2nd_moment_rope}): 
\begin{flalign}\label{rope_2nd_moment_1st_part}
 \mathbb{E}_{ \mu}\left[ \cos^2(a_u x_b + \phi_{b+u}) \right] & = \int_0^{2\pi}\cos^2(a_u x_b +\phi_{b+u})\frac{dx_b}{2\pi} && \nonumber \\ 
 & = \frac{1}{2\pi}\left( \frac{1}{2}x +\frac{1}{4a_u}\sin(2(a_u x_b + \phi_j)) \right) \Bigg{|}_{0}^{2\pi} \nonumber &&\\
& = \frac{1}{2 \pi} (\frac{1}{2}2\pi +  \frac{1}{4a_u} ( \sin(2(a_u 2\pi + \phi_j)) - \sin(2\phi_j)) ) \underset{a_u \in \mathbb{N}^+}{=}  \frac{1}{2 \pi} (\pi  ) = \frac{1}{2} &&
\end{flalign}
Regarding the second summand in the LHS of (\ref{2nd_moment_rope}), we distinguish  two cases. 
\begin{enumerate}
    \item $x_{c_1} \perp x_{c_2}$    \begin{align}\label{rope_2nd_moment_2nd_part_indp}
    & \mathbb{E}_{ \mu}\left[ \cos(x_{c_1} + \phi_{c_1})\cos(x_{c_2} + \phi_{c_2}) \right] \underset{x_{c_1} \perp x_{c_2}}{=} \mathbb{E}_{ \mu}\left[ \cos(x_{c_1} + \phi_{c_1})\right]\mathbb{E}_{ \mu}\left[\cos(x_{c_2} + \phi_{c_2}) \right] \nonumber \\
    & = \int_0^{2\pi}\cos(x_{c_1} + \phi_{c_1})\frac{dx_{c_1}}{2\pi}\int_0^{2\pi}\cos(x_{c_2} + \phi_{c_2}) \frac{dx_{c_2}}{2\pi} = 0
    \end{align}
    \item $x_{c_1} = \gamma x_{c_2}, \gamma \in \mathbb{N}^+$
    \begin{align}\label{rope_2nd_moment_2nd_part_dp}
    & \mathbb{E}_{ \mu}\left[ \cos(x_{c_1} + \phi_{c_1})\cos(x_{c_2} + \phi_{c_2}) \right] = \frac{1}{2}\mathbb{E}_{ \mu}\biggl[ \cos(x_{c_1}(\gamma - 1) + \phi_{c_1} - \phi_{c_2}) \nonumber\\
    & \qquad \qquad \qquad \qquad \qquad \qquad \qquad + \cos(x_{c_1}(\gamma + 1) + \phi_{c_1} + \phi_{c_2}) \biggr] \nonumber \\
    & = \frac{1}{2} \left(\mathbb{E}_{ \mu}\left[ \cos(x_{c_1}(\gamma - 1) + \phi_{c_1} - \phi_{c_2})\right] + \mathbb{E}_{ \mu}\left[\cos(x_{c_1}(\gamma + 1) + \phi_{c_1} + \phi_{c_2}) \right] \right) \nonumber\\
    & = \frac{1}{2} \left( \int_0^{2\pi} \cos(x_{c_1}(\gamma - 1) + \phi_{c_1} - \phi_{c_2}) \frac{dx_{c_1}}{2\pi} + \int_0^{2\pi}  \cos(x_{c_1}(\gamma + 1) + \phi_{c_1} + \phi_{c_2}) \frac{dx_{c_1}}{2\pi}  \right) \nonumber\\
    & = \frac{1}{2} \left( \frac{1}{\gamma-1} \sin((\gamma-1)x_{c_1} + \phi_{c_1} - \phi_{c_2}) +  \frac{1}{(\gamma+1)} \sin((\gamma+1)x_{c_1} + \phi_{c_1} + \phi_{c_2}) \right) \Bigg{|}_{0}^{2\pi} = 0 
    \end{align}
\end{enumerate}

    
    Based on the results of (\ref{2nd_moment_rope}), we learn that as $\Delta \to \infty$, the second moment of (\ref{RoPE_orig}) depends solely on the $\ell_2$-norm of $h_j$, and is independent of the distance between the tokens in the sequence. This result already stands in contradiction to the long range decay claim in \cite{su2024roformer}.

    \begin{center}
        \underline{Uniformly sampled $q, k$ vectors on a $(d-1)$-dimensional unit-radius sphere}   
    \end{center}
    
    Consider the case of $q, k \sim \eta_{q,k}$ with some covariance matrix $\mathbf{D} \neq \mathbf{0}_{d \times d}$. According to (\ref{1st_moment_exp_sum}), the first moment vanishes, and as was proven in  (\ref{2nd_moment_rope}), the second moment takes the form:
    \begin{align}\label{2nd_moment_ro_dist}
    &&\lim_{T \to \infty}\mathbb{E}_{\eta_{\boldsymbol{h}}, \nu_T}\left[ \left(\text{Re}\left(\sum_{j=0}^{\frac{d}{2}-1}h_{j} \cdot e^{i\Delta\theta_j}\right)\right)^2 \right] \underset{\boldsymbol{h} \perp \!\!\! \perp \Delta}{=} \frac{1}{2}\sum_{j=0}^{\frac{d}{2}-1} \mathbb{E}_{\eta_{h_j}} \left[ |h_{j}|^2 \right] &&
    \end{align}
    For each $j$, the magnitude of $h_j$ is simplified to: 
    \begin{align}\label{hj_squared_simp}
         && |h_j|^2 = (q_{2j+1}k_{2j+1})^2 + (q_{2j+2}k_{2j+2})^2 + (q_{2j+2}k_{2j+1} )^2 + (q_{2j+1}k_{2j+2})^2 &&
    \end{align}
    Again, according to Lemma \ref{radial_angular_independence}, as the radial part of $h_j$ is independent of its angular part, we may simplify (\ref{hj_squared_simp}) as follows:
    \begin{align}\label{hj_squared_simp_norms}
        |h_j|^2 &= \frac{1}{||q'||^2||k'||^2}\left( (q'_{2j+1}k'_{2j+1})^2 + (q'_{2j+2}k'_{2j+2})^2 + (q'_{2j+2}k'_{2j+1} )^2 + (q'_{2j+1}k'_{2j+2})^2 \right) \nonumber \\ 
        & = \frac{|h'_j|^2}{||q'||^2||k'||^2} &
    \end{align}
    which allows us to calculate $\mathbb{E}_{\eta_{q,k}}[|h_j|^2]$ as the ratio of the expectations of the numerator and the denominator. We Begin with the numerator:
    \begin{align}
    \mathbb{E}_{\gamma_{q',k'}}[|h'_j|^2] & = \mathbb{E}_{\gamma_{q',k'}}\left[(q'_{2j+1}k'_{2j+1})^2 + (q'_{2j+2}k'_{2j+2})^2 + (q'_{2j+2}k'_{2j+1} )^2 + (q'_{2j+1}k'_{2j+2})^2\right] \nonumber \\
    & = \mathbb{E}_{\gamma_{q',k'}}[(q'_{2j+1}k'_{2j+1})^2] +\mathbb{E}_{\gamma_{q',k'}}[ (q'_{2j+2}k'_{2j+2})^2] \\ 
    & + \mathbb{E}_{\gamma_{q',k'}}[(q'_{2j+2}k'_{2j+1} )^2] + \mathbb{E}_{\gamma_{q',k'}}[(q'_{2j+1}k'_{2j+2})^2] 
    \end{align}
    Without loss of generality, consider only the first term in $\mathbb{E}_{\gamma_{q',k'}}[|h'_j|^2]$. Since $\mathbf{D} \neq \mathbf{0}_{d \times d}$, we know that $q'_{2j+1}|k'_{2j+1} \sim N(D_{2j+1,2j+1}k'_{2j+1}, 1 - D_{2j+1,2j+1}^2)$, so by the law of total expectation:
    $$\mathbb{E}_{\gamma_{q',k'}}[{q'}^2_{2j+1} \cdot {k'}^2_{2j+1}] = \mathbb{E}_{k'}\left[\mathbb{E}_{q'}[{q'}^2_{2j+1} \cdot {k'}^2_{2j+1} \mid {k'}_{2j+1}]\right] = \mathbb{E}_{k'}\left[{k'}^2_{2j+1} \cdot \mathbb{E}_{q'}[{q'}^2_{2j+1} \mid {k'}_{2j+1}]\right]$$
    Continue with $\mathbb{E}_{q'}[{q'}^2_{2j+1} \mid {k'}_{2j+1}]$:
   $$\mathbb{E}_{q'}[{q'}^2_{2j+1} \mid {k'}_{2j+1}] = \mathbb{V}_{q'}[{q'}^2_{2j+1} \mid {k'}_{2j+1}] + \mathbb{E}_{q'}[{q'}_{2j+1} \mid {k'}_{2j+1}]^2 = 1 - \mathbf{D}_{2j+1,2j+1}^2 + \mathbf{D}_{2j+1,2j+1}^2 \cdot {k'}^2_{2j+1}$$
   Substituting back into $\mathbb{E}_{k'}\left[{k'}^2_{2j+1} \cdot \mathbb{E}_{q'}[{q'}^2_{2j+1} \mid {k'}_{2j+1}]\right]$:
   \begin{align}\label{lrd_rope_numer_single_element}
   \mathbb{E}_{k'}\left[{k'}^2_{2j+1} (1 - \mathbf{D}_{2j+1,2j+1}^2 + \mathbf{D}_{2j+1,2j+1}^2{k'}^2_{2j+1})\right] 
   & = (1 - \mathbf{D}_{2j+1,2j+1}^2)\mathbb{E}_{k'}[{k'}^2_{2j+1}]  && \nonumber\\ 
    + \mathbf{D}_{2j+1,2j+1}^2\mathbb{E}_{k'}[{k'}^4_{2j+1}] 
   & = 1 + 2\mathbf{D}_{2j+1,2j+1}^2 &&
   \end{align}
   Substituting in $\mathbb{E}_{\gamma_{q',k'}}[|h'_j|^2]$ gives the following form:
   \begin{align}\label{lrd_rope_hj_sq_general}
   \mathbb{E}_{\gamma_{q',k'}}[|h'_j|^2] & = 4 + 2(\mathbf{D}_{2j+1,2j+1}^2 + \mathbf{D}_{2j+2,2j+2}^2 + \mathbf{D}_{2j+1,2j+2}^2 + \mathbf{D}_{2j+2,2j+1}^2) \nonumber \\ 
   & = 4 + 2|| \mathbf{D}_{[2j+1:2_j+2]} ||_F^2    
   \end{align}
   
   Thus, the $2 \times 2$ diagonals blocks of $\mathbf{D}$ dictate RoPE's oscillation magnitude around 0. In addition, considering that $q, k \sim \eta_{q_m,k_n}$, we find that:
   \begin{align}\label{lrd_rope_numer_bounds}
    && 4 \le \mathbb{E}_{\gamma_{q',k'}}[|h'_j|^2] \le 8 &
   \end{align}
   which is a direct result of the positive semi-definiteness of $\mathbf{\Sigma}_{q,k}^{2d\times 2d}$, since:
   \begin{align}\label{rope_lrd_pos_def_cond}
   && \mathbf{\Sigma}_{q,k}^{2d\times 2d} \succeq  0 \underset{\substack{\text{Schur's} \\ \text{complement}}}{\iff} \mathbf{I}_d-\mathbf{DD}^T \succeq 0 \iff \forall i: (\mathbf{I}_d-\mathbf{DD}^T)_{ii} \geq 0 \iff 1 \geq \sum_{j=1}^d\mathbf{D}_{ij}^2 &&
   \end{align}
   Based on (\ref{lrd_rope_hj_sq_general}) and (\ref{rope_lrd_pos_def_cond}), we see that $\mathbb{E}_{\gamma_{q',k'}}[|h'_j|^2]$ is maximized when $|| D_{[2j+1:2_j+2]} ||_F^2 = 2$, and minimized when $|| D_{[2j+1:2_j+2]} ||_F^2 = 0$. We can generalize this finding by defining the following sets of possible matrices of $\mathbf{D}$: \\
   Let $\mathcal{D} = \left\{\mathbf{D} \in \mathbb{R}^{d \times d} \bigg{|} \mathbf{I}_d - \mathbf{DD}^T \succeq 0 \right\}$, Then:
   \begin{enumerate}
       \item $\mathcal{D}_{max} = \left\{ \mathbf{D} \in \mathcal{D} \bigg{|} \mathbf{D}_{[2j+1:2j+2]} \in O(2) \text{ and } \mathbf{D}_{ij} =0 \text{ otherwise} \right\}$ is the maximizing group of $\mathbb{E}_{\gamma_{q',k'}}[|h'_j|^2]$, i.e: $\mathbb{E}_{\gamma_{q',k'}}[|h'_j|^2] = 8$
       \item $\mathcal{D}_{min} = \left\{ \mathbf{D} \in \mathcal{D} \bigg{|} \mathbf{D}_{[2j+1:2j+2]} = \begin{pmatrix}
           0 & 0 \\
           0 & 0
       \end{pmatrix} \right\}$ is the minimizing group of $\mathbb{E}_{\gamma_{q',k'}}[|h'_j|^2]$, i.e.:  \newline$\mathbb{E}_{\gamma_{q',k'}}[|h'_j|^2] = 4$
       \item $\mathcal{D}_{mid} = \mathcal{D} \backslash (\mathcal{D}_{max} \cup \mathcal{D}_{min})$ is within the boundaries of $\mathbb{E}_{\gamma_{q',k'}}[|h'_j|^2]$, i.e: $4 < \mathbb{E}_{\gamma_{q',k'}}[|h'_j|^2] < 8$ 
   \end{enumerate}

   Continuing with the denominator:
    \begin{align}\label{lrd_rope_deonminator}
    & \mathbb{E}_{q',k'}\left[|| q' ||^2\cdot || k' ||^2\right] = \mathbb{E}_{q',k'}\left[(\sum_{j=1}^d {q'}_j^2)\cdot (\sum_{j=1}^d {k'}^2j) \right] = \sum_{j=1}^d \sum_{c=1}^d \mathbb{E}_{q',k'}\left[ {q'}_j^2 \cdot {k'}^2_j \right] \nonumber \\
    & \underset{\text{(\ref{lrd_rope_numer_single_element})}}{=} \sum_{j=1}^d \sum_{c=1}^d (1 + 2\mathbf{D}^2_{j,c}) = d^2 + 2\sum_{j=1}^d \sum_{c=1}^d \mathbf{D}^2_{j,c} \underset{\text{(\ref{rope_lrd_pos_def_cond})}}{\Rightarrow} d^2 \le \mathbb{E}_{q',k'}\left[|| q' ||^2\cdot || k' ||^2\right] \le d^2 + 2d
    \end{align}
    where it is clear the upper bound is achieved for any $\mathbf{D} \in \mathcal{D}_{max}$, the lower bound for any $\mathbf{D} \in \mathcal{D}_{min}$, and any value between the bounds corresponds $D \in \mathcal{D}_{mid}$. Putting both (\ref{lrd_rope_deonminator}) and (\ref{lrd_rope_numer_bounds}) together, we find that:
    \begin{align}
     && \frac{1}{d} \le  \lim_{T \to \infty}\mathbb{E}_{\eta_{\boldsymbol{h}}, \nu_T}\left[ \left(\text{Re}\left(\sum_{j=0}^{\frac{d}{2}-1}h_{j} \cdot e^{i\Delta\theta_j}\right)\right)^2 \right] \le  \frac{2}{d+2} &
    \end{align}
    Here the maximum is achieved for $\mathcal{D}_{max}$ and the minimum for $\mathcal{D}_{min}$. In particular,  $q=k$ implies $\mathbf{D} \in \mathcal{D}_{max}$, whereas $q \perp \!\!\! \perp k$ implies $\mathbf{D} \in \mathcal{D}_{min}$, hence: \begin{align}\label{eq:2nd_moment_expected_exponential}
        && \lim_{T \to \infty}\mathbb{E}_{\eta_{\boldsymbol{h}}, \nu_T}\left[ \left(\text{Re}\left(\sum_{j=0}^{\frac{d}{2}-1}h_{j} \cdot e^{i\Delta\theta_j}\right)\right)^2 \right] = 
            \begin{cases}
                \frac{1}{d} & \text{if } q \perp \!\!\! \perp k \\
                \frac{2}{2+d} & \text{if } q =  k
            \end{cases} &&
    \end{align} 
    
According to the results in (\ref{eq:2nd_moment_expected_exponential}), when assuming some general joint distribution $q,k \sim \eta_{q,k}$, RoPE (\ref{RoPE_orig}) is asymptoticly $\Theta(\frac{1}{\sqrt{d}})$, which contradicts the guaranteed decay of RoPE in \cite{su2024roformer}. Furthermore, if we let $q,k$ be a pair of unnormalized vectors uniformly scattered around the embedding space, we expect (\ref{RoPE_orig}) to be $\Theta(\sqrt{d})$. Regardless of that, for large $d$ values,  the oscillation around 0 is approximately $\sqrt{2}$ stronger when $q=k$, compared to $q \perp \!\!\! \perp k$.

\begin{center}
    \underline{Uniformly sampled $q, k$ vectors from the standard basis of $\mathbb{R}^d$}  
\end{center}

Another case of interest is that of one-hot embedding. Consider the set of all one-hot embedding vectors in a $d$ dimensional space. It is easy to see that this set is the standard basis of $\mathbb{R}^d$. Assume that $q, k \sim \zeta$, the discrete uniform distribution over the standard basis, as was defined Definition \ref{prob_measures}. Then, given $\Delta$, assuming that $q \perp \!\!\! \perp k$, we find the following moments of RoPE (\ref{rope_lrd_cond}):
\begin{flalign}\label{one_hot_indp_1st_mom}
    & \mathbb{E}_{\eta_{q,k}}[q^T \mathbf{R}^d_{\Theta,\Delta} k\mid \Delta] = \frac{1}{d^2} \left( \sum_{j=0}^{\frac{d}{2}-1}2\cos(\Delta \theta_{2j+1}) + \sum_{j=0}^{\frac{d}{2}-1} \sin(\Delta \theta_{2j+1}) + \sum_{j=0}^{\frac{d}{2}-1}\left(- \sin(\Delta \theta_{2j+1})\right) \right ) \nonumber && \\
     & \iff \mathbb{E}_{\eta_{q,k}}[q^T \mathbf{R}^d_{\Theta,\Delta} k\mid \Delta] = \frac{2}{d^2} \sum_{j=0}^{\frac{d}{2}-1}\cos(\Delta \theta_{2j+1}) \in \left[ -\frac{1}{d}, \frac{1}{d} \right] &&
\end{flalign}
\begin{align}\label{one_hot_indp_var}
    \mathbb{V}_{\eta_{q,k}}[q^T \mathbf{R}^d_{\Theta,\Delta} k\mid \Delta] &= \mathbb{E}_{\eta_{q,k}}[(q^T \mathbf{R}^d_{\Theta,\Delta} k)^2 \mid \Delta] -\mathbb{E}_{\eta_{q,k}}[q^T \mathbf{R}^d_{\Theta,\Delta} k\mid \Delta]^2 \nonumber \\
    & = \frac{1}{d^2}(\sum_{j=0}^{\frac{d}{2}-1}2\cos^2(\Delta \theta_{2j+1}) + \sum_{j=0}^{\frac{d}{2}-1}2\sin^2(\Delta \theta_{2j+1})) - (\frac{2}{d^2} \sum_{j=0}^{\frac{d}{2}-1}\cos(\Delta \theta_{2j+1}))^2 \nonumber \\ 
    & = \frac{1}{d} - (\frac{2}{d^2} \sum_{j=0}^{\frac{d}{2}-1}\cos(\Delta \theta_{2j+1}))^2 \in \left[ \frac{1}{d} -\frac{1}{d^2}, \frac{1}{d} \right]
\end{align}
Consequently, RoPE has an expected absolute magnitude of at least $\frac{1}{\sqrt{d}}$ for any $\Delta$, considering the possibility that for some $\Delta$, $\mathbb{E}_{\eta_{q,k}}[q^T \mathbf{R}^d_{\Theta,\Delta} k\mid \Delta]$ could vanish. If we also let $\Delta$ have the empirical measure of $\nu_T$, and examine its long range decay, then according to the results of (\ref{1st_moment_exp_sum}), RoPE is $\Theta(\frac{1}{\sqrt{d}})$, similar to our finding for $q,k \sim \eta_{q,k}$.

Continuing with examining the case of $q=k$, we find the following:
\begin{align}\label{one_hot_dp_1st_mom}
    & \mathbb{E}_{\eta_{q,k}}[q \mathbf{R}^d_{\Theta,\Delta} k\mid \Delta] = \frac{1}{d} \sum_{j=0}^{d} \mathbf{R}^d_{{\Theta,\Delta}_{jj}} = \frac{2}{d} \sum_{j=0}^{\frac{d}{2}-1}\cos(\Delta \theta_{2j+1})  \in \left[ -1, 1 \right]
\end{align}
\begin{align}\label{one_hot_dp_var}
    \mathbb{V}_{\eta_{q,k}}[q^T \mathbf{R}^d_{\Theta,\Delta} k\mid \Delta] & = \mathbb{E}_{\eta_{q,k}}[(q^T \mathbf{R}^d_{\Theta,\Delta} k)^2 \mid \Delta] -\mathbb{E}_{\eta_{q,k}}[q^T \mathbf{R}^d_{\Theta,\Delta} k\mid \Delta]^2 \nonumber \\
    & =\frac{2}{d}\sum_{j=0}^{\frac{d}{2}-1}\cos^2(\Delta \theta_{2j+1}) -(\frac{2}{d} \sum_{j=0}^{\frac{d}{2}-1}\cos(\Delta \theta_{2j+1}) )^2 \in \left[ 0, 1 \right]
\end{align}

Differently from the all the above examined scenarios, we see that the boundaries of RoPE in (\ref{one_hot_dp_1st_mom}) and (\ref{one_hot_dp_var}) are independent of $d$. Again, if we let $\Delta$ have the empirical measure of $\nu_T$, and examine its long range decay, then according to the results of (\ref{1st_moment_exp_sum}), we find that RoPE is $\Theta(1)$.
    
\end{labeledproof}








Figure \ref{fig:RoPE_Simulations} presents a simulation of the standardized RoPE scores $\frac{1}{\sqrt{d}}$ (\ref{RoPE_orig}) for two correlation setups of $q,k \sim \eta_{q,k}$: $q=k$ and $q \perp \!\!\! \perp k$, with $\Delta \in 1,...,10^6$. Figure \ref{fig:RoPE_Simulations} demonstrates the alignment between our theoretical results and the empirical scores of RoPE as the relative distance increases. In sub-figures  (\ref{fig:rope_origin_d=256}),(\ref{fig:rope_origin_d=4096}) 
we see that RoPE scores oscillate around 0 as $\Delta$ increases, with a larger magnitude when $q=k$. Subfigures (\ref{fig:rope_origin_accum_d=256}), (\ref{fig:rope_origin_accum_d=4096}) are  accumulated versions of (\ref{fig:rope_origin_d=256}) and (\ref{fig:rope_origin_d=4096}) that cumulatively aggregate the average, and the $2.5 \%$ and $97.5 \%$ percentiles of RoPE as $\Delta$ increases. Finally, sub-figures (\ref{fig:rope_origin_hist_d=256}) and (\ref{fig:rope_origin_hist_d=4096}) illustrate how closely RoPE scores align with between RoPE scores and the $N(0,1)$ and $N(0,2)$ distributions, as $\Delta \to \infty$, showing a close empirical fit. These plots start from $\Delta \ge 500$, thus we do not see the large values as in figures (\ref{fig:rope_origin_d=256}),(\ref{fig:rope_origin_d=4096}).
\begin{figure}[t!]
    \centering
    \begin{subfigure}{0.67\textwidth}
    \centering
    \includegraphics[width=\textwidth]{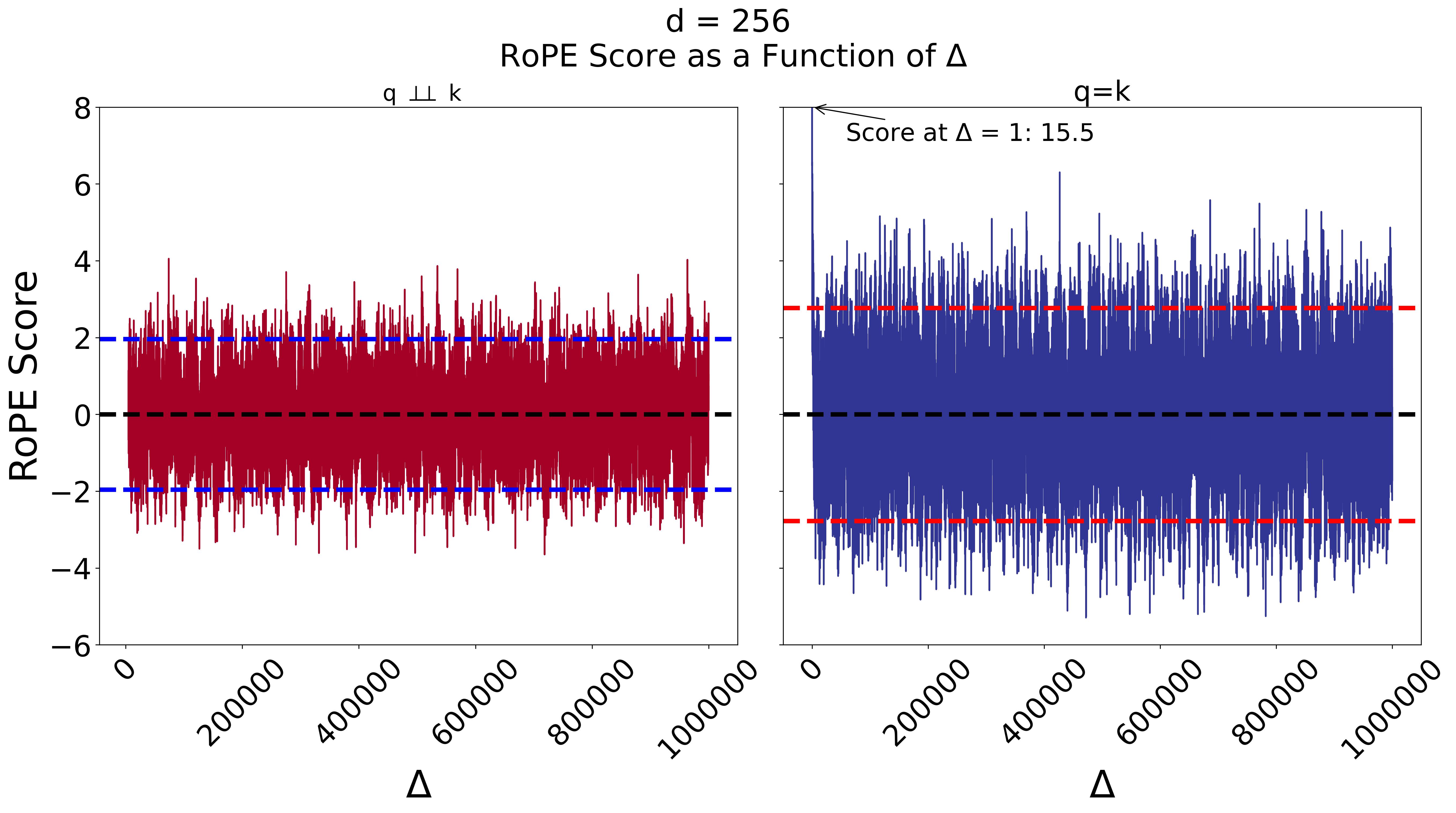}
    \caption{\label{fig:rope_origin_d=256} RoPE Score for d=256}
   
    \end{subfigure}


    \centering
    \begin{subfigure}{0.67\textwidth}
    \centering
    \includegraphics[width=\textwidth]{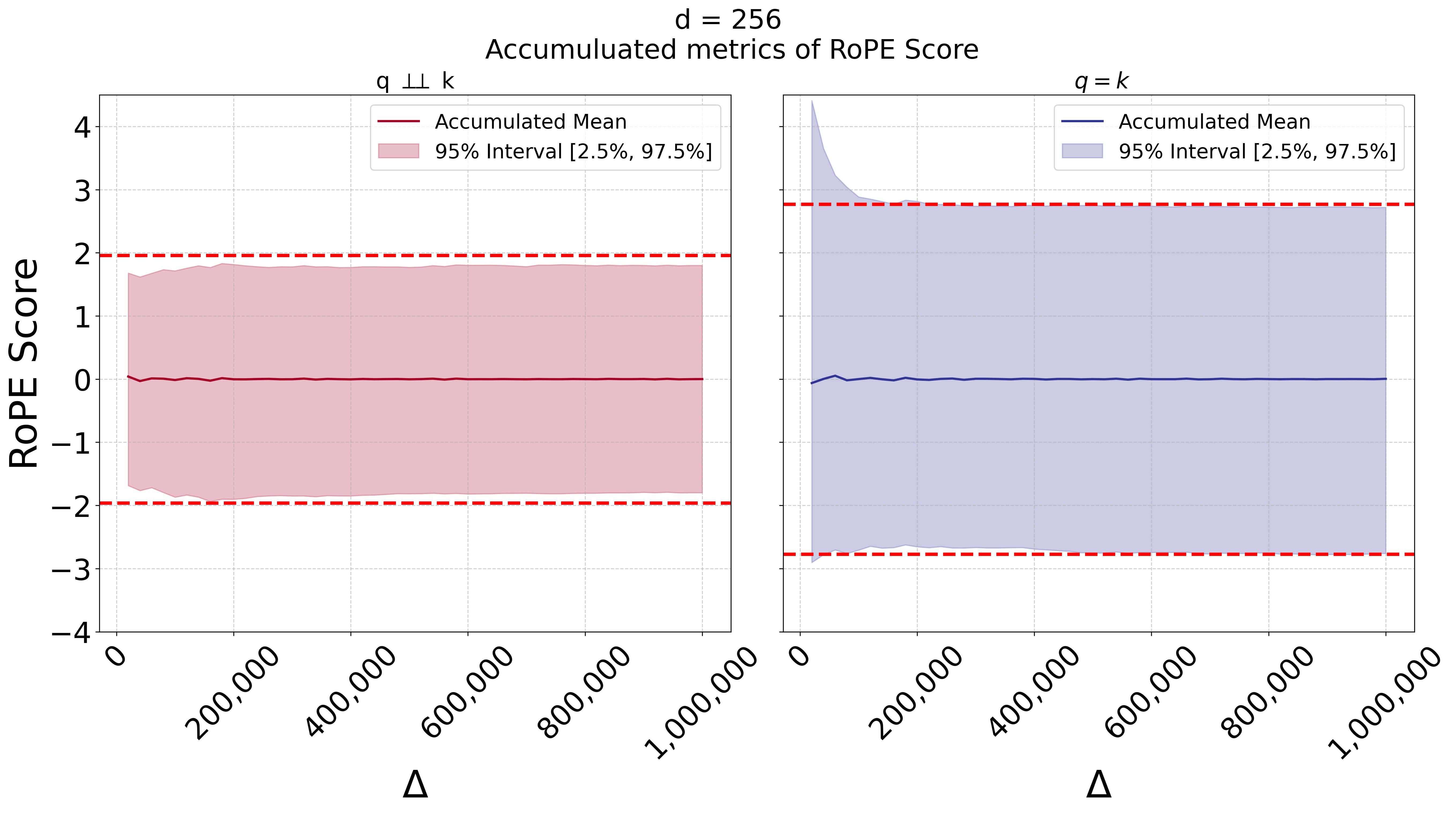}
    \caption{\label{fig:rope_origin_accum_d=256} RoPE Score for d=256, accumulated over $\Delta$}
    \end{subfigure}
    
    \begin{subfigure}{0.67\textwidth}
    \centering
    \includegraphics[width=\textwidth]{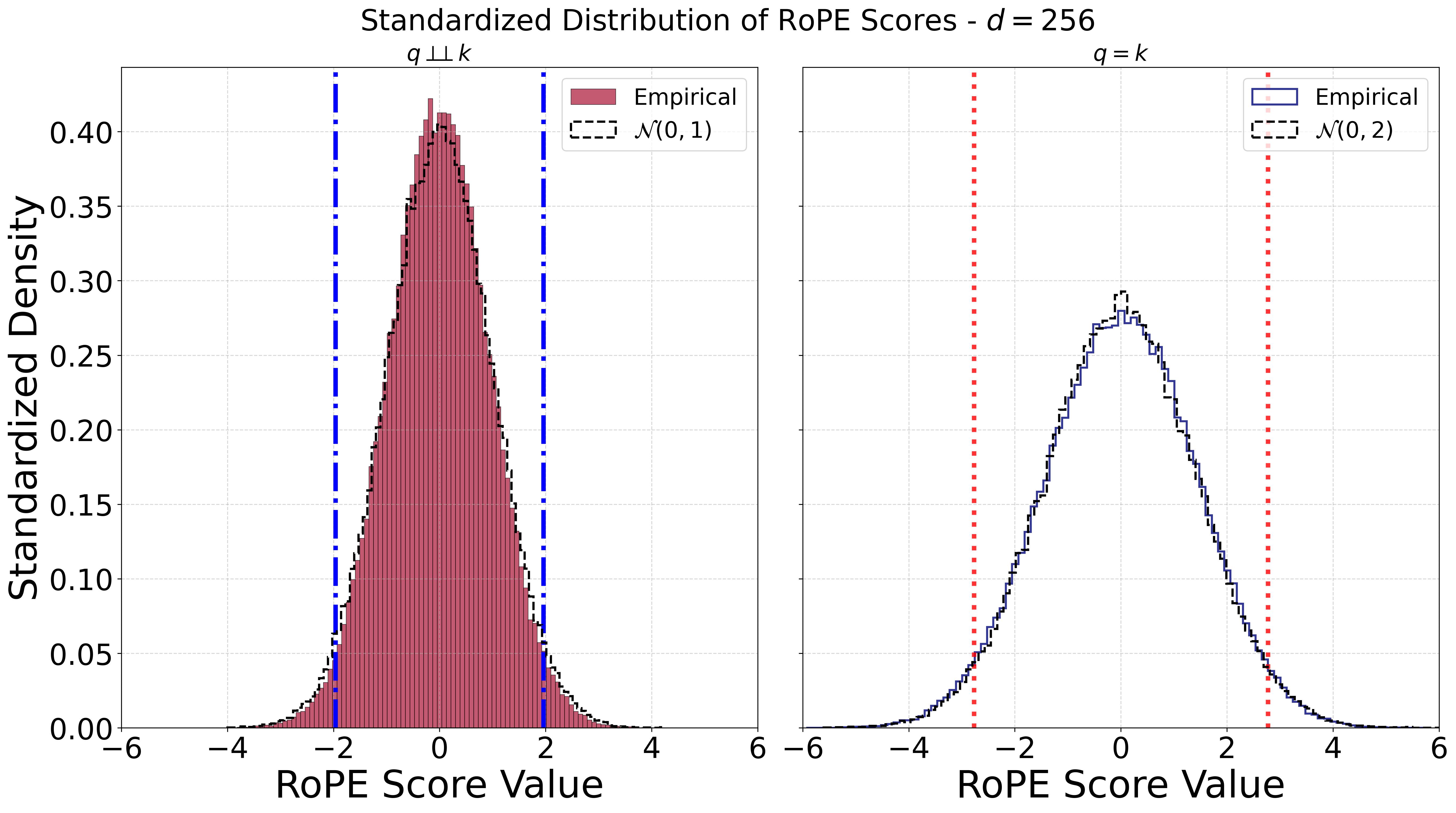}
    \caption{\label{fig:rope_origin_hist_d=256} Histogram of RoPE Scores}
    \end{subfigure}
\end{figure}

\begin{figure}[htbp]
    \ContinuedFloat
    \centering
    \begin{subfigure}[b]{0.67\textwidth}
       \centering
        \includegraphics[width=\textwidth]{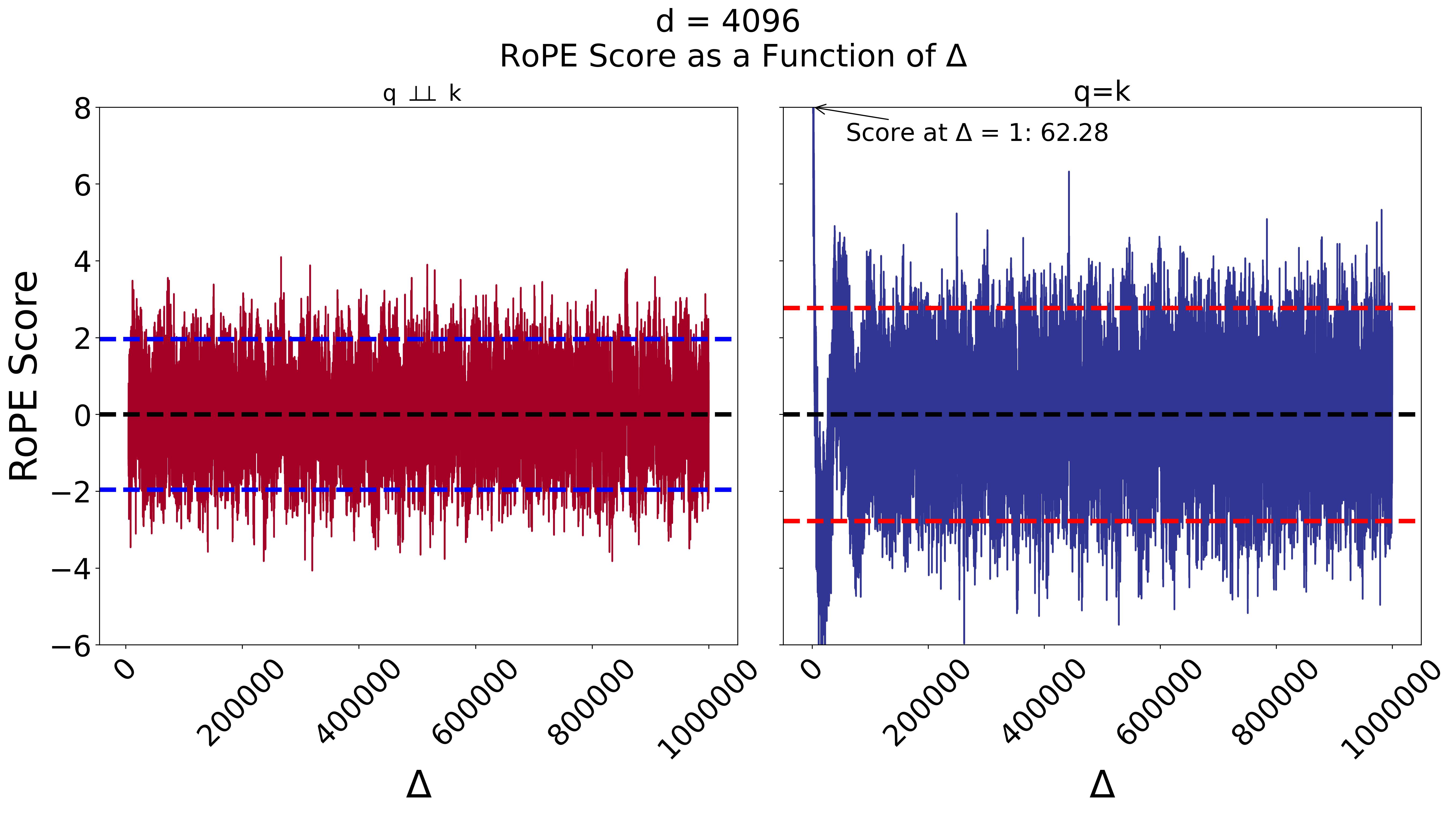}
        \caption{\label{fig:rope_origin_d=4096} RoPE Score for d=4096}
    \end{subfigure}


    \centering
    \begin{subfigure}[b]{0.67\textwidth}
       \centering
        \includegraphics[width=\textwidth]{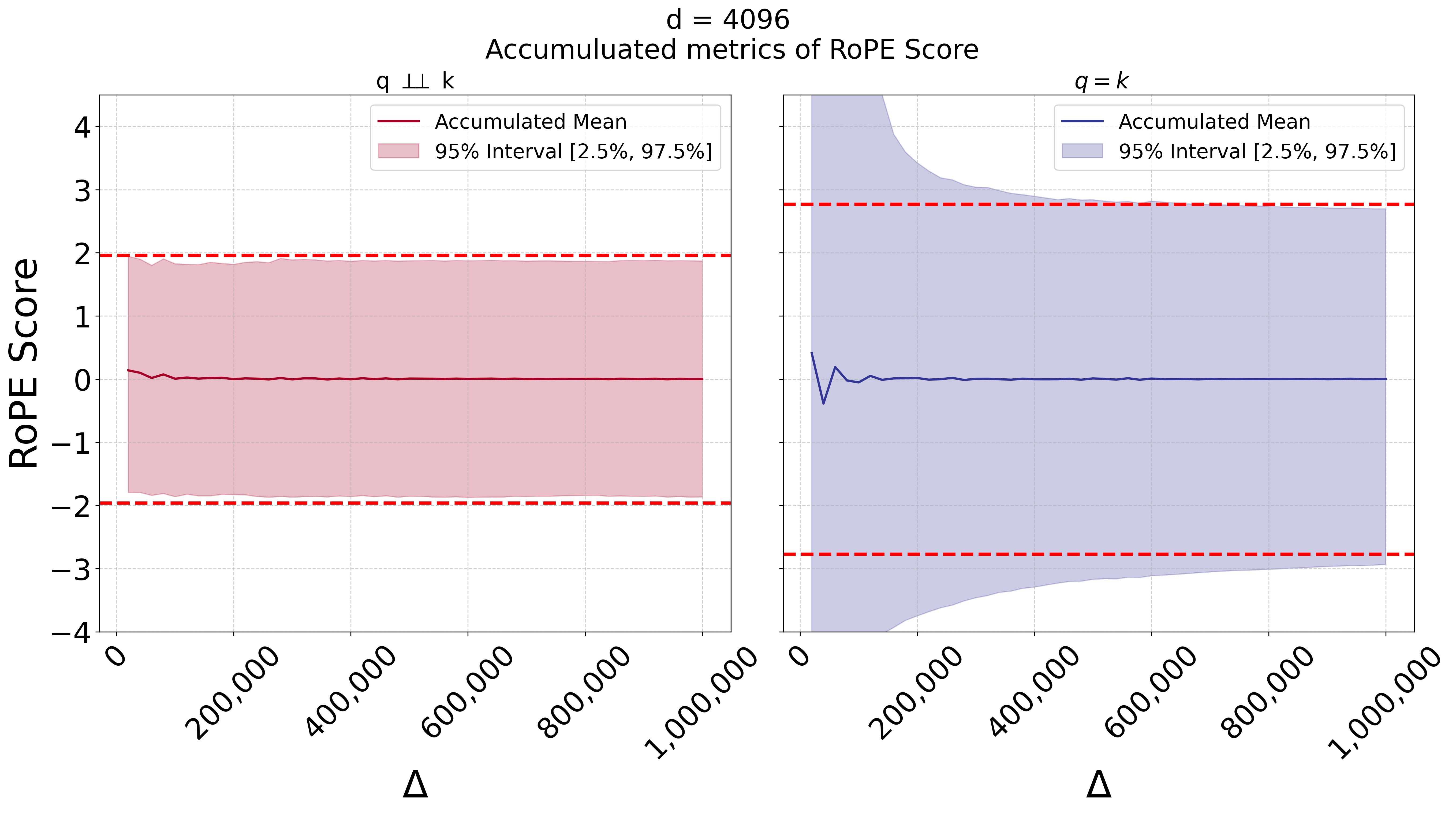}
        \caption{\label{fig:rope_origin_accum_d=4096} RoPE Score for d=4096, accumulated over $\Delta$}
    \end{subfigure}

    \begin{subfigure} {0.67\textwidth}
   \centering
    \includegraphics[width=\textwidth]{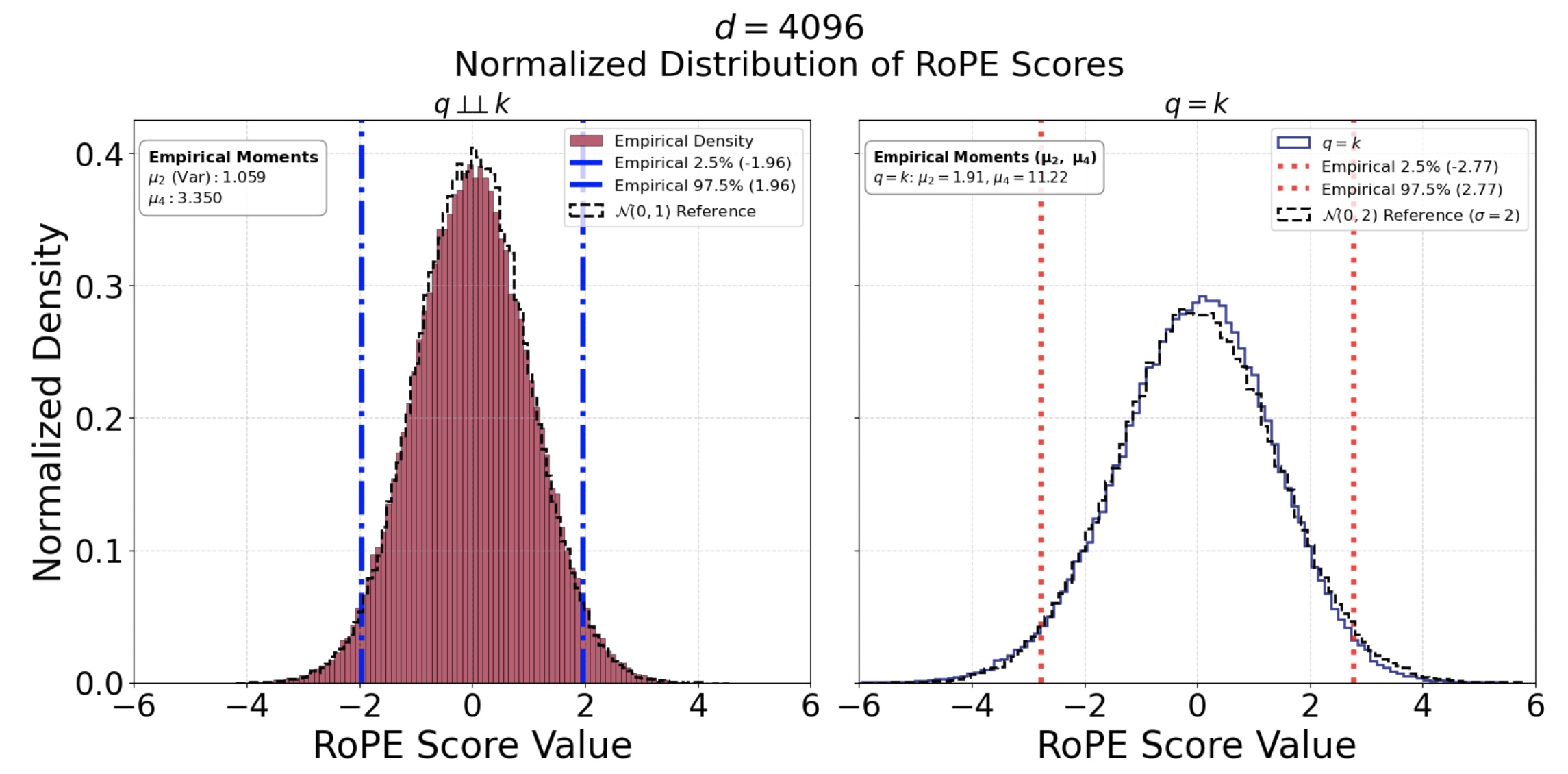}
    \caption{\label{fig:rope_origin_hist_d=4096} Histogram of RoPE Scores}
    \end{subfigure}

\caption{Simulation results of RoPE scores standardized by $\frac{1}{\sqrt{d}}$ for $d=256$ and $d=4096$, comparing $q \perp \!\!\! \perp k$ (left panels) and $q=k$ (right panels). Dashed lines mark the $2.5\%$ and $97.5\%$ percentiles of $N(0,1)$ (left) and $N(0,2)$ (right). In (\ref{fig:rope_origin_d=256}) and (\ref{fig:rope_origin_d=4096}), RoPE oscillates around $0$ with a larger amplitude for $q=k$; while both dimensions behave similarly across all $\Delta$ when $q \perp \!\!\! \perp k$, scores for $q=k$ start higher at small $\Delta$ for $d=4096$ before converging to the same pattern. As $\Delta \to \infty$, the accumulated means and $2.5\%$--$97.5\%$ percentiles in (\ref{fig:rope_origin_accum_d=256}) and (\ref{fig:rope_origin_accum_d=4096}) empirically converge to those of $N(0,1)$ and $N(0,2)$, respectively, while the histograms in (\ref{fig:rope_origin_hist_d=256}) and (\ref{fig:rope_origin_hist_d=4096}) show a close empirical resemblance to the corresponding normal distributions.
\label{fig:RoPE_Simulations}}
\end{figure}
\clearpage

\section{Analysis of RoPE's Upper Bound }\label{RUBA}
As part of the analysis of  (\ref{RoPE_orig}) in \cite{su2024roformer}, the authors provided an upper bound (\ref{rope_origin_ub}), which according to their claim decays with increasing $\Delta$. In what follows, we show that asymptoticly, as $\Delta \to \infty$, the upper bound (\ref{rope_origin_ub}) is $\Omega(d^{\frac{1}{2}})$, for $q,k \sim \eta_{q,k}$, whether $q=k$ or $q \perp \!\!\! \perp k$. 

\begin{theorem}[Order of Magnitude of RoPE's Upper Bound ]\label{RUBA_thm}\mbox{}\\
Consider RoPE's upper bound (\ref{rope_origin_ub}) and the distributions on $\boldsymbol{h}$ detailed in Definition \ref{prob_measures}. Define  $S_{j+1}$ as a functional of $\Delta$ as follows: $S_{j+1}(\Delta) = \sum_{c=0}^{j-1}e^{i\Delta \theta_c}$. Then:
\begin{enumerate}
    \item $\displaystyle \lim_{T \to \infty}{\mathbb{E}_{\nu_T}\left[ \sum_{j=0}^{d/2-1}|S_{j+1}(\Delta)|\right]} = \Omega(d^{3/2})$
    \item $\mathbb{E}_{\eta_ {\boldsymbol{h}} }\left[\max_{j}|h_{j+1} - h_j|\right] = \Omega(\frac{1}{d})$
    \item $\displaystyle \lim_{T \to \infty} \mathbb{E}_{\eta_{\boldsymbol{h}},\nu_T}\left[\max_j|h_{j+1}-h_j| \cdot \sum_{j=0}^{\frac{d}{2}-1}|S_{j+1}(\Delta)|\right] = \Omega(d^{1/2})$
    \end{enumerate}
\end{theorem}

\begin{proof}\mbox{}\\
\noindent Since $h_j$ and $|S_{j+1}(\Delta)|$ are independent, the proof will analyze both terms separately.

\casetitle{abs_exp_sum_analysis}{Analysis of  $\displaystyle \sum_{j=0}^{\frac{d}{2}-1}|S_{j+1}(\Delta)|$}


Rewrite the index $j$ considering the modulo of $k = \frac{d}{GCD\{8,D\}}$ as follows:
$$j = c\cdot k + r$$
where $c$ and $r$ are the quotient and remainder of $j$ respectively. This decomposition allows us to represent 
each term in $(\theta_j)_{j=0,\dots,\frac{d}{2}-1}$ as a product of a rational coefficient and a base frequency $\boldsymbol{\alpha}_r$:
$$\theta_j = \theta_{c\cdot k + r} = 10^{-8\frac{c}{k}}10^{-\frac{8r}{d}} = 10^{-8\frac{c}{k}} \boldsymbol{\alpha}_r$$
For any given $d$, we can reorder the entire sequence $(\theta_j)_{j=0,\dots,\frac{d}{2}-1}$ by groups of linearly dependent angles, according to $\boldsymbol{\alpha}$:
\begin{flalign*}
    &r = 0: (10^{-\frac{8}{d}\cdot0}  10^{-8\frac{c}{k}})_{c = 0,\dots,\frac{d}{2k}-1} = (\alpha_0  10^{-8\frac{c}{k}})_{c = 0,\dots,\frac{d}{2k}-1} =\theta_0,  \theta_k, \theta_{2k}, \dots, \theta_{\frac{d}{2}-k} &&\\
    &r = 1: (10^{-\frac{8}{d}\cdot1}  10^{-8\frac{c}{k}})_{c = 0,\dots,\frac{d}{2k}-1} = (\alpha_1 10^{-8\frac{c}{k}})_{c = 0,\dots,\frac{d}{2k}-1} =\theta_1,  \theta_{k+1}, \theta_{2k+1}, \dots, \theta_{\frac{d}{2}-k +1 }&&\\
    &r = 2: (10^{-\frac{8}{d} \cdot 2}  10^{-8\frac{c}{k}})_{c = 0,\dots,\frac{d}{2k}-1} = (\alpha_2  10^{-8\frac{c}{k}})_{c = 0,\dots,\frac{d}{2k}-1}   = \theta_2,  \theta_{k+2}, \theta_{2k+2}, \dots, \theta_{\frac{d}{2}-k +2 }&&\\
    \vdots &&\\
    &r = k-1: (10^{-\frac{8}{d}(k-1)} 10^{-8\frac{c}{k}})_{c = 0,\dots,\frac{d}{2k}-1}  = (\alpha_{k-1} 10^{-8\frac{c}{k}})_{c = 0,\dots,\frac{d}{2k}-1}  = \theta_{k-1},  \theta_{2k-1}, \dots, \theta_{\frac{d}{2}-1}
\end{flalign*}
For each $\boldsymbol{\alpha}_r$, we define a mapping to a sum of complex exponents over the set of relevant angles. Redefine $j$, to consider each term in the sequence $(S_{j+1}(\Delta))_{j=0,\dots,\frac{d}{2}-1}$: 
$$j = c_j \cdot k + r_j$$, and define the following mapping of $\boldsymbol{\alpha}_r$:
\begin{gather}\label{alpha_mapping}
    \boldsymbol{\alpha}_r \mapsto G_r(\Delta\boldsymbol{\alpha}_r)_j = \sum_{c=0}^{\frac{d}{2k}-1}e^{i10^\frac{-8c}{k} \Delta\boldsymbol{\alpha}_r} \mathbb{I}\left\{ c \leq c_j  \right\} + e^{i10^\frac{-8(c_j +1)}{k} \Delta\boldsymbol{\alpha}_r} \mathbb{I}\left\{ r \leq r_j  \right\}
\end{gather}
The above mapping considers for each $\boldsymbol{\alpha}_r$, the number of terms which have already appeared in $S_{j+1}(\Delta)$. Based on that mapping, we can rewrite $S_{j+1}(\Delta)$ as a sum of those mappings over the $r$ axes of $\mathbb{T}^k$:
\begin{align}
    &&S_{j+1}(\Delta) = \sum_{c=0}^j G_r(\Delta\boldsymbol{\alpha}_r)_j
\end{align}
And by Theorem \ref{equidistribution}, we find that:
\begin{enumerate}
    \item $\displaystyle \lim_{T \to \infty}\mathbb{E}_{\nu_T}\left[S_{j+1}(\Delta)\right] = \lim_{T \to \infty}\mathbb{E}_{\nu_T}[\sum_{c=0}^j G_r(\Delta\boldsymbol{\alpha}_r)_j] = \mathbb{E}_{\mu}[\sum_{c=0}^j G_r(x_r)_j]\label{eq:app_S_to_mu}$ \hfill (\theequation)\refstepcounter{equation}
    \item $\displaystyle \lim_{T \to \infty}\mathbb{E}_{\nu_T}\left[|S_{j+1}(\Delta)|\right] = \lim_{T \to \infty}\mathbb{E}_{\nu_T}[|\sum_{c=0}^j G_r(\Delta\boldsymbol{\alpha}_r)_j|] =\mathbb{E}_{\mu}[|\sum_{c=0}^j G_r(x_r)_j|]\label{eq:app_abs_S_to_mu}$ \hfill (\theequation)\refstepcounter{equation}
\end{enumerate}
where $x_r$ are the axes of the torus $\mathbb{T}^k$. The above formulations will be useful for the analysis of the moments of $|S_{j+1}(\Delta)|$ below.

\begin{center}
    \underline{Moments of $|S_{j+1}(\Delta)|$}
\end{center}

In this part, for readability, we analyze the moments of the particular case $|S_{(\frac{d}{2}-1)+1}(\Delta)|$ for $\Delta \to \infty$, instead of the general index $j$, which yields equivalent results. For the interested reader, the proof for the general case is found in Subsection \ref{Sj_general_case}. By bounding $|S_{j+1}(\Delta)|$ from above and below, we study the first moment of (\ref{rope_origin_ub}), which will lead us to the results we have shared in Theorem \ref{RUBA_thm}. 

Starting with the upper bound, consider $f(x) = \sqrt{x}$ and set $x = |S_{j+1}(\Delta)|^2$. Then according to Jensen's inequality, the first moment of $|S_{j+1}(\Delta)|$ is bounded by the square root of its second moment: 
\begin{align}\label{jensen}
&&E(f(x)) \leq f(E(x)) \iff E(\sqrt{|S_{j+1}(\Delta)|^2}) \leq \sqrt{E(|S_{j+1}(\Delta)|^2)}   
\end{align}
By looking at $\displaystyle \lim_{T \to \infty}\mathbb{E}_{\nu_T}[|S_{(\frac{d}{2}-1)+1}(\Delta)|^2]$, we can easily calculate the second moment of $|S_{j+1}(\Delta)|$ on $\mathbb{T}^k$, by the results of Theorem \ref{rope_origin_bounds_thm}:
\begin{flalign}\label{2nd_moment_rub}
    &\lim_{T \to \infty}\mathbb{E}_{\nu_T}[|S_{(\frac{d}{2}-1)+1}(\Delta)|^2] \underset{\mathrm{Thm. \ref{equidistribution}}}{=} \lim_{T \to \infty}\mathbb{E}_{\nu_T}[|\sum_{c=0}^j G_r(\Delta\boldsymbol{\alpha}_r)_j|^2]
     = \mathbb{E}_{\mu}[|\sum_{c=0}^j G_r(\boldsymbol{x}_r)_j|^2] && \nonumber \\
    & = \mathbb{E}_{\mu}\left[ \sum_{r_1=0}^{k-1}\sum_{r_2=0}^{k-1} G_{r_1}(x_{r_1}) \overline{G_{r_2}(x_{r_2})} \right] \nonumber  
    = \sum_{r_1=0}^{k-1}\mathbb{E}_{\mu}\left[ G_{r_1}(x_{r_1}) \overline{G_{r_1}(x_{r_1})} \right] && \nonumber \\
    & \qquad \qquad + \sum_{r_1\neq r_2 }^{k-1}\mathbb{E}_{\mu}\left[ G_{r_1}(x_{r_1}) \overline{G_{r_2}(x_{r_2})} \right] \nonumber \\
    & \underset{\substack{G_{r_1}(x_{r_1}) \\ \perp G_{r_2}(x_{r_2})}}{=} \sum_{r_1=0}^{k-1}\mathbb{E}_{\mu}\left[ G_{r_1}(x_{r_1}) \overline{G_{r_1}(x_{r_1})} \right] + \sum_{r_1\neq r_2 }^{k-1}\mathbb{E}_{\mu}\left[ G_{r_1}(x_{r_1})\right] \mathbb{E}_{\mu}\left[\overline{G_{r_2}(x_{r_2})} \right]  \nonumber\\
    = & \sum_{r_1 = 0}^{k-1}\mathbb{E}_{\mu}\left[ |G_{r_1}(x_{r_1})|^2 \right ] + \sum_{r_1\neq r_2 }^{k-1} \int_{0}^{2\pi}G_{r_1}(x_{r_1}) d\mu( x_{r_1})\int_{0}^{2\pi}\overline{G_{r_2}(x_{r_2})} d\mu( x_{r_2}) \nonumber \\
    & \underset{\text{(\ref{1st_moment_exp_sum})}}{=} \sum_{r_1 = 0}^{k-1}\mathbb{E}_{\mu}\left[ |G_{r_1}(x_{r_1})|^2 \right ] + \sum_{r_1\neq r_2 }^{k-1} 0 \cdot 0 = \sum_{r_1 = 0}^{k-1}\mathbb{E}_{\mu}\left[ |G_{r_1}(x_{r_1})|^2 \right ] \nonumber \\
    = & \sum_{r_1 = 0}^{k-1} \int_0^{2\pi} \left( \sum_{c=0}^{\frac{d}{2k}-1} \exp\left\{i  (10 ^8) ^{-c/k} x_{r_1} \right\} \right)  \overline{\left( \sum_{c=0}^{\frac{d}{2k}-1} \exp\left\{i  (10 ^8) ^{-c/k} x_{r_1} \right\} \right) } d\mu(x_{r_1})
    \nonumber &\\
    = & \sum_{r_1 = 0}^{k-1} \int_0^{2\pi} \sum_{c_1,c_2} \exp \left\{i \left((10 ^8)^{-c_1/k} - (10 ^8)^{-c_2/k} \right) x_{r_1} \right\} d\mu(x_{r_1})
    \nonumber &\\
    = & \sum_{r_1 = 0}^{k-1} \int_0^{2\pi} \left( \sum_{c_1 = c_2} \exp \left\{0 \right\} + \sum_{c_1 \neq c_2}  \exp \left\{i \left((10 ^8)^{-c_1/k} - (10 ^8)^{-c_2/k} \right) x_{r_1} \right\} \right) d\mu(x_{r_1}) \nonumber &\\
    = & \sum_{r_1 = 0}^{k-1} \int_0^{2\pi}  \sum_{c_1 = c_2} 1 d\mu(x_{r_1}) + \int_0^{2\pi} \sum_{c_1 \neq c_2}  \exp \left\{i \left((10 ^8)^{-c_1/k} - (10 ^8)^{-c_2/k} \right) x_{r_1} \right\} d\mu(x_{r_1}) \nonumber &\\
    = & \sum_{r_1 = 0}^{k-1} \sum_{c_1 = 0}^{\frac{d}{2k}-1} 1 + 0 = \sum_{r=0}^{k-1} \frac{d}{2k} = \frac{d}{2} &\\
    \nonumber &&
\end{flalign}
The results simplifies cleanly to the number of summands in $S_{(\frac{d}{2}-1)+1}(\Delta)$, and do not depend on $\Delta$ at all. As was proven in Subsection \ref{Sj_general_case}, these results are true for any $j$ value, leading to the conclusion that $\forall j: \lim_{T \to \infty}\mathbb{E}_{\nu_T}[|S_{j+1}(\Delta)|^2] = j$. A byproduct of (\ref{2nd_moment_rub}), is that:
\begin{align}\label{2nd_moment_single}
    && \forall k: \mathbb{E}_\mu \left[ |G_{r_k}(x_{r_k})|^2 \right] = \frac{d}{2k}
\end{align}
Finally, we can upper-bound the first moment of $|S_{(\frac{d}{2}-1)+1}(\Delta)|$ by (\ref{2nd_moment_rub}):
\begin{align}\label{1st_rub_ub}
    &&\lim_{T \to \infty}\mathbb{E}_{\nu_T}[|S_{(\frac{d}{2}-1)+1}(\Delta)|]\leq \sqrt{\lim_{T \to \infty}\mathbb{E}_{\nu_T}[|S_{(\frac{d}{2}-1)+1}(\Delta)|^2]} = \frac{\sqrt{d}}{\sqrt{2}}
\end{align}
We now proceed to lower-bound the first moment of $|S_{(\frac{d}{2}-1)+1}(\Delta)|$ from below. By decomposing $|S_{j+1}(\Delta)|^2$ as follows: $|S_{j+1}(\Delta)|^2 = |S_{j+1}(\Delta)|^\frac{2}{3}|S_{j+1}(\Delta)|^\frac{4}{3}$, we can apply H\"{o}lder's inequality, with the parameters $p = \frac{3}{2}$ and $q=3$, and find a lower bound for $\lim_{T \to \infty}\mathbb{E}_{\nu_T}[|S_{(\frac{d}{2}-1)+1}(\Delta)|]$:
\begin{flalign}\label{holder}
 &\lim_{T \to \infty}\mathbb{E}_{\nu_T}[|S_{(\frac{d}{2}-1)+1}(\Delta)|^2] = \lim_{T \to \infty}\mathbb{E}_{\nu_T}[|S_{(\frac{d}{2}-1)+1}(\Delta)|^\frac{2}{3}|S_{(\frac{d}{2}-1)+1}(\Delta)|^\frac{4}{3}] \nonumber \\
 & \underset{\text{H\"{o}lder}}{\leq}  \left(\lim_{T \to \infty}\mathbb{E}_{\nu_T}\left[ \left( |S_{(\frac{d}{2}-1)+1}(\Delta)|^\frac{2}{3} \right)^\frac{3}{2}\right]\right)^\frac{2}{3} \left( \lim_{T \to \infty}\mathbb{E}_{\nu_T}\left[ \left(|S_{( \frac{d}{2}-1)+1}(\Delta) |^\frac{4}{3}\right)^3 \right] \right)^\frac{1}{3} \nonumber \iff &\\
&   
\lim_{T \to \infty}\mathbb{E}_{\nu_T}[|S_{(\frac{d}{2}-1)+1}(\Delta)|^2] \leq \left( \lim_{T \to \infty}\mathbb{E}_{\nu_T}\left[|S_{(\frac{d}{2}-1)+1}(\Delta)|\right] \right)^\frac{2}{3} \left(\lim_{T \to \infty}\mathbb{E}_{\nu_T}\left[|S_{(\frac{d}{2}-1)+1}(\Delta)|^4\right]\right)^\frac{1}{3} && \nonumber\\ 
& \iff \lim_{T \to \infty}\mathbb{E}_{\nu_T}[|S_{(\frac{d}{2}-1)+1}(\Delta)|] \geq \frac{\lim_{T \to \infty}\mathbb{E}_{\nu_T}[|S_{(\frac{d}{2}-1)+1}(\Delta)|^2] ^\frac{3}{2}}{\lim_{T \to \infty}\mathbb{E}_{\nu_T}[|S_{(\frac{d}{2}-1)+1}(\Delta)|^4]^\frac{1}{2}} \nonumber \\
&\underset{(\ref{1st_rub_ub})}{\iff}
\lim_{T \to \infty}\mathbb{E}_{\nu_T}[|S_{(\frac{d}{2}-1)+1}(\Delta)|] \geq \frac{(\frac{d}{2})^{3/2}}{\lim_{T \to \infty}\mathbb{E}_{\nu_T}[|S_{(\frac{d}{2}-1)+1}(\Delta)|^4]^\frac{1}{2}}
\end{flalign}
The next step would be to bound $\lim_{T \to \infty}\mathbb{E}_{\nu_T}[|S_{(\frac{d}{2}-1)+1}(\Delta)|^4$ from above. Begin with the following decomposition of $|S_{j+1}(\Delta)|^4$:
\begin{flalign*}
|S_{j+1}(\Delta)|^4 & = |S_{j+1}(\Delta)|^2|S_{j+1}(\Delta)|^2= |S_{j+1}(\Delta)\overline{S_{j+1}(\Delta)}|^2 &&\\ & = |\sum_{r_1=0}^{k-1}\sum_{r_2=0}^{k-1}G_{r_1}(\Delta \alpha_{r_1})\overline{G_{r_2}(\Delta \alpha_{r_2})}|^2  &&\\
& = \sum_{r_1=0}^{k-1}\sum_{r_2=0}^{k-1}\sum_{r_3=0}^{k-1}\sum_{r_4=0}^{k-1}G_{r_1}(\Delta \alpha_{r_1})\overline{G_{r_2}(\Delta \alpha_{r_2})}G_{r_3}(\Delta \alpha_{r_3})\overline{G_{r_4}(\Delta \alpha_{r_4})}  && \\ & =  \sum_{\substack{r_e = 0 \\ r_1 = r_2 = r_3 = r_4} }^{k-1} |G_{r_e}(\Delta \alpha_{r_e})|^4 + \sum_{\substack{r_{e_1},r_{e_2} = 0 \\ (r_1 = r_2) \neq (r_3 = r_4)}}^{k-1}|G_{r_{e_1}}(\Delta  \alpha_{r_{e_1}})|^2|G_{r_{e_2}}(\Delta \alpha_{r_{e_2}})|^2 && \\ 
& + \sum_{\substack{r_{e_1} = 0, r_{e_2} = 0 \\ (r_1 = r_3) \neq (r_2 = r_4)} }^{k-1} |G_{r_{e_1}}(\Delta \alpha_{r_{e_1}})|^2|G_{r_{e_2}}(\Delta \alpha_{r_{e_2}})|^2 &&\\
& + \underset{\forall i = {1,2,3,4}: r_i \neq r_{e_1} = r_{e_2} = r_{e_3}}{\sum_{r_1=0}^{k-1}\sum_{r_2=0}^{k-1}\sum_{r_3=0}^{k-1}\sum_{r_4=0}^{k-1}}G_{r_1}(\Delta \alpha_{r_1})\overline{G_{r_2}(\Delta \alpha_{r_2})}G_{r_3}(\Delta \alpha_{r_3})\overline{G_{r_4}(\Delta \alpha_{r_4})} && 
\end{flalign*}
Due to the independence between functions applied on different axes of $\mathbb{T}^k$, the above decomposition of $|S_{j+1}(\Delta)|^4$ will simplify the calculations of $\lim_{T \to \infty}\mathbb{E}_{\nu_T}\left[|S_{(\frac{d}{2}-1)+1}(\Delta)|^4\right]$. Now we separately derive each term:
\begin{enumerate}
    \item $\displaystyle \sum_{\substack{r_e = 0 \\ r_1 = r_2 = r_3 = r_4} }^{k-1} |G_{r_e}(\Delta \alpha_{r_e})|^4$\\
    Consider only $r_e = r_1$, and for ease of notation denote $a = (10^8)^{\frac{1}{k}}$:
    \begin{flalign*}
        &\mid G_{r_1}(\Delta \boldsymbol{\alpha}_{r_1}) \mid^4 = \left( G_{r_1}(\Delta \boldsymbol{\alpha}_{r_1}) \overline{G_{r_1}(\Delta \boldsymbol{\alpha}_{r_1})} \right)^2 = \left( \sum_{c_1 = 0}^{\frac{d}{2k}-1} \sum_{c_2 = 0}^{\frac{d}{2k}-1} e^{i(a^{-c_1} - a^{-c_2})\Delta \boldsymbol{\alpha}_{r_1}}\right)^2 && \\
        & = \left( \sum_{c1 = c2}e^0 + \sum_{c_1 \neq c_2} e^{i(a^{-c_1} - a^{-c_2})\Delta \boldsymbol{\alpha}_{r_1}} \right)^2 = \left( \frac{d}{2k} + \sum_{c_1 \neq c_2} e^{i(a^{-c_1} - a^{-c_2})\Delta \boldsymbol{\alpha}_{r_1}} \right) ^2 && \\
        & = (\frac{d}{2k})^2 + \frac{d}{k}\sum_{c_1 \neq c_2} e^{i(a^{-c_1} - a^{-c_2})\Delta \boldsymbol{\alpha}_{r_1}} + \left( \sum_{c_1 \neq c_2} e^{i(a^{-c_1} - a^{-c_2})\Delta \boldsymbol{\alpha}_{r_1}} \right)^2 && \\
        & = (\frac{d}{2k})^2 + \frac{d}{k}\sum_{c_1 \neq c_2} e^{i(a^{-c_1} - a^{-c_2})\Delta \boldsymbol{\alpha}_{r_1}} &&\\
        & \qquad \qquad + \left( \sum_{c_1 \neq c_2} e^{i(a^{-c_1} - a^{-c_2})\Delta \boldsymbol{\alpha}_{r_1}} \sum_{d_1 \neq d_2} e^{i(a^{-d_1} - a^{-d_2})\Delta \boldsymbol{\alpha}_{r_1}} \right) && \\
        & = (\frac{d}{2k})^2 + \frac{d}{k}\sum_{c_1 \neq c_2} e^{i(a^{-c_1} - a^{-c_2})\Delta \boldsymbol{\alpha}_{r_1}} && \\
        & \,\,\,\,\,\,\,\,\,\,\,\,\,\,\,\,\, +  \sum_{\substack{c_1 = d_2 \\ c2 = d_1}} e^{i(a^{-c_1} - a^{-d_2} - a^{-c_2} - a^{-d_1})\Delta \boldsymbol{\alpha}_{r_1}} + \sum_{\substack{c_1 \neq d_2 \\ c2 \neq d_1}} e^{i(a^{-c_1} - a^{-d_2} - a^{-c_2} - a^{-d_1})\Delta \boldsymbol{\alpha}_{r_1}} && \\
        & = (\frac{d}{2k})^2 + \frac{d}{k}\sum_{c_1 \neq c_2} e^{i(a^{-c_1} - a^{-c_2})\Delta \boldsymbol{\alpha}_{r_1}} \\ 
        & \qquad \qquad + \frac{d}{2k}\left( \frac{d}{2k} - 1 \right) + \sum_{\substack{c_1 \neq d_2 \\ c2 \neq d_1}} e^{i(a^{-c_1} - a^{-d_2} - a^{-c_2} - a^{-d_1})\Delta \boldsymbol{\alpha}_{r_1}} && \\
        & = \frac{d}{2k} \biggl( \frac{d}{2k} + ( \frac{d}{2k} - 1) \biggr) + \frac{d}{k}\sum_{c_1 \neq c_2} e^{i(a^{-c_1} - a^{-c_2})\Delta \boldsymbol{\alpha}_{r_1}} \\ 
        & \qquad \qquad + \sum_{\substack{c_1 \neq d_2 \\ c2 \neq d_1}} e^{i(a^{-c_1} - a^{-d_2} - a^{-c_2} - a^{-d_1})\Delta \boldsymbol{\alpha}_{r_1}} && \\
        & = \frac{d}{2k} \left( \frac{d}{k} - 1 \right) + \frac{d}{k}\sum_{c_1 \neq c_2} e^{i(a^{-c_1} - a^{-c_2})\Delta \boldsymbol{\alpha}_{r_1}} + \sum_{\substack{c_1 \neq d_2 \\ c2 \neq d_1}} e^{i(a^{-c_1} - a^{-d_2} - a^{-c_2} - a^{-d_1})\Delta \boldsymbol{\alpha}_{r_1}} && 
    \end{flalign*}
    Taking the expectation of this term with respect to the measure $\mu$ leaves us only with $\frac{d}{2k} \left( \frac{d}{k} - 1 \right)$, since the expectation of the other terms vanishes, as we integrate a complex exponential with irrational power over a full circle:
    \begin{equation}
         \lim_{T \to \infty} \mathbb{E}_{\nu_T}[\mid G_{r_1}(\Delta \boldsymbol{\alpha}_{r_1}) \mid^4] = \mathbb{E}_\mu[\mid G_{r_1}(x_{r_1}) \mid^4] = \frac{d}{2k} \left( \frac{d}{k} - 1 \right)
    \end{equation}
    Finally, we sum over all the possible $k$ axes:
    \begin{equation}
        \mathbb{E}_\mu \left[ \sum_{\substack{r_e = 0 \\ r_1 = r_2 = r_3 = r_4} }^{k-1} |G_{r_e}(x_{r_e})|^4\right] = k \frac{d}{2k} \left( \frac{d}{k} - 1 \right) = \frac{d}{2}(\frac{d}{k}-1)
    \end{equation}
    \item $\displaystyle \sum_{\substack{r_{e_1},r_{e_2} \\ (r_1 = r_2) \neq (r_3 = r_4)}}|G_{r_{e_1}}(\Delta \boldsymbol{\alpha}_{r_{e_1}})|^2|G_{r_{e_2}}(\Delta \boldsymbol{\alpha}_{r_{e_2}})|^2$\\
    In this case, due to independence between the pairs: $(r_1 = r_2) \neq (r_3 = r_4)$, we have that: 
    \begin{flalign*}
        & \lim_{T \to \infty} \mathbb{E}_{\nu_T}\left[\sum_{\substack{r_{e_1},r_{e_2} \\ (r_1 = r_2) \neq (r_3 = r_4)}}|G_{r_{e_1}}(\Delta \boldsymbol{\alpha}_{r_{e_1}})|^2|G_{r_{e_2}}(\Delta \boldsymbol{\alpha}_{r_{e_2}})|^2\right] && \nonumber \\ & = \mathbb{E}_\mu\left[\sum_{\substack{r_{e_1},r_{e_2} \\ (r_1 = r_2) \\ \neq (r_3 = r_4)}}|G_{r_{e_1}}( x_{r_{e_1}})|^2|G_{r_{e_2}}( x_{r_{e_2}})|^2\right] && \nonumber \\ 
        & =  \sum_{\substack{r_{e_1},r_{e_2} \\ (r_1 = r_2) \\ \neq (r_3 = r_4)}} \mathbb{E}_\mu\left[|G_{r_{e_1}}(x_{r_{e_1}})|^2\right] \mathbb{E}_\mu\left[|G_{r_{e_2}}(x_{r_{e_2}})|^2\right] && \nonumber \\
        & \underset{(\ref{2nd_moment_single})}{=} \sum_{r_{e_1},r_{e_2}}\frac{d}{2k} \frac{d}{2k} =\sum_{r_{e_1},r_{e_2}}(\frac{d}{2k})^2 = k(k-1)(\frac{d}{2k})^2 = \frac{d^2}{4}(1 - \frac{1}{k}) &&
    \end{flalign*}
    \item $\sum_{\substack{r_{e_1}, r_{e_2} = 0 \\ (r_1 = r_3) \neq (r_2 = r_4)} } |G_{r_{e_1}}(\Delta \boldsymbol{\alpha}_{r_{e_1}})|^2|G_{r_{e_2}}(\Delta \boldsymbol{\alpha}_{r_{e_2}})|^2$\\
    This term behaves identically to the previous term, thus:
    \begin{align}
        & \lim_{T \to \infty} \mathbb{E}_{\nu_T}\left[ \sum_{\substack{r_{e_1}, r_{e_2} = 0 \\ (r_1 = r_3) \neq (r_2 = r_4)} } |G_{r_{e_1}}(\Delta \boldsymbol{\alpha}_{r_{e_1}})|^2|G_{r_{e_2}}(\Delta \boldsymbol{\alpha}_{r_{e_2}})|^2 \right] && \nonumber \\ 
        & = \mathbb{E}_\mu\left[ \sum_{\substack{r_{e_1}, r_{e_2} = 0 \\ (r_1 = r_3) \neq (r_2 = r_4)} } |G_{r_{e_1}}(x_{r_{e_1}})|^2|G_{r_{e_2}}(x_{r_{e_2}})|^2 \right] = \frac{d^2}{4}(1 - \frac{1}{k})
    \end{align}
    \item $\displaystyle \underset{\forall i = {1,2,3,4: } r_i \neq r_{e_1} = r_{e_2} = r_{e_3}}{\sum_{r_1=0}^{k-1}\sum_{r_2=0}^{k-1}\sum_{r_3=0}^{k-1}\sum_{r_4=0}^{k-1}}G_{r_1}(\Delta x_{r_1})\overline{G_{r_2}(\Delta x_{r_2})}G_{r_3}(\Delta x_{r_3})\overline{G_{r_4}(\Delta x_{r_4})} $\\
    This term also vanishes, as there will always be a term $G_{r_e}(x_{r_e})$ which will ensure that the power of the complex number is a non-zero irrational number:
    \begin{align}
        & \lim_{T \to \infty} \mathbb{E}_{\nu_T}\left[ \underset{\substack{\forall i = {1,2,3,4: } \\ r_i \neq r_{e_1} = r_{e_2} = r_{e_3}}}{\sum_{r_1=0}^{k-1}\sum_{r_2=0}^{k-1}\sum_{r_3=0}^{k-1}\sum_{r_4=0}^{k-1}}G_{r_1}(\Delta \boldsymbol{\alpha}_{r_1})\overline{G_{r_2}( \Delta \boldsymbol{\alpha}_{r_2})}G_{r_3}( \Delta \boldsymbol{\alpha}_{r_3})\overline{G_{r_4}( \Delta \boldsymbol{\alpha}_{r_4})}\right] \nonumber\\ 
        & = \mathbb{E}_\mu \left[ \underset{\substack{\forall i = {1,2,3,4: } \\ r_i \neq r_{e_1} = r_{e_2} = r_{e_3}}}{\sum_{r_1=0}^{k-1}\sum_{r_2=0}^{k-1}\sum_{r_3=0}^{k-1}\sum_{r_4=0}^{k-1}}G_{r_1}( x_{r_1})\overline{G_{r_2}( x_{r_2})}G_{r_3}( x_{r_3})\overline{G_{r_4}( x_{r_4})} \right] = 0
    \end{align}
\end{enumerate}
Finally:
\begin{equation}\label{rub_4th_moment}
    \lim_{T \to \infty}\mathbb{E}_{\nu_T}[|S_{j+1}(\Delta)| ^4] = \frac{d}{2}(\frac{d}{k}-1) + 2\frac{d^2}{4}(1 - \frac{1}{k})
\end{equation}
In order to use this expression to bound (\ref{holder}) from below, we can use the fact that: $\frac{d}{8} \leq k \leq \frac{d}{2} $, thus:
\begin{align}
 \lim_{T \to \infty}\mathbb{E}_{\nu_T}[|S_{j+1}(\Delta)| ^4] & \leq \frac{d}{2}(\frac{d}{\frac{d}{8}}-1) + 2\frac{d^2}{4}(1 - \frac{1}{\frac{d}{8}}) = \frac{d}{2}(7) + 2\frac{d^2}{4}(1-\frac{8}{d}) \nonumber \\
& =\frac{7d}{2} + \frac{d^2}{2} - \frac{8d}{2} = \frac{d^2}{2} - \frac{d}{2} \leq \frac{d^2}{2}   
\end{align}

Now, we can return to (\ref{holder}), and see that:
\begin{align}\label{rub_lower_bound}
 &&\lim_{T \to \infty}\mathbb{E}_{\nu_T}[|S_{j+1}(\Delta)|] \geq \frac{(\frac{d}{2})^{3/2}}{\lim_{T \to \infty}\mathbb{E}_{\nu_T}[|S_{(\frac{d}{2}-1)+1}(\Delta)|^4]^\frac{1}{2}} \geq \frac{(\frac{d}{2})^{3/2}}{(\frac{d^2}{2})^\frac{1}{2}} = \frac{\sqrt{d}}{2} &&
\end{align}
Combining both results of equations (\ref{rub_lower_bound}) and (\ref{2nd_moment_rub}), we can finally conclude the order of magniutde of the first moment of $|S_{(\frac{d}{2}-1)+1}(\Delta)|$ for $\Delta \to \infty$ on $\mathbb{T}^k$:
\begin{align}
    && \frac{\sqrt{d}}{2} \leq \lim_{T \to \infty}\mathbb{E}_{\nu_T}[|S_{j+1}(\Delta)|] \leq \frac{\sqrt{d}}{\sqrt{2}} \iff \mathbb{E}_\mu[|S_{j+1}(\boldsymbol{x})|] = \Theta(\sqrt{d}) &&
\end{align}


This finding is a special case of the results for a general index $j$, which according to the proof in Subsection \ref{Sj_general_case} guarantees that $\forall j: \mathbb{E}_\mu[|S_{j+1}(\boldsymbol{x})|] = \Omega(\sqrt{j})$, leading to the conclusion that:
\begin{align}\label{rub_s_final_lb}
     && \lim_{T \to \infty}\mathbb{E}_{\nu_T}\left[ \sum_{j=0}^{d/2-1}|S_{j+1}(\Delta)|\right] = \Omega(d^{3/2})
\end{align}
(\ref{rub_s_final_lb}) contradicts the statement in \cite{su2024roformer} that $\displaystyle \frac{\sum_{j=0}^{d/2-1}|S_{j+1}(\Delta)|}{d/2}$ decays as $\Delta$ increases; on the contrary, it grows at a rate of at least $\sqrt{d}$.

\casetitle{hj_analysis}{Analysis of $\displaystyle \max_j|h_{j+1} - h_j|$}


In this part we provide a theoretical lower bound for the first moment of $\max_j|h_{j+1} - h_j|$, considering the case of $q,k \sim \eta_{q,k}$, where $q=k$ or $q \perp \!\!\! \perp k$, in order
to study of the behavior of (\ref{rope_origin_ub}) in a reasonably typical scenario. As will be proven below, the lower bound in such case is in the rate of $1/d$, for both examined correlation settings of interest. 

Since $\forall j: \max_j|h_{j+1} - h_j| \geq \lvert h_{j+1} - h_j \rvert$, we will arbitrarily concentrate on $j=0$, and also use the fact that $|h_1-h_0| \geq |\text{Re}(h_1) - \text{Re}(h_0)|$, as easily demonstrated below:
\begin{align*}
    |h_1-h_0| & = |(q_3 k_3 + q_4k_4) + i(q_4 k_3 - q_3k_4) - \left( (q_2 k_2 + q_1k_1) + i(q_2 k_1 - q_2k_1) \right)| \nonumber \\
    & = \left|\left( (q_3 k_3 + q_4k_4) -(q_2 k_2 + q_1k_1) \right)
    + i\left((q_4 k_3 - q_3k_4) - (q_2 k_1 - q_2k_1) \right) \right| \nonumber \\
    & = \sqrt{\left( (q_3 k_3 + q_4k_4) -(q_2 k_2 + q_1k_1) \right)^2 + \left((q_4 k_3 - q_3k_4) - (q_2 k_1 - q_2k_1) \right)^2} \\
    & \geq \sqrt{\left( (q_3 k_3 + q_4k_4) -(q_2 k_2 + q_1k_1) \right)^2} \\
    & = \sqrt{\left( \text{Re}(h_1) - \text{Re}(h_0) \right)^2} = |\text{Re}(h_1) - \text{Re}(h_0)|
\end{align*}
Since for each correlation type between $q$ and $k$ the results differ, we analyze them separately.
\begin{center}
    \underline{q = k}
\end{center}


\noindent\underline{Distribution of $|\text{Re}(h_1) - \text{Re}(h_0)|$}\\
According to the definition of $q,k \sim \eta_{q,k}$ in Definition \ref{prob_measures},
$|\text{Re}(h_1) - \text{Re}(h_0)|$ can be decomposed as follows: 
\begin{align*}
    & |\text{Re}(h_1) - \text{Re}(h_0)| =  \left| \frac{({q'}_1^2 + {q'}_2^2) }{|| q' ||^2} - \frac{({q'}_3^2 + {q'}_4^2)}{|| q' || ^2}\right| && \nonumber\\
    & \iff |\text{Re}(h_1) - \text{Re}(h_0)| = \frac{\lvert\text{Re}({h'}_1) - \text{Re}({h'}_0)\rvert}{|| q' ||^2 } && \nonumber\\
    & \iff 
    \lvert\text{Re}({h'}_1) - \text{Re}({h'}_0)\rvert =  |\text{Re}(h_1) - \text{Re}(h_0)|\cdot || q' ||^2 &&
\end{align*}
The last equality of the equation above represents $\lvert \text{Re}({h'}_1) - \text{Re}({h'}_0)\rvert$ as a product of its radial and angular components, which are independent, according to Lemma \ref{radial_angular_independence}, thus allowing us to easily calculate the expectation of $\lvert{h'}_1 - {h'}_0\rvert$ as a ratio of expectations: 
\begin{align*}
& \mathbb{E}_{\gamma_{h'_0},\gamma_{h'_1}}\left[ \lvert\text{Re}({h'}_1) - \text{Re}({h'}_0)\rvert \right] = \mathbb{E}_{\eta{h_0},\eta{h_1}}\left[ |\text{Re}(h_1) - \text{Re}(h_0)|  \right] \mathbb{E}_{\chi^2_d}\left[ || q'||^2 \right] \\
& \iff \mathbb{E}_{\eta{h_0},\eta{h_1}}\left[ |\text{Re}(h_1) - \text{Re}(h_0)| \right] = \frac{\mathbb{E}_{\gamma_{h'_0},\gamma_{h'_1}}\left[ \lvert\text{Re}({h'}_1) - \text{Re}({h'}_0) \rvert \right]}{\mathbb{E}_{\chi^2_d}\left[ || q'||^2 \right] }
\end{align*}
Starting with the numerator, we find the following relationship between distributions: 
$$\text{Re}({h'}_1) \sim \chi^2_2 = \text{exp}(\frac{1}{2}) \Rightarrow \text{Re}(h'_1) - \text{Re}(h'_0) \sim \text{Laplace}(0,2) \  \Rightarrow |\text{Re}(h'_1) - \text{Re}(h'_0)| \sim \text{exp}(\frac{1}{2})$$, thus leading to the below results:
\begin{itemize}
    \item $\mathbb{E}\left[ |\text{Re}(h'_1) - \text{Re}(h'_0)| \right] = 2$
    \item $\mathbb{V}\left[ |\text{Re}(h'_1) - \text{Re}(h'_0) |\right] = 4 $
    \item $\mathbb{E}[|\text{Re}(h'_1) - \text{Re}(h'_0) |^2] = 4 + 2^2 = 8 $
\end{itemize}
Regarding the denominator, since $|| q'||^2 \sim \chi^2_d$, we find that:
\begin{itemize}
    \item $\mathbb{E}[|| q'||^2] = d$
    \item $\mathbb{V}[|| q'||^2] = 2d$
    \item $\mathbb{E}[(|| q'||^2)^2] = 2d + d^2 = d(2+d)$
\end{itemize}
Now we can easily compute the expectation and variance of our objective:
\begin{enumerate}
    \item \refstepcounter{equation} $\mathbb{E}[|\text{Re}(h_1) - \text{Re}(h_0)|] = \frac{2}{d} \label{eq:abs_1st_moment_equal_case}$ \hfill (\theequation)
    \item \refstepcounter{equation} $\mathbb{E}[|\text{Re}(h_1) - \text{Re}(h_0)|^2] =\frac{ \mathbb{E}[|\text{Re}(h'_1) - \text{Re}(h'_0) |^2]}{\mathbb{E}[(|| q'||^2)^2]} = \frac{8}{d(d+2)} \label{eq:abs_2nd_moment_equal_case}$ \hfill (\theequation)
    \item \refstepcounter{equation} $ \mathbb{V}[|\text{Re}(h_1) - \text{Re}(h_0)|] = \frac{8}{d(d+2)} - \frac{4}{d^2} = \frac{4(d - 2)}{d^2(d+2)} \label{eq:var_equal_case}$ \hfill (\theequation)
\end{enumerate}

\begin{center}
    \underline{$q \perp \!\!\! \perp k$}
\end{center}

Using the same decomposition of $|\text{Re}(h_1) - \text{Re}(h_0)|$ as was done above, we find the following:

\begin{align*}
    & |\text{Re}(h_1) - \text{Re}(h_0)| =  \left| \frac{({q'}_1k'_1 + {q'}_2k'_2) }{|| q' ||\cdot || k' ||} - \frac{({q'}_3k'_3 + {q'}_4k'_4)}{|| q' ||\cdot || k' ||} \right| \\
    & \iff |\text{Re}(h_1) - \text{Re}(h_0)| = \frac{\lvert \text{Re}({h'}_1) - \text{Re}({h'}_0)\rvert}{|| q' ||\cdot || k' ||} \\
    & \iff \lvert \text{Re}({h'}_1) - \text{Re}({h'}_0) \rvert = |\text{Re}(h_1) - \text{Re}(h_0)|\cdot || q' ||\cdot || k' ||
\end{align*}
According to Lemma \ref{laplace_proof_lemma}, $\text{Re}(h'_j) \sim \text{Laplace}(0,1)$, leading to the result in Lemma \ref{absolute_sum_hj_laplace} that $|\text{Re}(h'_1)-\text{Re}(h'_0)|$, has the density form of $f_{|\text{Re}(h'_1)-\text{Re}(h'_0)|}(x) = \frac{1}{2}(1+x)e^{-x}$. Based on this finding, by using Gamma integrals, we can easily derive the first two moments of $|\text{Re}(h'_1)-\text{Re}(h'_0)|$:
\begin{itemize}
    \item $\mathbb{E}[|\text{Re}(h'_1)-\text{Re}(h'_0)|] = \mathbb{E}[W] = \frac{1}{2} \left( \int_0^{\infty}ze^{-z}dz + \int_0^{\infty}z^2e^{-z}dz \right) = \frac{1}{2} \left( \Gamma(2) + \Gamma(3) \right) = \frac{1}{2}(1 +
    2) = 1.5 $
    \item $\mathbb{E}[|\text{Re}(h'_1)-\text{Re}(h'_0)|^2] = \mathbb{E}[W^2] = \frac{1}{2} \left( \int_0^{\infty}z^2 e^{-z}dz + \int_0^{\infty}z^3 e^{-z}dz \right) = \frac{1}{2} \left( \Gamma(
    3) + \Gamma(4) \right) = \frac{1}{2}(2 +
    6)= 4$
    \item $\mathbb{V}[|\text{Re}(h'_1)-\text{Re}(h'_0)|] = 4 - 1.5^2 =1.75$
\end{itemize}

The denominator is a product of two vector norms. Since both $||q'||^2, ||k'||^2 \sim \chi^2_d$, we know that their square root is distributed $\chi_d$, with known expectation and variance:
\begin{itemize}
    \item $\mathbb{E}_{\chi_d}[||q'||] = \sqrt{2}\frac{\Gamma((d+1)/2)}{\Gamma(d/2)}$
    \item $\mathbb{E}_{\chi_d}[||q'||^2]$ = d
    \item $\mathbb{E}[||q'||] \underset{\text{Jensen's Inequality}}{<} \sqrt{E[|| q'||]} \Rightarrow \mathbb{E}[||q'||] < \sqrt{d}  $
\end{itemize}
Putting it all together:
\begin{enumerate}
    \item \refstepcounter{equation} $\mathbb{E}[|\text{Re}(h_1) - \text{Re}(h_0)|] = \frac{1.5}{\mathbb{E}[||q'||]\mathbb{E}[||k'||]} > \frac{3}{2}\frac{1}{(\sqrt{d})^2}   = \frac{3}{2}\frac{1}{d} \iff \mathbb{E}[|\text{Re}(h_1) - \text{Re}(h_0)|]= \Omega(\frac{1}{d}) \label{eq:abs_1st_moment_perp_case}$ \hfill (\theequation)
    \item \refstepcounter{equation} $\mathbb{E}[|\text{Re}(h_1) - \text{Re}(h_0)|^2] = \frac{ \mathbb{E}[|\text{Re}(h'_1) - \text{Re}(h'_0)|^2]}{\mathbb{E}[|| q'||^2 \cdot ||k'||^2]} = \frac{4}{d^2} \label{eq:abs_2nd_moment_perp_case}$ \hfill (\theequation)
    \item \refstepcounter{equation} $\mathbb{V}[|\text{Re}(h_1) - \text{Re}(h_0)|] = \mathbb{E}[|\text{Re}(h_1) - \text{Re}(h_0)|^2]  - \mathbb{E}[|\text{Re}(h_1) - \text{Re}(h_0)|]^2 = \frac{4}{d^2} - \frac{9}{16} (\frac{\Gamma(d/2)}{\Gamma((d+1)/2)})^4$\\
    $\iff \mathbb{V}[|\text{Re}(h_1) - \text{Re}(h_0)|]\in \left[ \frac{4}{d^2} - \frac{9}{16}\left( \frac{\Gamma(\frac{1}{2}d)}{\Gamma(\frac{1}{2}d+1)}\right)^4, \frac{4}{d^2} - \frac{9}{16}\left( \frac{\Gamma(\frac{1}{2}d)}{\Gamma(\frac{1}{2}d)}\right)^4\right]$ \\
    $\iff   \mathbb{V}[|\text{Re}(h_1) - \text{Re}(h_0)|] \in \left[ \frac{4}{d^2} - \frac{9}{16}, \frac{4}{d^2}\right] =\Theta(\frac{1}{d^2})\label{eq:var_perp_case}$ \hfill (\theequation)
\end{enumerate}

\casetitle{subsec:Moment_analysis}{Theoretical Analysis Results of Rope's Upper Bound}


Finally, from the above analyses, \nameref{abs_exp_sum_analysis} and \nameref{hj_analysis}, we conclude that (\ref{rope_origin_ub}) is $\Omega(\sqrt{d})$ for both correlation types:
\begin{align}\label{rope_ub_final}
&&\lim_{T\to \infty}\mathbb{E}_{\eta_{h_j}, \nu_T}\left[ \max_j{|h_{j+1} - h_j|\sum_{j=0}^{d/2-1}}|S_{j+1}(\Delta)| \right]
= \Omega(1/d)\cdot\Omega(d^{3/2}) = \Omega(\sqrt{d}) &&
\end{align}
Hence, (\ref{rope_origin_ub}) is expected to grow with the embedding dimension independently of $\Delta$. As a result, also $ \limsup_{T\to\infty}\left\{\max_j{|h_{j+1} - h_j|\sum_{j=0}^{d/2-1}}|S_{j+1}(\Delta)|\right\} \geq  \Omega(d^{1/2})$, which guarantees that (\ref{rope_origin_ub}) yields values on the order of at least $d^{1/2}$, even when  $\Delta$ is significantly large. Furthermore, considering the claim in \cite{su2024roformer} that $\frac{\sum_{j=0}^{d/2-1}|S_{j+1}(\Delta)|}{\frac{d}{2}}$ decays as $\Delta$ increases, we find that $$\limsup_{T\to\infty}\left\{\max_j|h_{j+1} - h_j|\frac{\sum_{j=0}^{d/2-1}|S_{j+1}(\Delta)|}{\frac{d}{2}} \right\} \geq \Omega(1)$$ in both correlation settings.

\end{proof}

The plots in figures \ref{fig:eq_37_d_aggregated_batches=256}, \ref{fig:eq_37_d_aggregated_batches=2048} simulate $\displaystyle \limsup_{T\to\infty}\left\{\max_j|h_{j+1} - h_j|\sum_{j=0}^{d/2-1}|S_{j+1}(\Delta)| \right\}$, for both types of correlation settings between $q$ and $k$, based on a sample of 1000 pairs of vectors. First, for each sample we calculated $\max_j|h_{j+1} - h_j|$. Then, for each $\Delta$ we found the maximal value of $\max_j|h_{j+1} - h_j|\sum_{j=0}^{d/2-1}|S_{j+1}(\Delta)|$, thus creating a series of $10^6$ values. Then, we calculated the average value, the $2.5$ and $97.5$ percentiles of $\max_j|h_{j+1} - h_j|\sum_{j=0}^{d/2-1}|S_{j+1}(\Delta)|$ in disjoint batches of consecutive 100 $\Delta$ values. The plots empirically illustrate the fact that the maximal value of $\max_j|h_{j+1} - h_j|\sum_{j=0}^{d/2-1}|S_{j+1}(\Delta)|$ is significantly far from 0, and in addition grows in an expected rate which is closer to $\Omega(d)$. This empirical result supports the theoretical findings in  \nameref{subsec:Moment_analysis}, that RoPE's upper bound (\ref{rope_origin_ub}) is at least $\Omega(\sqrt{d})$. Furthermore, it is obvious from the plots that in a highly correlated setting, the average maximal value of $\max_j|h_{j+1} - h_j|\sum_{j=0}^{d/2-1}|S_{j+1}(\Delta)|$ and the $97.5$ percentile appear nearly twice as large as in the statistically independent case, independently of $\Delta$, which is consistent with the theoretical findings in (\ref{eq:abs_1st_moment_equal_case}) and (\ref{eq:abs_1st_moment_perp_case}).

\begin{figure}[ht!]
    \centering
    \begin{subfigure}{0.8\textwidth}
    \centering
    \includegraphics[width=\textwidth]{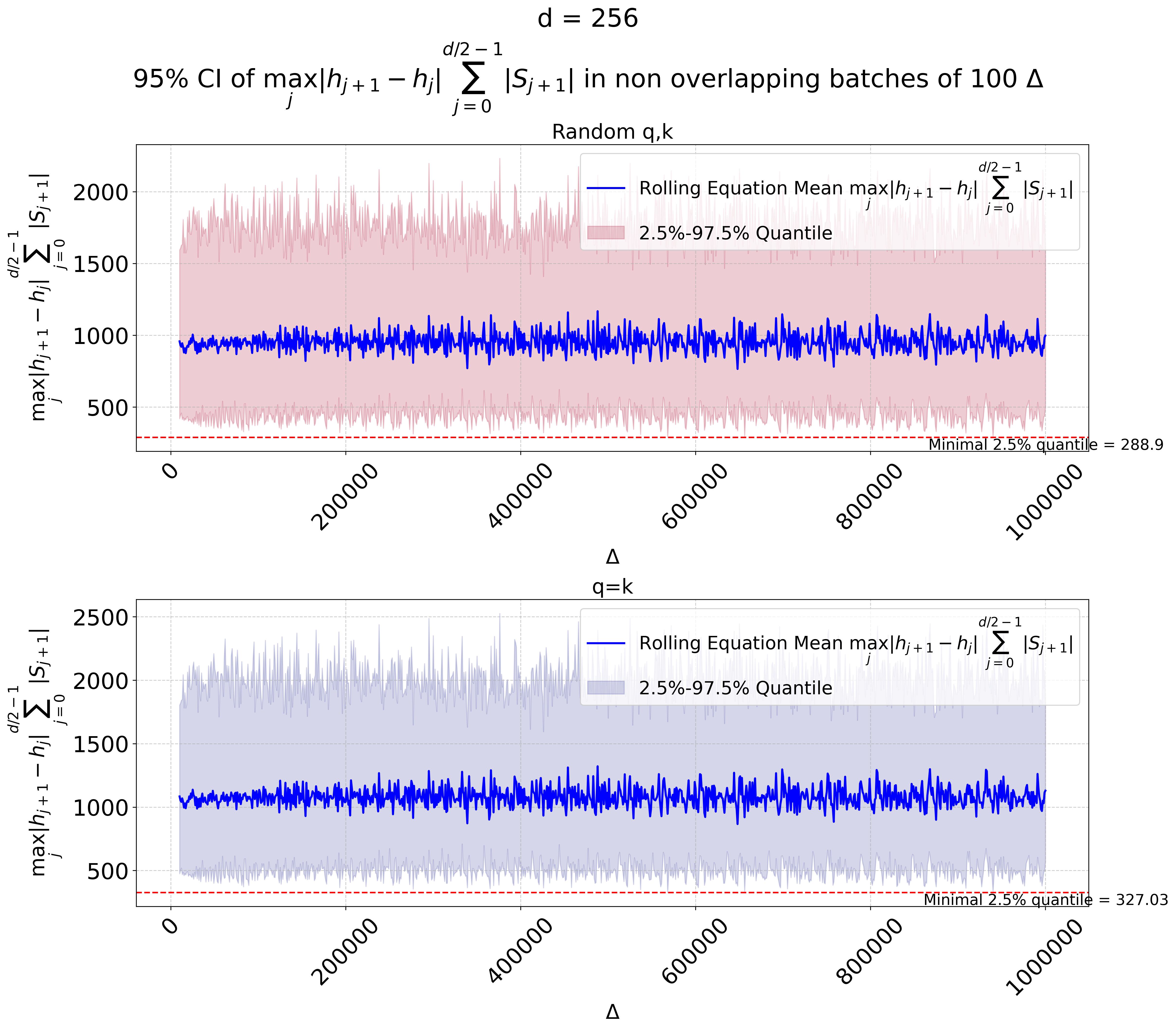}
    \caption{\label{fig:eq_37_d_aggregated_batches=256}}
   
    \end{subfigure}
\end{figure}

\begin{figure}[hbtp]
    \ContinuedFloat
    \centering
    \begin{subfigure}{0.8\textwidth}
    \centering
    \includegraphics[width=\textwidth]{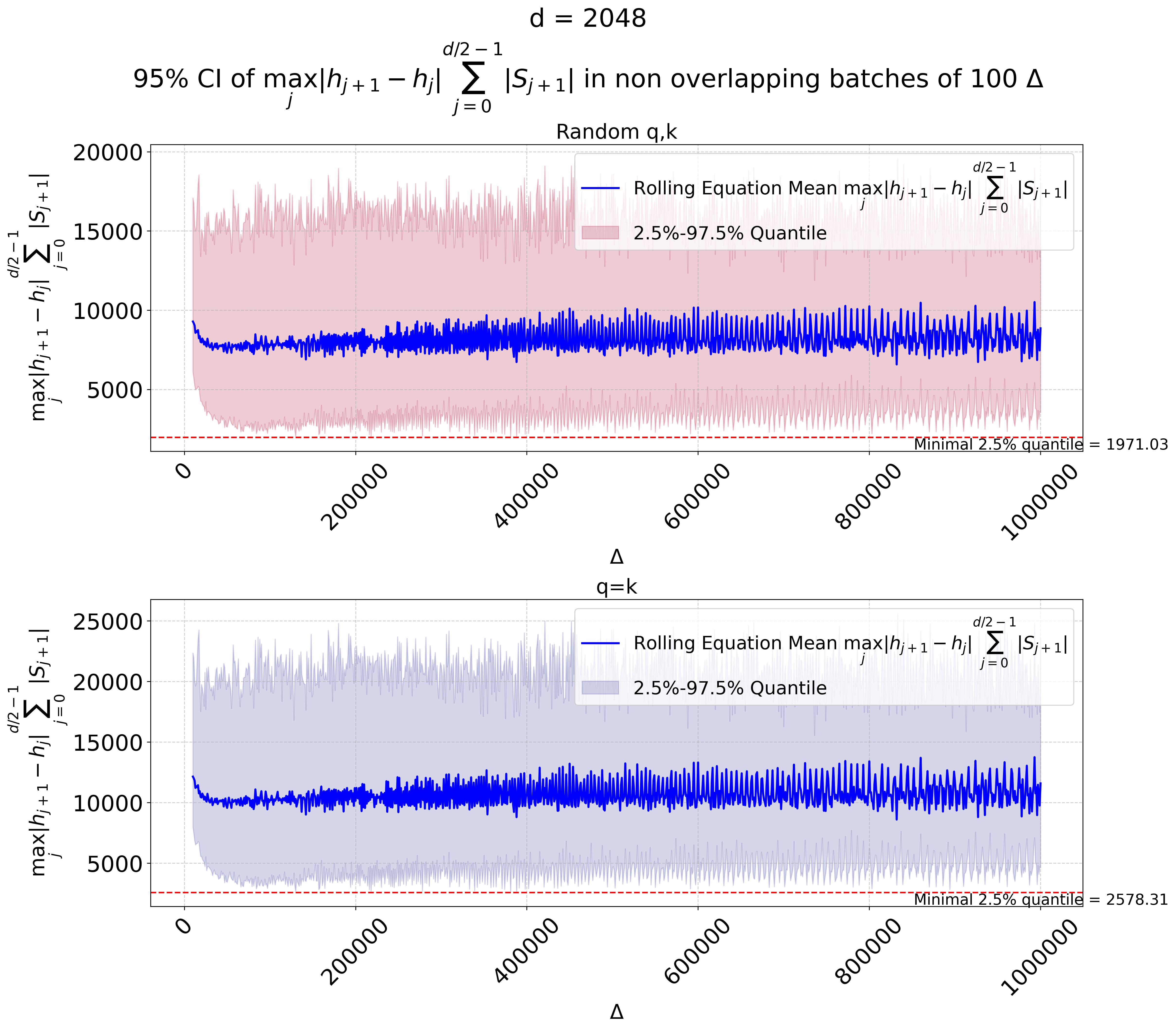}
    \caption{\label{fig:eq_37_d_aggregated_batches=2048}}
   
    \end{subfigure}
    \caption{Simulating the $\limsup$ of RoPE's upper bound limit for $d = 256$ and $d=2048$. The simulations clearly demonstrate the growth of the $\limsup$ with $d$, and its prominent distance from 0.}
\end{figure}

\FloatBarrier 




\section{Related Work}\label{related_work}

In this section, we review and analyze several prior works on RoPE's long-range decay in light of our results.

\paragraph{} We begin with \cite{ChenShouyuan2023PI} and \cite{YaRN}, whose authors observe that RoPE-based models struggle to generalize beyond their training sequence length and consequently propose \textit{Positional Interpolation} (PI)---rescaling the positional arguments so that they never exceed the maximum training sequence length. Although both works correctly identify RoPE's instability in long sequences, they attribute it to out-of-distribution extrapolation; by contrast, our results in Theorem~\ref{rope_origin_bounds_thm} indicate that they instead encountered RoPE's intrinsic $\Theta(\frac{1}{\sqrt{d}})$ long-range behavior. To analyze both PI methods within a common framework, consider a generalized formulation of RoPE~(\ref{RoPE_orig}):
\begin{flalign}\label{RoPE_orig_general}
    && S_{general}(\Delta)=\mathrm{Re}\left[\sum_{j=0} ^{d/2-1} g(h_{j}) e^{i \Delta f(\theta_j)} \right] &&
\end{flalign}
The authors of \cite{ChenShouyuan2023PI} set $g(h_j) = h_j$ and $f(\theta_j) = \frac{L}{L'}\theta_j$, where $L$ is the original training context length and $L'$ is the target context length to extrapolate to, thereby interpolating RoPE's relative positional arguments back into the original index range. However, whether $L$ or $L'$ grows, this formulation still exhibits the $\Theta(\frac{1}{\sqrt{d}})$ behavior established in Theorem~\ref{rope_origin_bounds_thm} in long range relative distances. Moreover, in the asymptotic limit $L' \to \infty$, the PI scheme in \cite{ChenShouyuan2023PI} eliminates the positional encoding effect altogether and converges to NoPE~\cite{NoPE}:
\begin{align}\label{pw_pi_solution}
    \lim_{\substack{L' \to \infty}}S_{general}(\Delta) & = \lim_{\substack{L' \to \infty \\}} \mathrm{Re}\left[\sum_{j=0} ^{d/2-1} g(h_{j}) e^{i \Delta \frac{L}{L'} \theta_j} \right]
    = \mathrm{Re}\left[\sum_{j=0} ^{d/2-1} h_{j} \cdot e^0\right] = q^Tk
\end{align}
Taken together with \cite{NoPE}, our results suggest that the empirical gains in \cite{ChenShouyuan2023PI} may stem from the diminishing effect of positional encoding as $L'$ increases, aligning with the superior length generalization of NoPE~\cite{NoPE} over RoPE.

Building on this framework, the authors of \cite{YaRN} propose two modifications to (\ref{RoPE_orig_general}) via $f(\theta_j)$. The first sets $f(\theta_j) = \theta_j \cdot (\frac{L'}{L})^{-2\frac{j}{d-2}} = \left(10^4 \cdot (\frac{L'}{L})^{\frac{d}{d-2}} \right)^{\frac{-2}{d}j}$, scaling high-frequency angles less aggressively than low-frequency ones, in contrast to the uniform scaling in \cite{ChenShouyuan2023PI}. They motivate this adjustment via Neural Tangent Kernel theory~\cite{ntk_aware}, which suggests that neural networks benefit more from high-frequency signals than from low-frequency ones. Their second modification sets $f(\theta_j) = \left(1-\gamma_j \right) \theta_j\frac{L}{L'} + \gamma_j \cdot \theta_j$, where $\gamma_j \in [0,1]$ is a filter designed to preserve higher frequencies while attenuating or interpolating lower ones, based on the number of cycles each $\theta_j$ completes relative to the original context length $L$. As $L' \to \infty$, this reduces to $f(\theta_j) = \gamma_j \cdot \theta_j$, retaining only the mid- to high-frequency components of RoPE:
\begin{align}\label{pw_yarn_solution}
    \lim_{\substack{L' \to \infty}}S_{general}(\Delta) = \lim_{\substack{L' \to \infty }} \mathrm{Re}\left[\sum_{j=0} ^{d/2-1} h_{j} e^{i \Delta \left( \left(1-\gamma_j \right) \theta_j\frac{L}{L'} + \gamma_j \cdot \theta_j \right)} \right] = \mathrm{Re}\left[\sum_{\gamma_j = 0} h_{j} + \sum_{\gamma_j > 0} h_{j} e^{i \Delta \gamma_j \cdot \theta_j} \right]
\end{align}
Unlike in (\ref{pw_pi_solution}), the positional encoding effect vanishes only for the lower frequencies while remaining active for the higher ones, which govern RoPE's asymptotic long-range behavior. Given the objective of \cite{YaRN}, it is reasonable to assume that the number of high-frequency terms grows on the order of $\Theta(d)$; consequently, RoPE is expected to oscillate around the constant contribution $\displaystyle \sum_{\gamma_j = 0} h_{j}$ with a magnitude of $\Theta(\frac{1}{\sqrt{d}})$.

\paragraph{} Taking a different approach, the authors of \cite{DoPE} propose filtering out the low-frequency components of RoPE, arguing that they induce an \textit{attention sink} and impair extrapolation. As in the PI works above, our results suggest that this phenomenon reflects RoPE's $\Theta(\frac{1}{\sqrt{d}})$ long-range behavior. Formally, the method in \cite{DoPE} sets $g(h_j) = \lambda_{H} h_j$, where $\lambda_H$ is an attention-head entropy-based indicator filter designed to remove low-frequency components while retaining high-frequency ones. The authors also propose a stochastic variant that applies an isotropic Gaussian filter to the low-frequency components rather than removing them completely, setting $\displaystyle g(h_j) = (1-\lambda_H) \epsilon_H h_j + \lambda_H h_j$ with $\epsilon_H \sim N(0, \sigma^2\mathbf{I})$. Although $\mathbb{E}[\epsilon_H] = 0$ causes the low-frequency terms to vanish on average, $\mathbb{V}(\epsilon_H) = \sigma^2 \mathbf{I}$ implies that RoPE's long-range magnitude also depends on $\sigma^2$, as shown by its variance:
0. 
\begin{align*}
    &\lim_{T \to \infty} \mathbb{V}_{\epsilon,\eta,\nu_T}\Bigl[
        \operatorname{Re}\Bigl( \sum_{j \in LF} \epsilon_H h_j e^{i\Delta\theta_j} + \sum_{j \in HF} h_j e^{i\Delta\theta_j} \Bigr)
    \Bigr] && \\ 
    & \underset{\epsilon \perp \!\!\! \perp \eta , \nu_T}{=} \lim_{T \to \infty} \Biggl[
        \sum_{j \in LF} \mathbb{V}_{\epsilon}[\epsilon_H] \,
        \mathbb{V}_{\eta,\nu_T}\Bigl[\operatorname{Re}\bigl(h_j e^{i\Delta\theta_j}\bigr)\Bigr] 
        + \sum_{j \in HF} \mathbb{V}_{\eta,\nu_T}\Bigl[\operatorname{Re}\bigl(h_j e^{i\Delta\theta_j}\bigr)\Bigr]
    \Biggr] && \\ 
    & = \lim_{T \to \infty} \Biggl[
        \sigma^2 \sum_{j \in LF}  \mathbb{V}_{\eta,\nu_T}\Bigl[\operatorname{Re}\bigl(h_j e^{i\Delta\theta_j}\bigr)\Bigr] + \sum_{j \in HF} \mathbb{V}_{\eta,\nu_T}\Bigl[\operatorname{Re}\bigl(h_j e^{i\Delta\theta_j}\bigr)\Bigr]
    \Biggr] && \\ & \underset{\text{\ref{eq:2nd_moment_expected_exponential}}}{=} \sigma^2 |LF|\Theta(\frac{1} {d}) + |HF|\Theta(\frac{1}{d}) &&
\end{align*}
From this expression, for any $\sigma^2 > 1$, the variance of RoPE exceeds $\Theta(\frac{1}{d})$, so RoPE itself can exceed $\Theta(\frac{1}{\sqrt{d}})$. Conversely, even when $\sigma^2$ is small, the number of high-frequency terms grows with $d$; hence RoPE still scales as $\Theta(\frac{1}{\sqrt{d}})$, albeit with a smaller constant factor than when $\sigma^2 = 1$.

\paragraph{} Another perspective on RoPE's inconsistent long-range decay is offered in \cite{RoundAndRound}, whose authors seek to explain why RoPE remains useful for LLM training despite lacking guaranteed decay. They present empirical evidence that in short-range sequences, Gemma 7B relies on high-frequency components to learn positional patterns, whereas low-frequency components primarily encode tokens' semantic information because they undergo the least rotation as relative distance increases. In long-range contexts, however, the authors note that low-frequency components may erroneously produce large values at large relative distances---an effect that likely motivated models such as LLaMA 3~\cite{LLAMA} to substantially increase RoPE's base wavelength to keep semantic representations stable. To examine the long-range impact of low frequencies, they conduct an empirical ablation study truncating low-frequency components and observe a negligible effect on LLM performance.

This finding follows directly from Theorem~\ref{equidistribution} under a minor modification to the base angles $\boldsymbol{\alpha}$ defined in Lemma~\ref{alpha_lemma} as a basis over $\mathbb{Q}$ for $(\theta_j)_{j=0,\dots,\frac{d}{2}-1}$. Let $\boldsymbol{\theta}_{HF} \subseteq (\theta_j)_{j=0,\dots,\frac{d}{2}-1}$ denote the retained frequency subset from the ablation study in \cite{RoundAndRound}. Clearly, $\boldsymbol{\alpha}$ spans $\boldsymbol{\theta}_{HF}$, so there exists a subset $\boldsymbol{\alpha}_{HF} \subseteq \boldsymbol{\alpha}$ that forms a basis for $\boldsymbol{\theta}_{HF}$. Defining $x_{HF}(\Delta) = \Delta \cdot \boldsymbol{\alpha}_{HF}$, Lemma~\ref{kron_weyl_lemma} applies directly, showing that as $\Delta \to \infty$, $x_{HF}(\Delta)$ uniformly fills a lower-dimensional torus $\mathbb{T}^{k'}$ with $k' < k$, and Theorem~\ref{equidistribution} holds accordingly. Letting $S_{HF}(\Delta) = \mathrm{Re}\left[\sum_{\theta_j \in HF} h_{j} e^{i \Delta \theta_j} \right]$ denote the truncated RoPE sum, Equation~(\ref{2nd_moment_ro_dist}) yields $\lim_{T \to \infty}\mathbb{E}_{\eta_{\boldsymbol{h}}, \nu_T}\left[ \left(\mathrm{Re}\left(S_{HF}(\Delta)\right)\right)^2 \right] = \frac{1}{2}\sum_{\theta_j \in HF} \mathbb{E}_{\eta_{h_j}} \left[ |h_{j}|^2 \right]$. Assuming $q, k \sim \eta$ (see Definition~\ref{prob_measures}) and noting that the number of high-frequency terms grows proportionally with $d$, the truncated version of RoPE also scales as $\Theta(\frac{1}{\sqrt{d}})$, though with a smaller constant factor than full RoPE owing to the fewer frequencies included.

\paragraph{} In a closely related theoretical study, the authors of \cite{rope_long_range_analysis} also distinguish between low- and high-frequency components, with a focus on RoPE's long-range behavior. Treating the relative distance between tokens as a discrete uniform random variable over a finite range, they model RoPE in large contexts as a normal random variable whose mean decays with context length and depends only on low-frequency terms, while its variance grows with context length and is governed solely by high-frequency terms. Supported by extensive empirical simulations, this framework leads to several conclusions that align with our own.

Specifically, the authors of \cite{rope_long_range_analysis} partition RoPE into low- and high-frequency partial sums using a threshold determined by the context limit $M$. They argue that for large $M$, the high-frequency partial sum has zero mean and variance $\frac{1}{2}\sum_{j \in HF}|h_j|^2$, whereas the low-frequency terms barely rotate---contributing negligible variance and an expected value of approximately $\sum_{j \notin HF}\mathrm{Re}\left( h_j \right)$. They therefore conclude that RoPE~(\ref{RoPE_orig}) has mean approximately $\frac{1}{2}\sum_{j \notin HF}\mathrm{Re}\left(h_j\right)$ and variance $\frac{1}{2}\sum_{j \in HF}|h_j|^2$. However, this characterization conflicts with Theorem~\ref{rope_origin_bounds_thm}, which shows that as $\Delta \to \infty$, RoPE oscillates around $0$ with magnitude $\Theta(\frac{1}{\sqrt{d}})$, and is therefore inaccurate in the asymptotic long-range regime. As shown above, the high-frequency partial sum $S_{HF}(\Delta)$ is $\Theta(\frac{1}{\sqrt{d}})$ as $\Delta \to \infty$. Applying the same reasoning to the low-frequency partial sum $S_{LF}(\Delta) = \mathrm{Re}\left[\sum_{\theta_j \in LF} h_{j} e^{i \Delta \theta_j} \right]$ with the threshold in \cite{rope_long_range_analysis} (which grows with $d$) shows that $S_{LF}(\Delta)$ also oscillates around $0$ with magnitude at least $\frac{1}{\sqrt{d}}$ as $\Delta \to \infty$. Consequently, we conclude that at large relative distances, RoPE, as the sum of $S_{LF}(\Delta)$ and $S_{HF}(\Delta)$, oscillates around $0$ with magnitude $\Theta(\frac{1}{\sqrt{d}})$. In short-range sequences, however, where $S_{LF}(\Delta)$ is barely rotated, the approximation in \cite{rope_long_range_analysis} remains reasonable.

Beyond these moment estimates, the authors of \cite{rope_long_range_analysis} invoke the Central Limit Theorem (CLT) to approximate RoPE by a normal random variable with mean $\sum_{j \in LF}\mathrm{Re}\left(h_j\right)$ and variance \newline $\frac{1}{2}\sum_{j \in HF}|h_j|^2$---an intriguing conclusion in light of our results. Their CLT argument relies on Lindeberg's condition, which requires RoPE's summands to be independent and treats RoPE as a sum of an asymptotically growing number of terms. By Lemma~\ref{alpha_lemma}, however, only the terms corresponding to the base angles $\boldsymbol{\alpha}$ are linearly independent over $\mathbb{Q}$, while all remaining terms depend on them. Because the high-frequency threshold in \cite{rope_long_range_analysis} does not directly account for these linear dependencies, the independence requirement of Lindeberg's condition is not guaranteed to hold. 

Regarding the growing-sum requirement, the analysis in \cite{rope_long_range_analysis} considers the high-frequency terms, whose number increases with $d$, and bounds the rate of convergence via a Berry--Esseen bound. We note, however, that as $d$ increases, RoPE forms a triangular array of trigonometric terms, which calls for a triangular-array CLT analysis. In triangular-array CLT theory, independence across entries within the array is likewise required. Because this property is not guaranteed in RoPE---and in particular not among its high-frequency terms---establishing CLT convergence requires a more delicate treatment and a different analytical perspective. One such perspective is provided by the theory of \textit{lacunary trigonometric series}~\cite{takahashi_lts}, within which triangular-array CLTs have been studied thoroughly in \cite{tri_arr_lts}. A lacunary trigonometric series is a trigonometric series in which the ratio between consecutive angles exceeds $1$ by a positive constant (see Subsection~\ref{lts_note} for further discussion). Since the angles in RoPE are monotonically ordered with a constant step in the exponent, its resemblance to a triangular-array lacunary trigonometric series is clear. According to \cite{tri_arr_lts}, a standardized triangular-array lacunary trigonometric series can converge via the CLT to an $N(0,1)$ distribution. Consequently, if this framework applies to RoPE, its standardized form would converge to an $N(0,1)$ random variable rather than to a shifted normal random variable as claimed in \cite{rope_long_range_analysis}. However, as noted in Subsection~\ref{lts_note}, substantial theoretical work would be required to verify whether RoPE indeed follows a triangular-array CLT, which lies outside the main focus of this paper.

\section{Summary and Conclusions}\label{discussion}

This paper provides an asymptotic perspective on RoPE~(\ref{RoPE_orig}), enabling an analysis of its long-range decay across scenarios of interest. Our results in Sections~\ref{rope_orig_object_analysis} and~\ref{RUBA} contradict the claim of guaranteed long-range decay in \cite{su2024roformer} and prove that RoPE's asymptotic behavior is independent of $\Delta$.

By modeling $\Delta$ as a discrete uniform random variable over an infinite horizon, we establish a rigorous theorem characterizing RoPE's long-range behavior and explaining previously observed empirical phenomena. Specifically, Theorem~\ref{equidistribution} allows us to view RoPE as a functional over $\mathbb{T}^k$ that, for any $q$ and $k$, vanishes in expectation and oscillates around $0$ with a magnitude determined by the inner product of $q$ and $k$, as shown in (\ref{1st_moment_exp_sum}) and (\ref{2nd_moment_rope}). A key consequence of Theorem~\ref{equidistribution} is that any variant of RoPE relying on a set of rotation angles linearly independent over $\mathbb{Q}$ will exhibit similar long-range behavior. Achieving true long-range decay therefore requires alternative formulations---such as that in \cite{xPose}, which applies an increasing exponential decay across RoPE's terms according to their frequency. Such approaches have been theoretically linked to other long-range sequence models, including \cite{Mamba} and \cite{S4}, as demonstrated in \cite{sel_RoPE} and \cite{Mamba3}; however, these methods lie outside the scope of this paper.

Furthermore, in the average case where $q$ and $k$ are random vectors on a $(d-1)$-dimensional unit hypersphere, RoPE scales as $\Theta(\frac{1}{\sqrt{d}})$ (see~(\ref{eq:2nd_moment_expected_exponential})), whereas under uniform sampling from the standard basis it can remain $\Theta(1)$ (see~(\ref{one_hot_dp_var})). These results are illustrated in Figure~\ref{fig:RoPE_Simulations}, which simulates a normalized version of RoPE as $\Delta \to \infty$: the scores clearly oscillate around $0$ and closely match the corresponding theoretical normal distributions. Although we do not prove CLT convergence to a normal distribution, this empirical fit may be explained by the lacunary series theorem discussed in Subsection~\ref{lts_note}. Taken together, these findings call into question the effectiveness of RoPE's long-range decay in high dimensions.

In addition, we show in (\ref{rub_s_final_lb}) that when $q$ and $k$ are sampled uniformly from a $(d-1)$-dimensional unit hypersphere, RoPE's upper bound~(\ref{rope_origin_ub}) from \cite{su2024roformer} grows at a rate of $\Omega(\sqrt{d})$, and that $\frac{\sum_{j=0}^{d/2-1}|S_{j+1}(\Delta)|}{d/2} = \Omega(\sqrt{d})$. Figures~\ref{fig:eq_37_d_aggregated_batches=256} and~\ref{fig:eq_37_d_aggregated_batches=2048} corroborate these findings by simulating $\limsup_{T\to\infty}\left\{\max_j|h_{j+1} - h_j|\sum_{j=0}^{d/2-1}|S_{j+1}(\Delta)| \right\}$ for $q \perp \!\!\! \perp k$ and $q = k$, empirically illustrating growth at an expected rate closer to $\Omega(d)$.

Finally, in Section~\ref{related_work}, we examine several recent studies on RoPE's long-range decay through the lens of our theoretical results, evaluating how our findings bear on their conclusions and offering an alternative perspective on the underlying mechanisms.

\section{Appendix}\label{appendix}

\subsection{Analysis of  \texorpdfstring{$\mathbb{E}_\mu[|S_{j+1}|]$}{E(mu)[|S(j+1)|]} for a General Index \texorpdfstring{$j$}{j}}\label{Sj_general_case}

In the \nameref{abs_exp_sum_analysis}, we analyzed $|S_{(\frac{d}{2}-1)+1}(\Delta)|$, which is the last term in RoPE's upper bound exponential sum  $\sum_{j=0}^{\frac{d}{2}-1}|S_{j+1}(\Delta)|$. In this subsection we will provide a proof that $\mathbb{E}_\mu[|S_{j+1}(\boldsymbol{x})|] = \Omega(\sqrt{j})$, as was claimed in the \nameref{abs_exp_sum_analysis}. Using the mapping of $\alpha_r$ in (\ref{alpha_mapping}), we will follow the same path of analysis from the \nameref{abs_exp_sum_analysis} to provide a lower bound for the general case. As was seen there in equation (\ref{holder}), H\"{o}lder's inequality provides a lower bound for $\mathbb{E}_\mu[|S_{j+1}(\boldsymbol{x})|]$, where we are required to calculate $\mathbb{E}_\mu[|S_{j+1}(\boldsymbol{x})|^2]$ and $\mathbb{E}_\mu[|S_{j+1}(\boldsymbol{x})|^4]$. Starting with $\mathbb{E}_\mu[|S_{j+1}(\boldsymbol{x})|^4]$, we found in the \nameref{abs_exp_sum_analysis} that 
the only terms that do not vanish in the calculations are the following:
\begin{enumerate}
    \item $\mathbb{E}_\mu \left[ \sum_{\substack{r_e = 0 \\ r_1 = r_2 = r_3 = r_4} }^{k-1} |G_{r_e}(x_{r_e})|^4\right]$
    \item $\mathbb{E}_\mu\left[\sum_{\substack{r_{e_1},r_{e_2} \\ (r_1 = r_2) \neq (r_3 = r_4)}}|G_{r_{e_1}}(x_{r_{e_1}})|^2|G_{r_{e_2}}(x_{r_{e_2}})|^2\right]$ \newline 
    $= \mathbb{E}\mu\left[ \sum_{\substack{r_{e_1}, r_{e_2} = 0 \\ (r_1 = r_3) \neq (r_2 = r_4)} } |G_{r_{e_1}}(x_{r_{e_1}})|^2|G_{r_{e_2}}(x_{r_{e_2}})|^2 \right] $
\end{enumerate}
Denote $a = (10^8)^{\frac{1}{k}}$. For the first term $\mathbb{E}_\mu \left[ \sum_{\substack{r_e = 0 \\ r_1 = r_2 = r_3 = r_4} }^{k-1} |G_{r_e}(x_{r_e})|^4\right]$, we find that for all $j$:
\begin{align*}
    \lvert G_r(x_r)_j \rvert^4 & = \lvert G_r(x_r)_j \overline{G_r(x_r)_j} \rvert ^2 = \Biggl( \sum_{c_1 = 0}^{\frac{d}{2k}-1} \sum_{c_2 = 0}^{\frac{d}{2k}-1} e^{i(a^{-c_1}-a^{-c_2}) x_r} \mathbb{I}\left\{ c_1, c_2 \leq c_j \right\} \\
     & + e^{i a^{-(c_j+1)} x_r} \mathbb{I}\left\{ r \leq r_j \right\} \sum_{c=0}^{\frac{d}{2k}-1} e^{i a^{-c} x_r} \mathbb{I}\left\{c \leq c_j \right\} \\
     & + e^{i a^{-(c_j +1)}x_r} \mathbb{I} \left\{ r \leq r_j \right\} \sum_{c=0}^{\frac{d}{2k}-1}e^{-ia^{-c}x_r} \mathbb{I} \left\{ c \leq c_j \right\}+ e^{i0} \mathbb{I}\left\{ r \leq r_j \right\} \Biggr)^2 \\
     & = \Biggl( \sum_{c_1 = c_2 \leq c_j} e^{i0} + \sum_{c_1 \neq c_2} e^{i(a^{-c_1} - a^{-c_2}) x_r} \mathbb{I} \left\{ c_1, c_2 \leq c_j \right\} \\ 
     & \qquad \qquad + \sum_{c=0}^{c_j}e^{i(a^{-c} - a^{-(c_j + 1}) x_r} \mathbb{I} \{ r \leq r_j\} \\
     & \qquad \qquad + \sum_{c=0}^{c_j} e^{-i(a^{-c} - a^{-(c_j + 1)}) x_r} \mathbb{I} \{ r \leq r_j \} + \mathbb{I} \{ r \leq r_j \} \Biggr)^2 \\
     & = \Biggl( (c_j + \mathbb{I}\{ r \leq r_j \}) + \sum_{c_1 \neq c_2 \leq c_j}e^{i(a^{-c_1}- a^{-c_2}) x_r} \\
     & \qquad \qquad + \sum_{c=0}^{c_j}e^{-i (a^{-c} - a^{-(c_j + 1)})x_r} \mathbb{I} \{ r \leq r_j \} \\ & \qquad \qquad + \sum_{c=0}^{c_j}e^{-i (a^{-c} - a^{(c_j + 1)})x_r} \mathbb{I} \{ r \leq r_j \} \Biggr)^2 \\
     & = (c_j + \mathbb{I}\{ r \leq r_j \})^2 + (\sum_{c_1 \neq c_2 \leq c_j}e^{i(a^{-c_1} -a^{-c_2}) x_r})^2 \\
     & \qquad \qquad  + (\sum_{c=0}^{c_j}e^{-i (a^{-c} - a^{-(c_j + 1)})x_r} \mathbb{I} \{ r \leq r_j \})^2 \\ & \qquad \qquad + (\sum_{c=0}^{c_j}e^{-i (a^{-c} - a^{(c_j + 1)})x_r} \mathbb{I} \{ r \leq r_j \})^2 \\
     & \qquad \qquad + 2(c_j + \mathbb{I}\{ r \leq r_j \}) \biggl( \sum_{c_1 \neq c_2 \leq c_j}e^{i(a^{-c_1} - a^{-c_2}) x_r}  \\ & \qquad \qquad \qquad \qquad +  \sum_{c=0}^{c_j}e^{-i (a^{-c} - a^{-(c_j + 1)})x_r} \mathbb{I} \{ r \leq r_j \} \\
     & \phantom{ + 2(c_j + \mathbb{I}\{ r \leq r_j \})} + \sum_{c=0}^{c_j}e^{-i (a^{-c} - a^{(c_j + 1)})x_r} \mathbb{I} \{ r \leq r_j \}  \biggr) \\
     & \qquad \qquad + 2 \sum_{c_1 \neq c_2 \leq c_j}e^{i(a^{-c_1} - a^{-c_2}) x_r} \biggl( \sum_{c=0}^{c_j}e^{-i (a^{-c} - a^{-(c_j + 1)})x_r} \mathbb{I} \{ r \leq r_j \} \\ 
     & \qquad \qquad \qquad \qquad + \sum_{c=0}^{c_j}e^{i (a^{-c} - a^{-(c_j + 1)})x_r} \mathbb{I} \{ r \leq r_j \} \biggr) \\
     & \qquad \qquad + 2 \sum_{c=0}^{c_j} e^{i(a^{-c} - a^{-(c_j+1)}) x_r} \mathbb{I} \left\{ r \leq r_j \right\}  \sum_{c=0}^{c_j} e^{-i(a^{-c} - a^{-(c_j+1)}) x_r} \mathbb{I} \left\{ r \leq r_j \right\} \\
     & = (c_j + \mathbb{I}\{ r \leq r_j \})^2
     + \biggl(\sum_{c_1 \neq c_2 \leq c_j}e^{i(a^{-c_1} - a^{-c_2}) x_r} \cdot \sum_{d_1 \neq d_2 \leq c_j}e^{i(a^{-d_1} - a^{-d_2}) x_r}\biggr) \\
     & \qquad \qquad + \sum_{c=0}^{c_j}e^{-i (a^{-c} - a^{-(c_j + 1)})x_r} \cdot \sum_{c=0}^{c_j}e^{-i (a^{-c} - a^{-(c_j + 1)})x_r} \mathbb{I} \{ r \leq r_j \} \\
     & \qquad \qquad + \sum_{c=0}^{c_j}e^{i (a^{-c} - a^{-(c_j + 1)})x_r} \cdot \sum_{c=0}^{c_j}e^{i (a^{-c} - a^{-(c_j + 1)})x_r} \mathbb{I} \{ r \leq r_j \} \\
     & \qquad \qquad + 2(c_j + \mathbb{I}\{ r \leq r_j \}) \biggl( \sum_{c_1 \neq c_2 \leq c_j}e^{i(a^{-c_1} - a^{-c_2}) x_r}  \\ 
     & \qquad \qquad \qquad \qquad +  \sum_{c=0}^{c_j}e^{-i (a^{-c} - a^{-(c_j + 1)})x_r} \mathbb{I} \{ r \leq r_j \} \\
     & \phantom{ + 2(c_j + \mathbb{I}\{ r \leq r_j \})} + \sum_{c=0}^{c_j}e^{-i (a^{-c} - a^{(c_j + 1)})x_r} \mathbb{I} \{ r \leq r_j \}  \biggr) \\
     & \qquad \qquad + 2 \sum_{c_1 \neq c_2 \leq c_j}e^{i(a^{-c_1} - a^{-c_2}) x_r} \sum_{c=0}^{c_j}e^{-i (a^{-c} - a^{-(c_j + 1)})x_r} \mathbb{I} \{ r \leq r_j \}\\
     & \qquad \qquad + 2 \sum_{c_1 \neq c_2 \leq c_j}e^{i(a^{-c_1} - a^{-c_2}) x_r}\sum_{c=0}^{c_j}e^{i (a^{-c} - a^{-(c_j + 1)})x_r} \mathbb{I} \{ r \leq r_j \} \\
     & \qquad \qquad + 2\biggl( \sum_{c=0}^{c_j}e^{i0} + \sum_{c_1 \neq c_2 \leq c_j} e^{i(a^{-c_1} - a^{-(c_j + 1)})x_r - (a^{-c_2} - a^{-(c_j + 1)})x_r} \biggr)\mathbb{I}\{ r \leq r_j \} \\
     & = (c_j + \mathbb{I}\{ r \leq r_j \})^2 + \left( \sum_{\substack{c_1=d_2 \\c_2 = d_1}} e^{i0} + \sum_{\substack{c_1,c_2,d_1,d_2 \\\notin \{c_1=d_2,c_2 = d_1\}}} e^{i(a^{-c_1} - a^{-c_2} + a^{-d_1} + a^{-d_2})x_r}
     \right) \\
     &\qquad + \left( \sum_{c=0}^{c_j} e^{-2i(a^{-c} - a^{-(c_j+1)})x_r} + \sum_{c_1 \neq c_2 \leq c_j} e^{-i(a^{-c_1} - a^{-c_2}-2a^{-c_j+1})x_r} \right)\mathbb{I}\{ r \leq r_j \} \\
     & \qquad + \left( \sum_{c=0}^{c_j} e^{2i(a^{-c} - a^{-(c_j+1)})x_r} + \sum_{c_1 \neq c_2 \leq c_j} e^{i(a^{-c_1} - a^{-c_2}-2a^{-c_j+1})x_r} \right)\mathbb{I}\{ r \leq r_j \} \\
     & \qquad + 2(c_j + \mathbb{I}\{ r \leq r_j \}) \biggl( \sum_{c_1 \neq c_2 \leq c_j}e^{i(a^{-c_1} - a^{-c_2}) x_r} +  \sum_{c=0}^{c_j}e^{-i (a^{-c} - a^{-(c_j + 1)})x_r} \mathbb{I} \{ r \leq r_j \} \\
     & \qquad \phantom{ + 2(c_j + \mathbb{I}\{ r \leq r_j \})} + \sum_{c=0}^{c_j}e^{-i (a^{-c} - a^{(c_j + 1)})x_r} \mathbb{I} \{ r \leq r_j \}  \biggr) \\
     & + 2 \sum_{c_1 \neq c_2 \leq c_j}e^{i(a^{-c_1} - a^{-c_2}) x_r} \sum_{c=0}^{c_j}e^{-i (a^{-c} - a^{-(c_j + 1)})x_r} \mathbb{I} \{ r \leq r_j \}
    \\
     & \qquad + 2 \sum_{c_1 \neq c_2 \leq c_j}e^{i(a^{-c_1} - a^{-c_2}) x_r}\sum_{c=0}^{c_j}e^{i (a^{-c} - a^{-(c_j + 1)})x_r} \mathbb{I} \{ r \leq r_j \} \\
     & \qquad + 2\biggl( \sum_{c=0}^{c_j}e^{i0} + \sum_{c_1 \neq c_2 \leq c_j} e^{i(a^{-c_1} - a^{-(c_j + 1)})x_r - (a^{-c_2} - a^{-(c_j + 1)})x_r} \biggr)\mathbb{I}\{ r \leq r_j \}
\end{align*}
Taking the expectation of  
the above expression will eliminate the terms with a rational power. As a result we will denote those terms with $C$:
\begin{align}
    & \lvert G_r(x_{r})_j \rvert^4  = \left( c_j + \mathbb{I}\{ r \leq r_j \} \right)^2 + c_j(c_j-1) + 2c_j\mathbb{I}\{ r \leq r_j \} + C 
\end{align}
This leads to the conclusion that:
\begin{align}
    & \mathbb{E}_\mu \biggl[ \lvert G_r(x_{r})_j \rvert^4 \biggr] = \left( c_j + \mathbb{I}\{ r \leq r_j \} \right)^2 + c_j(c_j-1) + 2c_j\mathbb{I}\{ r \leq r_j \}
\end{align}
Continuing with the second expression:
\begin{align*}
& \mathbb{E}_\mu\left[\sum_{\substack{r_{e_1},r_{e_2} \\ (r_1 = r_2) \neq (r_3 = r_4)}}|G_{r_{e_1}}(x_{r_{e_1}})_j|^2|G_{r_{e_2}}(x_{r_{e_2}})_j|^2\right] \\ = & \mathbb{E}_\mu\left[ \sum_{\substack{r_{e_1}, r_{e_2} = 0 \\ (r_1 = r_3) \neq (r_2 = r_4)} } |G_{r_{e_1}}(x_{r_{e_1}})_j|^2|G_{r_{e_2}}(x_{r_{e_2}})_j|^2 \right]   
\end{align*}
The axes of the Torus $\mathbb{T}^k$ are independent, thus we have that for every pair of $e_1 \neq e_2$: \newline
$\mathbb{E}_\mu\left[|G_{r_{e_1}}(x_{r_{e_1}})|^2|G_{r_{e_2}}(x_{r_{e_2}})|^2\right] = \mathbb{E}_\mu\left[|G_{r_{e_1}}(x_{r_{e_1}})|^2 \right] \mathbb{E}_\mu\left[ |G_{r_{e_2}}(x_{r_{e_2}})|^2 \right]$, hence it is enough to examine only a general term $\mathbb{E}_\mu\left[ |G_{r}(x_{r})|^2 \right]$:
\begin{flalign*}
\mathbb{E}_\mu\left[|G_{r}(x_{r})_j|^2\right] = & \mathbb{E}_\mu \Biggl[ (c_j + \mathbb{I} \{ r \leq r_j\}) + \sum_{c_1 \neq c_2 \leq c_j}e^{i (a^{-c} -a^{-(c_j + 1)}) x_{r}} \\ 
& + \sum_{c=0}^{c_j}e^{-i(a^{-c} - a^{-(c_j + 1)})x_r}\mathbb{I}\{ r \leq r_j\} + \sum_{c=0}^{c_j}e^{i(a^{-c} - a^{-(c_j + 1)})x_r} \mathbb{I}\{ r \leq r_j\} \biggr] \\
& = (c_j + \mathbb{I}\{ r \leq r_j \})
\end{flalign*}
Thus, for any pair $r_1, r_2$:
\begin{equation}
    \mathbb{E}_\mu\left[|G_{r_1}(x_{r_1})_j|^2\right] \mathbb{E}_\mu\left[|G_{r_2}(x_{r_2})_j|^2\right] = (c_j + \mathbb{I}\{ r_1 \leq r_j \}) (c_j + \mathbb{I}\{ r_2 \leq r_j \})
\end{equation}
Now, we can calculate the entire term $\mathbb{E}_\mu[|S_{j+1}(\boldsymbol{x})|^4]$ for a single index $j$:
\begin{flalign}\label{eq:4th_moment_general_index}
    & \mathbb{E}_\mu[|S_j+1|^4] = \sum_{r=0}^{k-1}\mathbb{E}_\mu[|G_r(x_r)_j|^4] + 2 \sum_{r_1=0}^{k-1} \sum_{r_2=0}^{k-1}(c_j + \mathbb{I}\{r_1 \leq r_j\})(c_j + \mathbb{I}\{r_2 \leq r_j\}) \nonumber && \\
    & \qquad = \sum_{r=0}^{k-1}(c_j + \mathbb{I}\{ r \leq r_j \})^2 + 2\sum_{r_1=0}^{k-1}\sum_{r_2=0}^{k-1}(c_j + \mathbb{I}\{r_1 \leq r_j\})(c_j + \mathbb{I}\{r_2 \leq r_j\}) \nonumber && \\
    & \qquad = \sum_{r=0}^{k-1}\left(k \cdot \frac{c_j}{k} + \frac{r_j}{k} - (\frac{r_j}{k} -\mathbb{I}\{ r \leq r_j \}) \right)^2 \nonumber &&\\
    & \qquad \qquad + 2\sum_{r_1=0}^{k-1}\sum_{r_2=0}^{k-1}\left(k \cdot \frac{c_j}{k} + \frac{r_j}{k} -( \frac{r_j}{k} - \mathbb{I}\{r_1 \leq r_j\}) \right) \left(k \cdot \frac{c_j}{k} + \frac{r_j}{k} - (\frac{r_j}{k} - \mathbb{I}\{r_2 \leq r_j\}) \right) \nonumber &&\\
    & \qquad \underset{j = k\cdot c_j + r_j}{=} \frac{1}{k^2}\sum_{r=0}^{k-1}\left( j - (\frac{r_j}{k} -\mathbb{I}\{ r \leq r_j \}) \right)^2 \nonumber && \\
    & \qquad \qquad + \frac{2}{k^2}\sum_{r_1=0}^{k-1}\sum_{r_2=0}^{k-1}\left( j- ( \frac{r_j}{k} - \mathbb{I}\{r_1 \leq r_j\}) \right) \left( j- (\frac{r_j}{k} - \mathbb{I}\{r_2 \leq r_j\}) \right) \nonumber &&\\
    & \qquad \leq \frac{1}{k^2} \cdot k j^2 + \frac{2}{k^2} k(k-1)j^2 = \frac{j^2 + (k-1)j^2}{k} = j^2 &&
\end{flalign}
Following the results of $\mathbb{E}_\mu[|G_r(x_r)_j|^2]$, we can easily calculate the entire term $\mathbb{E}_\mu[|S_{j+1}(\boldsymbol{x})|^2]$:
\begin{align}\label{eq:2nd_moment_general_index}
    \mathbb{E}_\mu[|S_{j+1}(\boldsymbol{x})|^2] & = \sum_{r=0}^{k-1}(c_j + \mathbb{I}\{ r \leq r_j \}) = \sum_{r=0}^{k-1}\left( c_j + \frac{r_j}{k} -(\frac{r_j}{k} - \mathbb{I}\{ r \leq r_j \}) \right) \nonumber \\
    & = \sum_{r=0}^{k-1}(c_j + \frac{r_j}{k}) -\sum_{r=0}^{k-1}(\frac{r_j}{k} - \mathbb{I}\{ r \leq r_j \}) \nonumber \\
    & = j - (r_j - \sum_{r=0}^{k-1}\mathbb{I} \{ r \leq r_j \}) = j - (r_j - r_j) = j
\end{align}

Substituting both findings of (\ref{eq:4th_moment_general_index}) and (\ref{eq:2nd_moment_general_index}) in H\"{o}lder's inequality, we find that $\forall j:$
\begin{equation}
    \mathbb{E}_\mu\left\{|S_{j+1}(\boldsymbol{x})|\right\} \geq \frac{\mathbb{E}_\mu\left\{|S_{j+1}(\boldsymbol{x})|^2\right\}^{3/2}}{\mathbb{E}_\mu\left\{|S_{j+1}|^4\right\}^{1/2}} \iff \mathbb{E}_\mu\left\{|S_{j+1}(\boldsymbol{x})|\right\} \geq\frac{j^{3/2}}{(j^{2})^{1/2}} = j^{1/2}
\end{equation}
Thus, $\mathbb{E}_\mu\left[\sum_{j=0}^{d/2-1}|S_{j+1}(\boldsymbol{x})|\right]$ could be bounded from below as follows:
\begin{align}
    \mathbb{E}_\mu\left[ \sum_{j=0}^{d/2-1}|S_{j+1}(\boldsymbol{x})|\right] & = \sum_{j=0}^{d/2-1}\mathbb{E}_\mu\left[ |S_{j+1}(\boldsymbol{x})|\right] \geq \sum_{j=0}^{d/2-1}j^{1/2} = \sum_{j=0}^{d/2-1}j^{1/2} \underset{(*)}{\geq} \left( \frac{2}{3}(\frac{d}{2})^{3/2} + \frac{1}{2}\sqrt{\frac{d}{2}} \right) \nonumber\\
    & \geq \frac{2}{3}(\frac{d}{2})^{3/2} = \Omega(d^{3/2})
\end{align}
\begin{align}\label{root_indices_sum_lower_bound}
    (*)\sum_{j=0}^{d/2-1}(j+1)^{0.5} & \geq \frac{2}{3}(\frac{d}{2})^{\frac{3}{2}} + \frac{1}{2}\sqrt{\frac{d}{2}}
\end{align}

\subsection{Auxiliary Lemmas}

\begin{lemma}\label{radial_angular_independence}
    Assume $q'\sim \gamma_{q'}$ as defined in Definition \ref{prob_measures}. Then the radial and angular parts of $q'$ are independent, i.e. $q \perp\!\!\! \perp || q' ||^2$ 
\end{lemma}

\begin{labeledproof}{prf:radial_angular_independence}\mbox{}\\
    Given our definitions above, the joint density of $q$ (or $k$) is as follows:
    $$f_{\gamma_q'}(q') = \Pi_{i=1}^{d}\frac{1}{\sqrt{2 \pi}} \cdot e^{\frac{{q'}_i^2}{2}} = \left( \frac{1}{\sqrt{2 \pi}} \right)^d e^{-\frac{||{q'}||^2}{2}}$$
    In order to see the independence between the radial and directional parts, we should change the coordinate system to polar from Cartesian. To accomplish that, we apply a change of variables to $(r, \Phi)$, where $r$ is the radius, and $\Phi$ is the set of angles that rotates the vector around the dimension. With this setting, we change the variables of each coordinate as follows:
    \begin{align*}
        & q'_1 = r\cos(\phi_1)     \\
        & q'_2 = r\cos(\phi_2)\sin(\phi_1) \\
        & q'_3 = r\cos(\phi_3)\sin(\phi_2)\sin(\phi_1) \\
        & \vdots \\
        & q'_{d-1} = r\cos(\phi_{d-1})\sin(\phi_{d-2})\cdots\sin(\phi_1) \\
        & q'_{d} = r\sin(\phi_{d-1})\sin(\phi_{d-2})\cdots\sin(\phi_1)
    \end{align*}
    As we changed the coordinate system, we should normalize the density by the determinant of the Jacobian:
    $$|J| = \begin{vmatrix}
        \frac{d{q'}_1}{dr} & \frac{d{q'}_1}{d\phi_1} & \cdots & \frac{d{q'}_1}{d\phi_{d-1}} \\
        \frac{d{q'}_2}{dr} & \frac{d{q'}_2}{d\phi_1} & \cdots & \frac{d{q'}_2}{d\phi_{d-1}} \\
        \vdots & \vdots & \vdots & \vdots \\
        \frac{d{q'}_d}{dr} & \frac{d{q'}_d}{d\phi_1} & \cdots & \frac{d{q'}_d}{d\phi_{d-1}} 
    \end{vmatrix}$$
    We will prove by induction that $|J_d| = r^{d-1}\Pi_{j=1}^{d-2}\sin^{d-1-j}(\phi_j)$:
    \begin{enumerate}
        \item Base case $d=2$:
        \begin{itemize}
            \item ${q'}_1 = r\cos(\phi_1), {q'}_2 = r\sin(\phi_1)$
            \item $|J_2| = \begin{vmatrix}
            \cos(\phi_1) & -r\sin(\phi_1) \\
            \sin(\phi_1) & r\cos(\phi_1)
        \end{vmatrix} = r(\cos^2(\phi_1) + \sin^2(\phi_1)) = r = r^{2-1}\sin(\phi_1)^{2-1-1}$
        \end{itemize}
        \item d = 3:
        \begin{itemize}
            \item ${q'}_1 = r\cos(\phi_1), {q'}_2 = r\sin(\phi_1)\cos(\phi_2), {q'}_3 = r\sin(\phi_1)\sin(\phi_2)$
            \item 
            \begin{align*}
            |J_3| & = \begin{vmatrix}
            \cos(\phi_1) & -r\sin(\phi_1) & 0\\
            \sin(\phi 1)\cos(\phi_2) & r\cos(\phi1)\cos(\phi_2) & -r\sin(\phi_1)\sin(\phi2) \\
            \sin(\phi_1)\sin(\phi_2) & r\cos(\phi_1)\sin(\phi_2) & r\sin(\phi_1)\cos(\phi_2) 
            \end{vmatrix} \\ 
            & = \cdots = r^2\sin(\phi_1) = r^{3-1}\Pi_{j=1}^{3-2}\sin^{3-1-j}(\phi_j)
            \end{align*}
        \end{itemize}
        \item Induction Step \\
        Assume the induction hypothesis is true for $d-1$, i.e: $$|J_{d-1}| = r^{(d-1)-2}\Pi_{j=1}^{(d-1)-2}\sin^{(d-1)-1-j}(\phi_j)$$
        Applying the assumption to the last coordinates ${q'}_2,\dots,{q'}_d$ will yield:
        $$|J_{\rho,\phi_2\dots,\phi_{d-1}}| = \rho^{d-2}\Pi_{j=2}^{d-2}\sin^{d-1-j}(\phi_j)$$
        where $\rho$ is the radius of that subspace. 
        \item Proof for $d$ \\
        The differential volume of the subspace spanned by the coordinates ${q'}_2,\dots,{q'}_d$ satisfies :
        $$d{q'}_1 d{q'}_2\cdots d{q'}_d = |J_{\rho,\phi_2\dots,\phi_{d-1}}|d_{\rho}d_{\phi_2}\dots,d_{\phi_{d-1}}$$
        As ${q'}_2,\dots,{q'}_d$ are perpendicular to ${q'}_1$, by removing the projection of $r$ on ${q'}_1$, we can find $\rho$ to be the projection of $r$ to the subspace of ${q'}_2,\dots,{q'}_d$, i.e:
        $${q'}_1 = r\cos(\phi_1), \rho = r\sin(\phi_1)$$
        And also, if we look at the 2-dimensional circle defined by the axes of ${q'}_1, \rho$, we have the following change of variables result:
        $$d {q'}_1 \cdot d\rho = r \cdot dr \cdot d\phi_1$$
        Combining both we find the following:
        \begin{align*}
            & dV_d = (d{q'}_1 \cdot d_\rho ) \left( \frac{d{q'}_2 \cdot d{q'}_3 \cdots d{q'}_d}{d\rho} \right) \iff \\
            & dV_d = (r \cdot dr \cdot d\phi_1)(|J_{\rho,\phi_2\dots,\phi_{d-1}}|d\phi_2 \cdot d\phi_3 \cdots \phi_{d-1}) \iff \\
            &dV_d = r|J_{\rho,\phi_2\dots,\phi_{d-1}}| (dr \cdot d\phi_1 \cdots d\phi_{d-1}) \iff dV_d = |J_d|(dr \cdot d\phi_1 \cdots d\phi_{d-1})
        \end{align*}
        We substitute our definition of $\rho$ into $|J_d|$:
        \begin{align*}
            |J_d| & = r|J_{\rho,\phi_2\dots,\phi_{d-1}}| \iff |J_d| = r \left( \rho^{d-2}\Pi_{j=2}^{d-2}\sin^{d-1-j}(\phi_j) \right) \\
            \iff |J_d| & = r \left( (r\sin(\phi_1))^{d-2} \Pi_{j=2}^{d-2}\sin^{d-1-j}(\phi_j) \right) \\
            \iff |J_d| & = r^{d-1}\Pi_{j=1}^{d-2}\sin^{d-1-j}(\phi_j)
        \end{align*}
        \end{enumerate}
    Now, we can substitute $|J_d|$ back in our change of variables equation:
    \begin{align*}
        f_{R,\Phi}(r,\phi) = & |J_d|f_q(r\cos(\phi_1), r\cos(\phi_2)\sin(\phi_1), \dots_, r\cos(\phi_{d-1})\sin(\phi_{d-2}))\cdots \sin(\phi_1), \\
        & r\sin(\phi_{d-1})\sin(\phi_{d-2}))\cdots \sin(\phi_1) ) \iff \\
        f_{R,\Phi}(r,\phi) = & r^{d-1}\Pi_{i=1}^{d-2}\sin^{d-1-j}(\phi_j) \left( \frac{1}{\sqrt{2\pi} }e^{-r^2/2} \right) \iff \\
        f_{R,\Phi}(r,\phi) = & \left(r^{d-1} e^{-r^2/2} \right) \left( \Pi_{i=1}^{d-2}\sin^{d-1-j}(\phi_j) \right) \frac{1}{\sqrt{2\pi}}
    \end{align*}
    Which is a product of two density terms, a radial component term and an angular component term, meaning they are independent.
\end{labeledproof}

\begin{lemma}\label{laplace_proof_lemma}
    Assume $q,k \sim \eta_{q,k}$ and $q \perp \!\!\!\perp k$. Then: $\text{Re}(h'_j) \sim \text{Laplace}(0,1)$
\end{lemma}

\begin{labeledproof}{Laplace_proof}\mbox{}\\
    Without loss of generality, the claim will be proven for a general index $j$, since according to Definition \ref{prob_measures}, for $q,k \sim \eta_{q,k}$, we have that $\forall j: q'_j, k'_j \overset{i.i.d}{\sim} N(0,1) $, thus the results are symmetric for each $j$.\\
    Define: $Z_1 = q'_{2j+1}k'_{2j+1}, \quad Z_2 = q'_{2j+2}k'_{2j+2}$. Both $Z_1,Z_2$, share the same form of characteristic function, thus without loss of generality, we derive the characteristic function of $Z_1$: 
    \begin{align*}
    \varphi_{Z_1}(t) &= \mathbb{E}_{\gamma_{q'_{2j+1},k'_{2j+1}}}\left[e^{itZ_1}\right] = \mathbb{E}_{\gamma_{q'_{2j+1},k'_{2j+1}}}\left[e^{it\cdot q'_{2j+1}k'_{2j+1}}\right] \\ & \underset{\substack{\text{Total} \\ \text{Expectation}}}{=} \mathbb{E}_{\gamma_{k'_{2j+1}}}\left[\mathbb{E}_{\gamma_{q'_{2j+1}}}\left[e^{it\cdot q'_{2j+1}k'_{2j+1}}|k'_{2j+1}=y\right]\right] \\
    & = \mathbb{E}_{\gamma_{k'_{2j+1}}}\left[\mathbb{E}_{\gamma_{q'_{2j+1}}}\left[ e^{it\cdot q'_{2j+1}y} \right] \right] = \mathbb{E}_{\gamma_{k'_{2j+1}}}\left[ \varphi_{q'_{2j+1}}(ty) \right]
    \end{align*}
    Now, consider only $\varphi_{q'_{2j+1}}(ty)$:
    \begin{align*}
     \varphi_{q'_{2j+1}}(ty) & = \int_{-\infty}^{\infty}e^{ity\cdot q'_{2j+1}}\frac{1}{\sqrt{2\pi}}e^{-{q'}^2_{2j+1}/2}d(q'_{2j+1}) = \int_{-\infty}^{\infty}\frac{1}{\sqrt{2\pi}}e^{-\frac{1}{2}\left( (q'_{2j+1} -ity)^2 + t^2y^2\right)}d(q'_{2j+1})\\
     & =  e^{-\frac{1}{2}t^2y^2} \int_{-\infty}^{\infty}\frac{1}{\sqrt{2\pi}}e^{-\frac{1}{2} (q'_{2j+1} -ity)^2 } d(q'_{2j+1})  \underset{\sim N(ity,1)}{=} e^{-\frac{1}{2}t^2 y^2} 
    \end{align*}
    Substitute this result back to $\mathbb{E}_{\gamma_{k'_{2j+1}}}\left[ \varphi_{q'_{2j+1}}(ty) \right]$:
    \begin{align*}
    \mathbb{E}_{\gamma_{k'_{2j+1}}}\left[ \varphi_{q'_{2j+1}}(ty) \right] & = \int_{-\infty}^{\infty}e^{-\frac{1}{2}(t^2y^2)}\frac{1}{\sqrt{2\pi}}e^{-y^2/2}dy = \frac{1}{\sqrt{2\pi}}\int_{-\infty}^{\infty}e^{-\frac{1}{2}y^2(t^2+1)}dy \underset{(*)}{=} \frac{1}{\sqrt{1+t^2}} \\
     (*) \int_{-\infty}^{\infty}e^{-ax^2}dx & = \sqrt{\frac{\pi}{a}}, a>0
    \end{align*}
    So, finally: $\varphi_{Z_1}(t) = \varphi_{Z_2}(t) = \frac{1}{\sqrt{1+t^2}}$. And since $Z_1, Z_2$ are independent, we find that:
    $\varphi_{Z_1+Z_2}(t) = \varphi_{Z_1}(t)\varphi_{Z_2}(t) = \frac{1}{1+t^2}$, which is exactly the characteristic function of the $\mathrm{Laplace}(0,1)$ distribution. Due to the equivalence between a characteristic function of a distribution and the distribution itself, we find that:
    $$\text{Re}(h'_j) = Z_1+ Z_2 \sim \text{Laplace}(0,1)$$
    \end{labeledproof}
    \begin{lemma}\label{absolute_sum_hj_laplace}
        Assume $\text{Re}(h'_j) \sim \text{Laplace}(0,1)$, then $|\text{Re}(h'_1)-\text{Re}(h'_0)|$, has the density form:  $$f_{|\text{Re}(h'_1)-\text{Re}(h'_0)|}(x) = \frac{1}{2}(1+x)e^{-x}$$
    \end{lemma}

\begin{labeledproof}{prf:absolute_sum_hj}\mbox{}\\
    Define: $Z = \text{Re}(h'_1)-\text{Re}(h'_0)$, and assume $\text{Re}(h'_j) \sim \text{Laplace}(0,1)$. 
    First, we find the distribution of $Z$ by convolution of 2 random variables:
    \begin{align*}
    f_{Z}(z) & = \int_{-\infty}^\infty f_{h'_0}(h'_0)\cdot f_{h'_1}(h'_0-z)d(h'_0) = \int_{-\infty}^\infty \left( \frac{1}{2}e^{-|h'_0|}\right) \left( \frac{1}{2}e^{-|h'_0-z|}\right) d(h'_0) \\ 
    & = \frac{1}{4}\int_{-\infty}^\infty e^{-|h'_0|}e^{-|h'_0-z|} d(h'_0)
    \end{align*}

In order to calculate this integral, we must consider the cases where $z \geq 0$ and $z<0$. In both cases, we must account for the regions of the integral relative to $0$ and $z$, as $f_Z$ is a product of functions symmetric to those points. Let's start with $z \geq 0$:
\begin{enumerate}
    \item $x \in (-\infty,0): \frac{1}{4} \int_{-\infty}^0 e^x e^{x-z} dx$
    \item $x \in (0,z): \frac{1}{4} \int_{0}^z e^{-x} e^{x-z} dx$
    \item $x \in (z,\infty): \frac{1}{4} \int_z^\infty e^{-x} e^{-(x-z)} dx$
\end{enumerate}
Thus: 
\begin{align*}
 f_Z(z) & = \frac{1}{4}\left(\int_{-\infty}^0 e^x e^{x-z} dx + \int_{0}^z e^{-x} e^{x-z} dx + \int_z^\infty e^{-x} e^{-(x-z)} dx\right) \\
 & = \frac{1}{4}(\frac{1}{2}e^{-1} + ze^{-z} +  \frac{1}{2}e^{-z}) =  \frac{1}{4}z(1+e^{-z})
\end{align*}
Now, continue with $z<0$:

\begin{enumerate}
    \item $x \in (-\infty,z): \frac{1}{4} \int_{-\infty}^0 e^x e^{x-z} dx$
    \item $x \in (z,0): \frac{1}{4} \int_{0}^z e^{x} e^{-(x-z)} dx$
    \item $x \in (0,\infty): \frac{1}{4} \int_z^\infty e^{-x} e^{-(x-z)} dx$
\end{enumerate}
Thus: 
\begin{align*}
 f_Z(z) & = \frac{1}{4}\left(\int_{-\infty}^z e^x e^{x-z} dx + \int_{z}^0 e^{x} e^{-(x-z)} dx + \int_0^\infty e^{-x} e^{-(x-z)} dx\right) \\ 
 & = \frac{1}{4}\left( \int_{-\infty}^z e^{2x-z} dx + \int_{z}^0 e^{x} e^{-(x-z)} dx + \int_0^\infty e^{-x} e^{-(x-z)} dx \right) \\ 
 & = \frac{1}{4}\left( \frac{1}{2} e^{2x-z} |_{-\infty}^z + e^z x|_{z}^0 - \frac{1}{2} e^{z-2x}|_{0}^\infty \right) = \frac{1}{4}\left( \frac{1}{2} e^z - z e^z + \frac{1}{2}e^z \right) \\
 & = \frac{1}{4}e^z(1-z)
\end{align*}

Combining both together, we have that:

$$
f_Z(z) = \begin{cases}
    \frac{1}{4}e^z(1-z) & if \quad z<0 \\
    \frac{1}{4}e^{-z}(1+z) & if \quad z \geq 0
\end{cases} = \frac{1}{4}e^{-|z|}(1+|z|)$$
Now that we found the density of $Z = \text{Re}(h'_1)-\text{Re}h'_0$, we can find the density of $|Z|$.\\
Define $W = |Z|$, then:
\begin{flalign*}
    & P(W \leq w) = P(|Z| \leq w) = P(-w \leq Z \leq w) = F(z) - F(-z) &&\\
    & \iff f_{W}(w) = \frac{dF_Z(z)}{dZ}\frac{d(z)}{dz} - \frac{dF_Z(-z)}{dZ}\frac{d(-z)}{dz} &&\\
    & \phantom{\iff f_{W}(w)} = f_Z(z)\cdot 1 - f_Z(-z)\cdot(-1) = f_Z(z) + f_Z(-z) &&\\
    & \phantom{\iff f_{W}(w)}\underset{\substack{\text{Symmetry} \\\text{of } f_Z}}{=} f_Z(z)+f_Z(z) = 2f_Z(z) = \frac{1}{2}e^{-|z|}(1+|z|) \underset{W >0}{=} \frac{1}{2}e^{-z}(1+z) &&
\end{flalign*}
\end{labeledproof}

\subsection{A Note on the case of \texorpdfstring{$d \to \infty$}{d to infinity} (Lacunary Trigonometric Series)}\label{lts_note}
RoPE's objective (\ref{RoPE_orig}), considers only the real part of a complex exponential sum, yielding the form:
\begin{align}
    && \sum_{j=0}^{\frac{d}{2}-1}h_j \cos(\Delta \theta_j) ;\, \Delta = m-n, \theta_j = (10^{-4})^{\frac{2}{d}j}
\end{align}
Given an embedding dimension $d$, the set of angles $(\theta_j)_{j=0,\dots,\frac{d}{2}-1}$ is fixed, and (\ref{RoPE_orig}) becomes a finite trigonometric deterministic series, defined by an arbitrary input of $\Delta$ and  $\boldsymbol{h} \in \mathbb{R}^d$. As $d$ grows, by definition of (\ref{RoPE_orig}), one can see that the number of summands increases accordingly, and the set of angles changes as well. Thus, for each value of $d = 2,4,6,\dots$, we have a different series of terms: $h_{ij}\cos(\Delta \theta_{ij}), j=0,\dots,\frac{d}{2}-1$, which could be arranged as a triangular array:
\begin{align}\label{triangular_arr}
    & h_{20}\cos(\Delta \theta_{20}) \nonumber \\
    & h_{40}\cos(\Delta \theta_{40}), h_{41}\cos(\Delta \theta_{41}) \nonumber \\ 
    & h_{60}\cos(\Delta \theta_{60}), h_{61}\cos(\Delta \theta_{61}), h_{62}\cos(\Delta \theta_{62}) \nonumber\\
    & \vdots \nonumber \\
    & h_{d_n0}\cos(\Delta \theta_{d_n0}), h_{d_n1}\cos(\Delta \theta_{d_n1}), \dots h_{d_n(\frac{d_n}{2}-1)}\cos(\Delta \theta_{d_n\frac{d_n}{2}-1})
\end{align}
and (\ref{RoPE_orig}) is just a sum of the terms in some arbitrary row in that triangular array, which is defined by the embedding dimension $d$. This observation makes (\ref{RoPE_orig}) highly resemble the triangular array as was defined in \cite{tri_arr_lts}, thus making 
(\ref{RoPE_orig}) seem as a particular case of the general form introduced there. According to the theory in \cite{tri_arr_lts}, given certain conditions on $\boldsymbol{h}$ and $\theta_j$ and normalizing (\ref{RoPE_orig}) by $\sqrt{\sum_{j=0}^{\frac{d}{2}-1}h_j^2}$, it converges to a standard normal distribution based on the CLT as $d \to \infty$. To be more specific, consider the following partial trigonometric sum, as was defined in \cite{takahashi_lts}:
\begin{align}\label{lts_def}
    && \sum_{j=1}^{K}a_j \cos(2 \pi (n_j x + \phi_j));
\end{align} 
Then, according to \cite{tri_arr_lts}, when $h_j > 0, \,\,\theta_{j+1}>\theta_j > 1, \,\, x \in[0,1]$ and an additional assumption on the growth of the magnitude of $h_j$, the normalized sequence converges to a standard normal distribution based on the CLT as $d \to \infty$. It is easy to see that by setting $a_j = h_j, n_j = \Delta\theta_j, x = \frac{1}{2\pi}$ we achieve (\ref{RoPE_orig}), which makes it a single sample of (\ref{lts_def}), if we assume some general measure, say a uniform measure on $x$. Though the above similarity and findings do seem plausible and appealing for the analysis of (\ref{RoPE_orig}), we find a challenge with satisfying its lacunarity condition that $\theta_{j+1}>\theta_j > 1$, since as $d \to \infty$, $\frac{\theta_{j+1}}{\theta_j} \underset{d \to \infty}{\rightarrow} 1$, thus almost violating the theorem's main driver for CLT convergence.

Even though (\ref{RoPE_orig}) challenges the lacunarity condition of the lacunary trigonometric series as $d \to \infty$, its resemblance to it raises questions regarding its expected behavior as $d$ increases, for any $\Delta$. According to \cite{tri_arr_lts}, it is quite reasonable to assume that without any further assumptions on $\boldsymbol{h}$, we would expect that for high values of $d$, normalizing (\ref{RoPE_orig}) by $\sqrt{\sum_{j=0}^{\infty}h_j^2}$ will converge to a standard normal distribution according to the CLT. However, as this is only a side note for our research, we did not pursue this direction further. 
\printbibliography
\end{document}